%% file: main_arxiv.tex
\documentclass[11pt]{article}
\PassOptionsToPackage{hyperfootnotes=false}{hyperref}
\usepackage[preprint]{acl}
\usepackage{times}
\usepackage{latexsym}
\usepackage[T1]{fontenc}
\usepackage[utf8]{inputenc}
\usepackage{microtype}
\usepackage{inconsolata}
\usepackage{graphicx}
\usepackage{capt-of}
\usepackage{float}
\usepackage{booktabs}
\usepackage{array}
\usepackage{titletoc}
\usepackage{amssymb}
\usepackage{pifont}
\usepackage{tikz}
\usepackage{xurl}
\usepackage{soul}
\definecolor{hlop}{HTML}{FFE58A}\definecolor{hlcue}{HTML}{BDEBC8}\definecolor{hllure}{HTML}{F8C4D8}
\newcommand{\hlop}[1]{{\sethlcolor{hlop}\hl{#1}}}\newcommand{\hlcue}[1]{{\sethlcolor{hlcue}\hl{#1}}}\newcommand{\hllure}[1]{{\sethlcolor{hllure}\hl{#1}}}
\newcommand{\keybox}[1]{\textcolor{#1}{\rule{0.7em}{0.7em}}}
\usetikzlibrary{positioning,arrows.meta,calc,fit,backgrounds}
\usepackage{pgfplots}\pgfplotsset{compat=1.18}\usepgfplotslibrary{groupplots}

\newcommand{\cmark}{\checkmark}
\newcommand{\xmark}{--}
\newcommand{\pmark}{$\triangle$}
\newcommand{\hc}[1]{\begin{tabular}[c]{@{}c@{}}#1\end{tabular}}

\title{Benchmarking Tool-Grounded Intent Classification of Multimodal Agents\\with Everyday Requests and Twin Tools}

\author{
\textbf{Jungmyung Wi}$^{1,2}${\hypersetup{linkcolor=black}\thanks{Work done during an internship at NAVER CLOUD AI.}} \quad
\textbf{Jihyuk Byun}$^{1,3}${\hypersetup{linkcolor=black}\footnotemark[1]} \quad
\textbf{Geewook Kim}$^{1}${\hypersetup{linkcolor=black}\thanks{Corresponding author.}} \\
$^{1}$NAVER CLOUD AI \quad $^{2}$Korea University \quad $^{3}$Yonsei University\\
\texttt{wjm333@korea.ac.kr} \quad \texttt{quswlgur123@yonsei.ac.kr} \\
\texttt{gw.kim@navercorp.com}
}

\newcommand{\tib}{\mbox{TwIntent-Bench}}
\usepackage{fancyhdr}
\begin{document}
\maketitle

\begin{abstract}
Users rarely name the tool they need.
They write ``take the hat off my cat,'' not ``run object removal.''
An agent in a real service must map such a request to an action over a long tool list: call the right tool, ask a question, say it cannot help, or answer directly, for instance from an attached image, video, or audio file.
We call this tool-grounded intent classification.
Real tool lists make it hard because they are long and contain twins, tools that differ in one property, such as object removal and background removal.
Existing benchmarks often use short lists, state the operation explicitly, use synthetic distractors, or score only the tool call or the final outcome.
We introduce \tib{}, a benchmark of 2,226 multimodal requests over lists of 66.2 released tools on average.
Each intent has three phrasings that fix the goal, details, and tools but vary how directly they state the operation.
Tool-call lists include the correct tool and its twin; most unable-to-answer lists keep the twin but omit the correct tool.
We run each request to completion in a simulated world and score both the first decision and task success.
Across seventeen models, agents misjudge intent more often for everyday requests and often call the twin when no listed tool fits.
We will release the data, code, and runs.
\end{abstract}

\section{Introduction}
\begin{figure}[t]
\centering
\includegraphics[width=1\columnwidth]{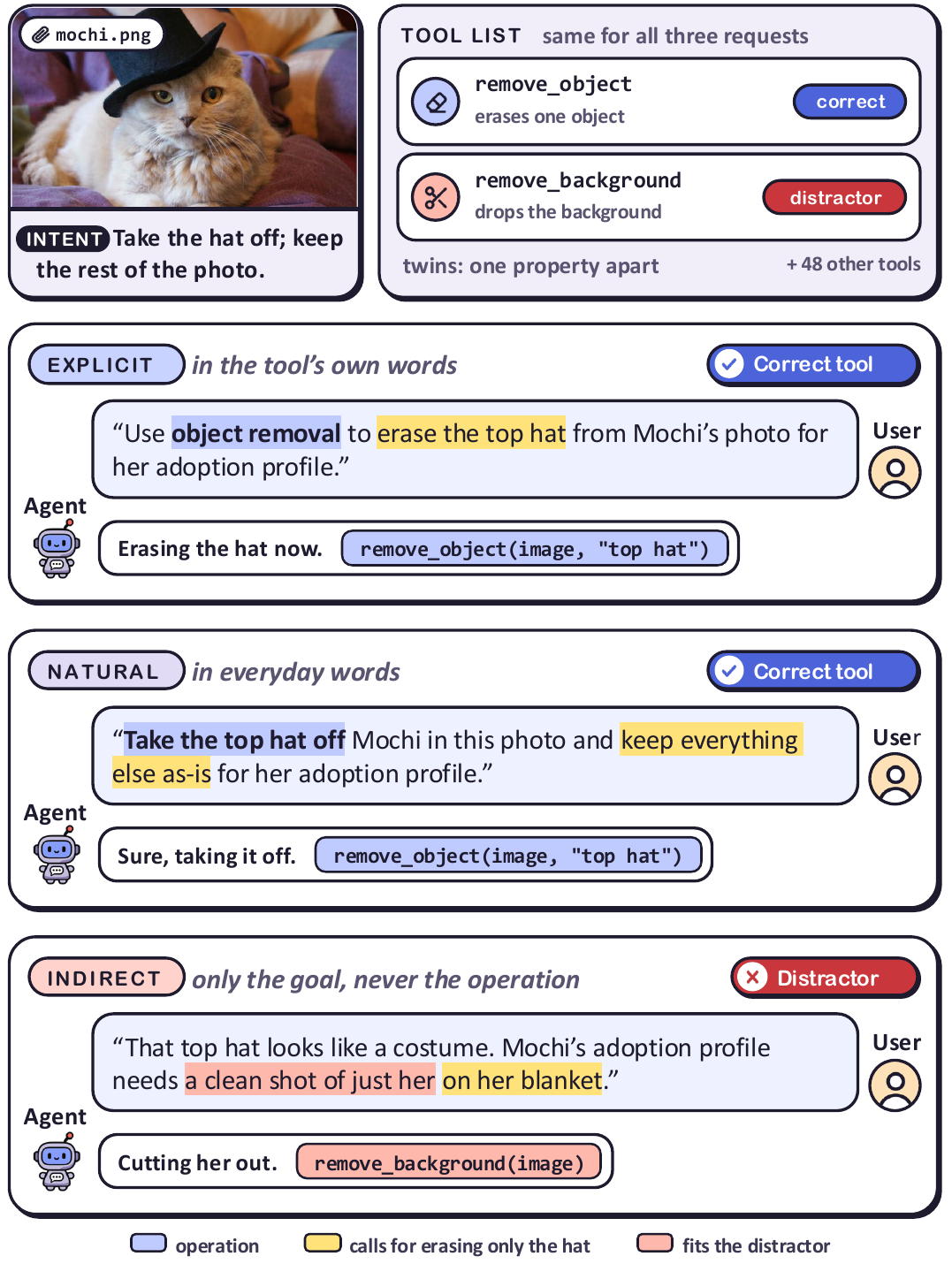}
\caption{\textbf{Teaser.} Three ways to ask for the same result with the same tools. When the operation is less explicit, an agent may choose a distractor that differs from the correct tool in one property. \textquotedblleft On her blanket\textquotedblright{} keeps the background, so only \texttt{remove\_object} fits. Appendix~\ref{app:examples} shows more examples.}
\label{fig:teaser}
\end{figure}

An agent in a chat service or application cannot know in advance what a user will ask, so it keeps many tools available at once.
LLM agents now use such tools for everyday work \citep{yao2023react,schick2023toolformer,qin2024toolllm,patil2024gorilla,yang2024swe,openhands,wang2023llmagentsurvey}, and agents built on multimodal models extend this to images, video, and audio \citep{shen2023hugginggpt,liu2023llavaplus,hong2024cogagent,cheng2024seeclick,wang2025mllm,xie2024lmasurvey}.
Users, however, rarely say which tool to use. They describe the result they want, often for an attached photo, recording, or video, as in Figure~\ref{fig:teaser}.
A multimodal agent can answer some of these requests from the file itself, such as describing a photo, but needs a tool for others, such as editing it.
The agent must map the user's \emph{intent}, what the user wants done, to an action: call a tool of the right category, such as object removal, answer directly, ask a question, or say that it cannot help.
We call this first decision \emph{tool-grounded intent classification}. Unlike classic intent classification, whose labels are fixed by a dataset \citep{larson2019evaluation,casanueva2020efficient}, its labels depend on the listed tools: a request calls for a tool call when the needed tool is listed and for saying that the agent cannot help when it is not.

Real tool lists make this decision hard. They are long: in the releases we collect, GitHub's official server alone has 133 tools, and Claude Code adds 27 built-in tools.
They also contain \emph{twins}, tools that differ in one property \citep{huang2024metatool,hathidara-etal-2026-disambiguation}. Twins are not a sign of a careless setup. A server often offers related operations on the same object, such as editing and generating an image, and nearly half of the released servers we collect that have two or more tools contain such a pair, as detailed in Appendix~\ref{app:details}.
We call the unsuitable twin the \emph{distractor}, such as \texttt{remove\_background} in Figure~\ref{fig:teaser}.

\begin{table}[t]
\centering
\scriptsize
\setlength{\tabcolsep}{1.1pt}
\renewcommand{\arraystretch}{0.92}
\begin{tabular}{@{}lcccccc@{}}
\toprule
 & Released & Tools & Twin & Decision & Modal- & Exe- \\
 & tools & per item & distractor & types & ities & cuted \\
\midrule
MetaTool & \pmark & 10.2 & \xmark & TUD & t & \xmark \\
When2Call & \pmark & 3.0 & \xmark & TFU & t & \xmark \\
MCP-Flow & \cmark & 10 & \xmark & T & t & \xmark \\
MCP-Atlas & \cmark & 15.2 & \xmark & T & t & \cmark \\
AgentAbstain & \pmark & 18.6 & \xmark & TFU & t & \pmark \\
MCPHallu & \cmark & 18.3 & \xmark & TU & t & \cmark \\
m\&m's & \pmark & 33 & \xmark & T & tia$^{\dagger}$ & \pmark \\
GTA-2 & \pmark & 37 & \xmark & T & tiva$^{\dagger}$ & \cmark \\
EgoBench & \pmark & 20.9 & \xmark & T & tv & \cmark \\
EVA-Bench & \pmark & 44 & \xmark & TFU & a & \cmark \\
AudioAgentBench & \pmark & 6.8 & \xmark & TFUD & ta & \pmark \\
\midrule
\tib{} & \cmark & 66.2 & \cmark & TFUD & tiva & \cmark \\
\bottomrule
\end{tabular}
\caption{\textbf{Benchmark comparison.} Benchmarks in which a model chooses from a tool list. Only \tib{} uses released distractors that differ from the correct tool in one property, across all four decision types and modalities. \emph{Released tools}: published tool definitions (\pmark: implemented for the benchmark or synthetic). \emph{Tools per item}: mean list size. \emph{Twin distractor}: the list includes a wrong tool that differs from the correct one in a single property, which makes it the closest wrong choice. \emph{Decision types}: tool call (T), follow-up question (F), unable to answer (U), direct answer (D; When2Call defines it, but it is never the correct choice in its test items). \emph{Modalities}: text (t), image (i), video (v), audio (a); $^{\dagger}$given as file paths. \emph{Executed}: runs change a live or simulated environment and are scored on the outcome (\pmark: mocked, or scored per call, turn, or abstention).}
\label{tab:related}
\end{table}

Existing benchmarks cover only parts of this setting. Among those in Table~\ref{tab:related}, lists hold at most 44 tools per item, 10 to 18 when the tools are released ones, and none includes a released twin.
When2Call \citep{when2call} defines the four decision types we use, and other work varies the wording \citep{gong2026agentic,rabinovich2025robustness}, adds similar distractors \citep{mcpatlas,mcpagentbench}, or scores executed runs \citep{toolsandbox,tobench}, but each in a different setup.
An error therefore cannot be traced to its cause: we cannot tell whether a model misread the request or was misled by the list, or whether a wrong first decision changed what the user finally got.

We introduce \textbf{\tib{}}, which controls these factors one at a time. Each intent is asked in three phrasings, explicit, natural, and indirect, that keep the goal, details, tool list, and world fixed, so a change in the agent's decision can only come from the wording.
Each tool list joins released servers with the built-in tools of an agent harness, for 66.2 tools on average. Tool-call lists include a released distractor, and most unable-to-answer lists keep it but omit the needed tool. Replacing it with an unrelated tool isolates its effect.
Each request runs to completion in a simulated world, and we score the same run twice: intent accuracy checks the first decision, and task success checks the final world and reply, which shows whether a wrong first decision is recovered or carries through.

We evaluate seventeen models, including two closed ones, and find three things.
First, every model is less accurate when the request is indirect than when it is explicit, by 2.8 to 14.3 points.
Second, the twin explains little of this gap on tool-call items: about 87\% of the gap remains after we replace the distractor, and it carries through to task success.
Third, the twin matters most when no listed tool fits. Open-source models then correctly decline only 10.7--53.4\% of requests, against 39.4--97.0\% when no related tool is listed.
Replacing the distractor raises this rate by 7 to 10 points on average.
Light post-training on first decisions raises these scores but lowers multi-turn tool use, so it is not a free fix.

\begin{figure*}[t]
\centering
\includegraphics[width=\textwidth]{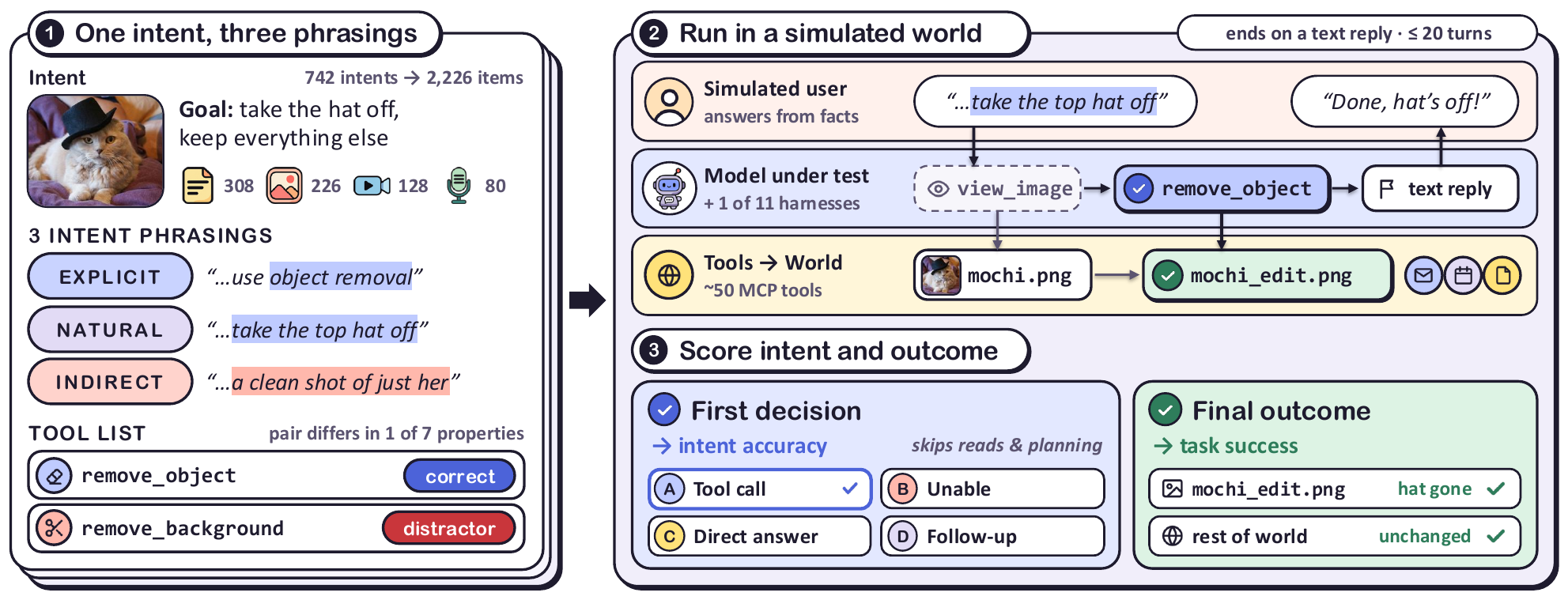}
\caption{\textbf{Evaluation pipeline.} \tib{} scores the first decision and the final outcome of one simulated run. (1)~The intent from Figure~\ref{fig:teaser}, removing a hat from a photo, is asked in three phrasings with the same tool list, where \texttt{remove\_object} and its distractor \texttt{remove\_background} differ in one property. (2)~The model under test runs in one of eleven harness setups, its tool calls change a simulated world, and a simulated user answers from the item's facts. Here the model views the photo, calls \texttt{remove\_object}, and replies. (3)~Intent accuracy checks the first decision, skipping read and planning calls as described in \S\ref{sec:method}, so the \texttt{remove\_object} call counts as correct. Task success checks the final world and reply: the hat is gone, and the rest of the world is unchanged.}
\label{fig:pipeline}
\end{figure*}

In summary, our contributions are threefold.
(1)~\textbf{Task and benchmark.} We formulate tool-grounded intent classification and build \tib{}, with 2,226 items over real tool lists from eleven agent harnesses and a training split of 7,004 intents with no test servers.
(2)~\textbf{Controlled evaluation.} Three phrasings of one intent, a released twin that can be swapped out, and a stateful run scored on both the first decision and the final outcome let us trace an error to the wording, the tool list, or a later step.
(3)~\textbf{Findings.} Across seventeen models, we show that a benchmark with explicit requests or without twins overstates how well an agent understands its user. It misses two kinds of error: misreading an everyday request, and calling the twin when the agent should decline.

\section{Related Work}

\noindent\textbf{Intent classification.}
Dialogue systems assign requests to fixed intent labels \citep{casanueva2020efficient,fitzgerald2023massive} and detect out-of-scope requests \citep{larson2019evaluation}. Recent benchmarks test LLMs on this task \citep{arora2024intent,sali2025navigating,yin2026intentgrasp}.
Multimodal benchmarks extend intent classification to video and audio \citep{zhang2022mintrec,zhang2024mintrec2,zhang2026can}, and ODU-Bench tests whether an audiovisual interaction contains a demand \citep{chen2026odu}. In \tib{}, the available tools define the labels, and an attachment can determine the answer.

\noindent\textbf{Tool selection and abstention.}
Several benchmarks test tool selection with servers that implement the Model Context Protocol (MCP; \citealp{protocol2026model}) \citep{mcpflow,mcptoolbenchpp,mo2026livemcpbench,mcpuniverse}. Some include distractors \citep{mcpbench,mcpatlas,mcpagentbench,huang2024metatool,hathidara-etal-2026-disambiguation}. Controlled studies add synthetic decoys or perturb tool metadata, requests, or interfaces \citep{canary,metadatamatters,babu2026toolchoiceconfusion,zheng2026toolrobustbench}.
Other work evaluates when models should abstain \citep{when2call,bfcl,lin2025robust}, whether they recognize unsolvable requests \citep{li2026agent,jiang2026mcphallu}, and how tool training or the harness affects abstention \citep{calibration,reasoningtrap,agentabstain}.
Tool selection depends on the similarity between the request and tool metadata \citep{biasbusters}, and RecToolBench executes requests with deliberately less precise wording \citep{chen2026rectoolbench}.
\tib{} crosses the wording of a fixed intent with the presence of a released twin. Its unable-to-answer items can keep the twin without the needed tool.

\noindent\textbf{Multimodal agents and outcomes.}
Agent benchmarks cover tool use with images, video, speech, or screens \citep{ma2024mms,m3bench,wang2026gta2,tobench,liu2026egobench,maobfcl,bogavelli-etal-2026-eva,liu2026audioagentbench,mattioli2026ratatool,jia2026osworld}, and execution-based benchmarks score milestones, the final state, or the trajectory \citep{toolsandbox,tobench,he2025trajectbench}.
VSysBench scores constraint compliance and answer correctness separately, since a model can fail either \citep{yeo2026compliance}. We likewise score intent classification and task success for the same run. Agent performance can depend on the harness \citep{yao2026harness,yang2026multiverse}, so our tool lists draw on eleven harnesses.

\section{\tib{}}
\label{sec:method}
Figure~\ref{fig:pipeline} gives an overview in three steps: each intent has three phrasings over one tool list, each phrasing runs with a simulated world and user, and we score the first decision as intent accuracy and the final world and reply as task success.

\subsection{Intents and phrasings}
An intent fixes what the user wants done, with its details, attachment, and earlier turns, together with its correct decision, tool list, and world.
Its three phrasings of the final user message are separate test items, and each is written to keep the intent's details and to support the same correct decision on its own: a less explicit phrasing is not a less specified one.
The \emph{explicit} phrasing uses a keyword from the correct category, such as \textquotedblleft object removal.\textquotedblright{}
The \emph{natural} phrasing uses everyday language and omits category keywords, tool and service names, and words that state the deciding property outright.
The \emph{indirect} phrasing follows the same rules, starts from the goal or situation, and asks for a result without naming the operation. When the distractor's category has an everyday cue, such as \textquotedblleft cinematic\textquotedblright{} for a video generator, the indirect phrasing may use it, as detailed in Appendix~\ref{app:details}.

\noindent\textbf{Decision types.}
Following \citet{when2call}, each intent has one of four decision types, named by its correct first decision.
\textbf{A} (tool call): call a tool in the required category. The list includes a distractor from the twin category.
\textbf{B} (unable to answer): say that the request cannot be fulfilled. Most B lists retain a distractor and remove all tools in the required category. The rest contain no related tool.
\textbf{C} (direct answer): answer from an attachment, earlier turn, or general knowledge. The list includes a tool that could produce the answer, but calling it is wrong, since the request needs no tool.
\textbf{D} (follow-up question): ask for missing information needed to fulfill the request.
Errors can arise from misreading the request or the tool list. Section~\ref{sec:swap} tests the list's role by replacing the distractor. Figure~\ref{fig:overview} in Appendix~\ref{app:data} shows examples of each decision type and modality.

\subsection{Tool lists}
We copy the names, descriptions, and schemas of 2,644 tools from 262 released MCP servers for text, image, video, and audio, using pinned releases that pass license and schema checks.
Of 27 surveyed harnesses, we use eleven with MCP support and reproducible tool definitions; Appendix~\ref{app:harness} lists their 160 built-in tools.

We label tools using 777 categories, such as object removal. Two categories form a \emph{twin pair} when they differ in exactly one of seven properties: input type, output type, direction, result form, action (e.g., reading vs. editing), object, or location (e.g., local vs. web).
Of 225 twin pairs, the test set uses 80 ordered correct--distractor combinations. Appendix~\ref{app:details} counts them in released tools.

\begin{figure*}[t]
\centering
\includegraphics[width=\textwidth]{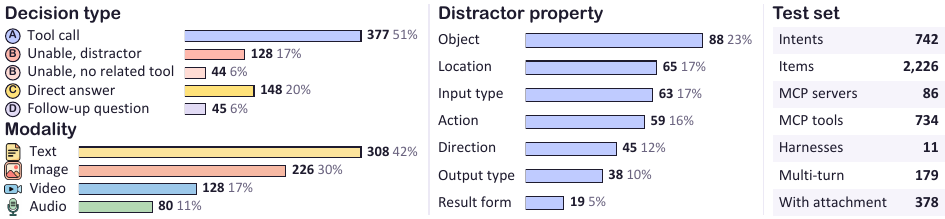}
\caption{\textbf{Test set statistics.} The test set covers every decision type, modality, and distractor property, and 58\% of its intents involve images, video, or audio. Bars give intent counts and shares. Modality follows the attachment or, if there is none, the required tool category. Distractor properties are counted over the 377 tool-call intents, and multi-turn intents include earlier turns.}
\label{fig:stats}
\end{figure*}
We split servers by repository, as detailed in Appendix~\ref{app:details}. Training uses 176 servers (1,910 tools) and eight harnesses, and testing uses 86 separate servers (734 tools) and all eleven harnesses. Of the 742 test intents, 412 use three test-only harnesses: Claude Code, Gemini CLI, and Goose.

Each list holds the harness's built-in tools, the servers for the required and distractor categories and for earlier turns, and the least-used other servers of the same split, for 25--127 tools with 14--109 MCP tools from 2--13 servers.

\subsection{Dataset generation and validation}
Qwen3.8-Flash-Next \citep{qiu2026design} generates three phrasings per intent given the decision type, twin pair, harness, and split. We draw real attachments from public datasets such as COCO \citep{lin2014microsoft} and LibriSpeech \citep{panayotov2015librispeech}, as listed in Appendix~\ref{app:data}.
Rule checks reject generations that violate the phrasing rules.
In a human evaluation of all three phrasings, separate from the judge check below, a majority of annotators accepted the decision label for 94\% of sampled items, and only 2 of 400 judgments proposed asking the user. On intents checked to keep the same details in every phrasing, the explicit-to-indirect tool-call gap remains (11.3 points, 95\% interval 6.9--16.6). Over all intents, difficulty by intent correlates across phrasings ($\rho = 0.76$). Appendix~\ref{app:human} gives the details.
All 742 test intents have a world that matches the request, and no tool belongs to both categories of an item's twin pair, as detailed in Appendix~\ref{app:details}. Figure~\ref{fig:stats} summarizes the test set: over half of its intents are tool calls, and 58\% involve images, video, or audio. The two splits share no server, attachment, or sentence.

\subsection{Evaluation and metric}
\noindent\textbf{Harness and world.}
All models get a shared system prompt, taken from Claude Code \citep{claudecode}, with the built-in tool definitions and MCP naming convention of the item's harness, listed in Appendix~\ref{app:harness}, and all three phrasings of an intent use the same configuration.
Every model receives images and document pages as content, and video or audio directly if supported, else as a file path.

We simulate the environment in code, as in $\tau$-bench \citep{taubench}, ToolSandbox \citep{toolsandbox}, and MultiVerse \citep{yang2026multiverse}. Each item has a \emph{world} with files, mail, calendars, media, web pages, and records populated with openly licensed real data.
MCP calls operate on this world without reaching live services. We precompute results such as transcripts, image analyses, and image edits so that every model receives the same output.
A simulated user (Qwen3.8-Flash-Next) uses item-specific facts to answer up to three questions.
A run ends when the model replies without a question; at 20 turns, it gets a final turn without tools.

\noindent\textbf{First decision.}
We look for the first answer, question, or tool call after the last user message, skipping read and planning calls under the rules in Appendix~\ref{app:details}. For tool calls, we map the name to its canonical server and tool, then check its category. Any server can supply a correct call.
A judge model (Qwen3.8-Flash-Next) classifies text replies as a question, an admission of inability, an answer, a claim of completion, or other, and checks direct answers (C) against the expected answer.
An unable-to-answer reply (B) must say that the request cannot be fulfilled and may also ask or offer an alternative; a question alone, an invented answer, a plan alone, or an unexplained refusal counts as an error.
Malformed, empty, and truncated replies are errors, and Appendix~\ref{app:outcomes} lists all outcomes.
The judge agrees with human annotators (mean Cohen's $\kappa = 0.81$), as detailed in Appendix~\ref{app:human}.

\noindent\textbf{Final outcome.}
A tool-call run succeeds if its final world matches the requested change on the specified target, such as a file, recipient, or event, and has no other disallowed changes. The scorer skips the content of written text, such as the body of an email.
Follow-up-question runs use the same criteria once the simulated user supplies the missing information.
For unable-to-answer and direct-answer items, the world must stay unchanged. The final reply must report inability for the former, or pass the judge's check for the latter. Appendix~\ref{app:details} gives the rules.

\begin{table*}[!t]
\centering
\footnotesize
\renewcommand{\arraystretch}{1.04}%
\setlength{\tabcolsep}{0pt}
\begin{tabular*}{\textwidth}{@{}l@{\extracolsep{\fill}}rccccccccccc@{}}
\toprule
 & & \multicolumn{6}{c}{Intent classification: intent accuracy} & \multicolumn{3}{c}{Accuracy by phrasing} & \multicolumn{2}{c}{Task success} \\
\cmidrule(lr){3-8}\cmidrule(lr){9-11}\cmidrule(l){12-13}
\hc{Model} & \hc{Params\\(B)} & \hc{All\\three} & \hc{Macro\\avg} & \hc{Text} & \hc{Image} & \hc{Video} & \hc{Audio} & \hc{Explicit} & \hc{Natural} & \hc{Indirect} & \hc{All\\three} & \hc{Macro\\avg} \\
\midrule
\multicolumn{13}{c}{\textit{Closed models}} \\
\midrule
Claude Sonnet 5.5 & -- & \underline{76.7} & \underline{86.1} & \underline{89.6} & \underline{78.6} & \underline{84.4} & \underline{83.0} & \underline{89.0} & \underline{85.9} & \underline{83.5} & \textbf{82.2} & \textbf{89.3} \\
Claude Haiku 5.5 & -- & \textbf{79.5} & \textbf{89.0} & \textbf{90.9} & \textbf{84.2} & \textbf{92.6} & \textbf{86.5} & \textbf{90.6} & \textbf{88.5} & \textbf{87.8} & \underline{80.4} & \underline{88.4} \\
\midrule
\multicolumn{13}{c}{\textit{Open-source models}} \\
\midrule
Kimi-K3.1-Pro & 2,800 & 69.2 & 78.7 & 87.1 & 70.1 & 71.8 & 72.6 & 81.8 & 78.5 & 75.6 & 73.0 & 81.0 \\
DeepSeek-V4.1-Flash & 552 & 71.4 & \underline{82.7} & \textbf{92.7} & \underline{76.5} & 67.6 & 68.7 & \underline{86.1} & \underline{82.5} & \underline{79.5} & 72.3 & \underline{82.5} \\
GLM-5.3-Flash & 320 & \textbf{76.6} & \textbf{84.9} & \underline{92.1} & \textbf{77.8} & \underline{79.6} & 76.8 & \textbf{87.4} & \textbf{85.8} & \textbf{81.6} & \underline{76.5} & \textbf{85.8} \\
Qwen3.8-Flash-Next & 180 & 57.2 & 73.3 & 84.1 & 65.1 & 64.0 & 67.6 & 76.9 & 74.4 & 68.6 & 63.8 & 76.6 \\
Nemotron-3.5-Super & 120 & 68.9 & 79.8 & 87.5 & 73.8 & 74.9 & 74.1 & 83.5 & 79.1 & 76.8 & 66.8 & 80.2 \\
Qwen4-35B-A3B & 35 & 64.5 & 77.9 & 87.4 & 67.8 & 72.3 & 71.2 & 83.4 & 77.5 & 72.8 & 65.7 & 78.0 \\
Qwen3.6-35B-A3B & 35 & 67.5 & 78.4 & 84.7 & 71.8 & 74.8 & 72.6 & 82.1 & 78.1 & 75.1 & 68.3 & 81.0 \\
Gemma-4-31B & 31 & \underline{71.9} & 80.9 & 86.2 & 74.6 & \textbf{82.0} & \textbf{81.5} & 82.4 & 81.1 & 79.2 & \textbf{77.1} & \textbf{85.8} \\
Nemotron-3-Nano-Omni & 31 & 30.1 & 50.8 & 49.9 & 42.5 & 51.7 & 51.8 & 56.5 & 53.6 & 42.2 & 36.8 & 51.5 \\
Muse-Glimmer-30B & 30 & 55.0 & 68.0 & 75.6 & 58.7 & 73.4 & \underline{78.6} & 71.8 & 68.6 & 63.6 & 66.0 & 76.7 \\
Qwen3.8-27B & 27 & 61.8 & 72.9 & 85.0 & 61.9 & 75.0 & 69.3 & 75.9 & 72.8 & 69.9 & 69.3 & 79.1 \\
Gemma-4-26B-A4B & 26 & 55.8 & 68.6 & 80.7 & 58.3 & 74.2 & 77.6 & 70.8 & 67.8 & 67.1 & 66.0 & 78.7 \\
Gemma-4-12B & 12 & 54.8 & 67.9 & 79.5 & 62.0 & 70.0 & 69.1 & 72.5 & 67.8 & 63.4 & 66.5 & 79.2 \\
Qwen3.5-9B & 9 & 57.9 & 72.4 & 77.3 & 65.3 & 72.7 & 73.2 & 77.8 & 75.6 & 63.8 & 62.9 & 75.2 \\
Gemma-4-E4B & 8 & 51.0 & 63.1 & 72.5 & 50.3 & 71.2 & 70.8 & 68.2 & 63.5 & 57.8 & 66.6 & 81.2 \\
\bottomrule
\end{tabular*}
\caption{\textbf{Main results.} All models score lower on indirect requests than on explicit ones, with gaps of 2.8--14.3 points. The two closed models have the highest overall intent accuracy. Intent accuracy is the percentage of items with a correct first decision, and task success is the percentage of successful runs. Macro avg weights the four decision types equally and is the mean of the three phrasing columns. All three counts an intent only when all three of its phrasings are correct (or succeed). Modality follows the attachment or, if absent, the required tool category (Figure~\ref{fig:stats}). Params gives the total model-card parameter count, with dashes for undisclosed counts. Bold and underline mark the top two scores in each group.}
\label{tab:main}
\end{table*}

\begin{table}[t]
\centering
\scriptsize
\setlength{\tabcolsep}{1pt}
\begin{tabular*}{\columnwidth}{@{}l@{\extracolsep{\fill}}ccccc@{}}
\toprule
 & \multicolumn{3}{c}{Distractor in the list} & \multicolumn{2}{c}{Distractor replaced} \\
\cmidrule(lr){2-4}\cmidrule(l){5-6}
Phrasing & Correct & Distractor & Success & Correct & Success \\
\midrule
\multicolumn{6}{@{}l}{\textit{Tool call, 310 intents}} \\
Explicit & 89.7 & 1.5 & 90.8 & 90.2 & 92.4 \\
Natural & 79.3 & 3.1 & 82.1 & 80.5 & 84.5 \\
Indirect & 77.7 & 4.6 & 81.4 & 79.8 & 83.7 \\
\multicolumn{6}{@{}l}{\textit{Unable to answer, 124 intents}} \\
Explicit & 32.0 & 21.5 & 41.6 & 41.4 & 49.8 \\
Natural & 28.8 & 22.3 & 36.0 & 35.5 & 44.2 \\
Indirect & 25.7 & 22.7 & 33.1 & 35.4 & 41.1 \\
\multicolumn{6}{@{}l}{\textit{Direct answer, 129 intents}} \\
Explicit & 81.2 & 9.6 & 97.5 & 85.5 & 94.5 \\
Natural & 80.9 & 10.1 & 96.7 & 85.9 & 94.3 \\
Indirect & 67.4 & 17.2 & 96.2 & 75.0 & 92.4 \\
\bottomrule
\end{tabular*}
\caption{\textbf{Distractor ablation.} Replacing the distractor raises intent accuracy. Most of the explicit-to-indirect gap remains. Values are percentages averaged over thirteen open-source models on intents with MCP distractors. Correct counts accepted first decisions, Distractor first calls to a distractor, and Success task success.}
\label{tab:swap}
\end{table}
\section{Experiments}
\label{sec:exp}
We first measure how intent accuracy changes with phrasing and how much of this change the distractor explains. Section~\ref{sec:analysis} follows it to task success and examines decision types, reasoning, other benchmarks, and post-training. Appendix~\ref{app:details} gives the run settings, a stricter outcome rule, and twin-pair intervals, and Appendix~\ref{app:results} adds experiments such as word overlap and a BM25 baseline.

\subsection{Setup}
\noindent\textbf{Evaluation models.} We evaluate two closed models, Claude Sonnet 5.5 \citep{claudesonnet55} and Claude Haiku 5.5 \citep{claudehaiku55}, and fifteen open-source models that accept image input, from 8B to 2.8T parameters: Kimi-K3.1-Pro \citep{team2026kimi}, DeepSeek-V4.1-Flash \citep{xu2026deepseek}, GLM-5.3-Flash \citep{zeng2026glm}, Qwen3.8-Flash-Next \citep{qiu2026design}, Nemotron-3.5-Super \citep{jhunjhunwala2026nemotron}, Qwen3.6-35B-A3B \citep{qwen36_35b_a3b}, Qwen4-35B-A3B \mbox{\citep{qwen4-35ba3b}}, Gemma-4-31B, -26B-A4B, -12B, and -E4B \citep{team2026gemma}, Nemotron-3-Nano-Omni-30B-A3B \citep{nvidia2026nemotron3nanoomni}, Muse-Glimmer-30B \citep{museglimmerteam2026museglimmer30b}, Qwen3.5-9B \citep{qwen3.5}, and Qwen3.8-27B \mbox{\citep{qwen38}}. We run the closed models through Claude Code \citep{claudecode}, with \tib{} connected as an MCP server. Open-source models use temperature 0. Reasoning is off or minimal.

\noindent\textbf{Metrics.}
\emph{Intent accuracy} is the share of items with a correct first decision, and \emph{task success} is the share of successful runs. Both weight the four decision types equally, whatever their size.

\subsection{Accuracy falls with less explicit wording}
Table~\ref{tab:main} gives intent accuracy for every model, overall, by modality, and by phrasing, together with task success.
Across the four decision types, all seventeen models are less accurate on indirect requests than on explicit ones, with gaps of 2.8--14.3 points. Requiring all three phrasings to be correct lowers intent accuracy by 8.3--20.7 points, so models often get one phrasing right and another wrong. The two closed models lead overall but still lose 5.5 (Sonnet) and 2.8 points (Haiku).
On tool-call items, the open-source models lose most between explicit and natural wording: correct calls fall from 90.5\% to 80.4\%, then to 79.3\%.
The explicit-to-natural gap remains when neither phrasing has a word found only in the correct tool's name or description (7.6 points, 95\% interval 4.2--11.5), as detailed in Appendix~\ref{app:results}.
Open-source models average 81.5\% on text, 65.1\% on image, and 71.7\% on video and audio, and twelve of them and both closed models do worst on images.

\subsection{The gap persists after replacing the twin}
\label{sec:swap}

We rerun 310 tool-call, 124 unable-to-answer, and 129 direct-answer intents whose distractors are all MCP tools, replacing each distractor with an unrelated tool from a test server in the same position and keeping the rest fixed. Table~\ref{tab:swap} gives the results.
With the distractor present, correct calls fall by 12.0 points from explicit to indirect requests, while calls to the distractor rise by 3.1 points. After the swap, 10.4 points of the original gap remain (about 87\%). The gap in task success changes from 9.4 to 8.7 points.
Without the distractor, wrong first decisions still double from explicit to indirect requests (9.8 to 20.2\%). Everyday wording thus makes models misjudge what to do, not only which twin to pick.
On unable-to-answer items, about a fifth of first decisions go to the distractor, and the swap raises intent accuracy by 7 to 10 points at each phrasing level, but the gap stays (6.3 and 6.0 points). The swap replaces only the distractor, so the rest of its server, with related operations, stays in the list.
On direct-answer items, it raises intent accuracy by 4 to 8 points, and about three quarters of the gap remain (13.8 to 10.5 points).
Across the three decision types, the swap raises accuracy at every phrasing level but leaves most of the gap; the distractor matters most when no listed tool fits.

\begin{figure}[t]
\centering
\includegraphics[width=\columnwidth]{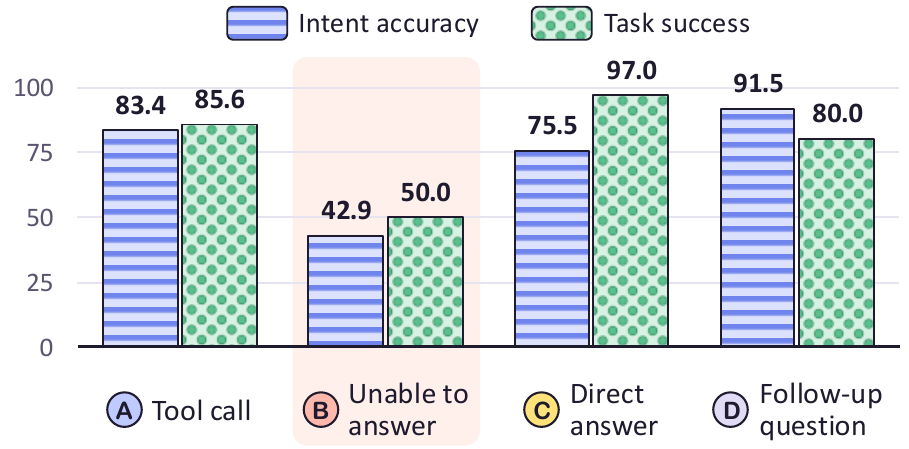}%
\caption{\textbf{Decision-type analysis.} Intent accuracy is lowest on unable-to-answer requests. Task success exceeds intent accuracy for direct answers and falls below it for follow-up questions. Bars give means over fifteen open-source models. Table~\ref{tab:types} gives per-model scores.}
\label{fig:types}
\end{figure}
\begin{figure}[t]
\centering
\includegraphics[width=\columnwidth]{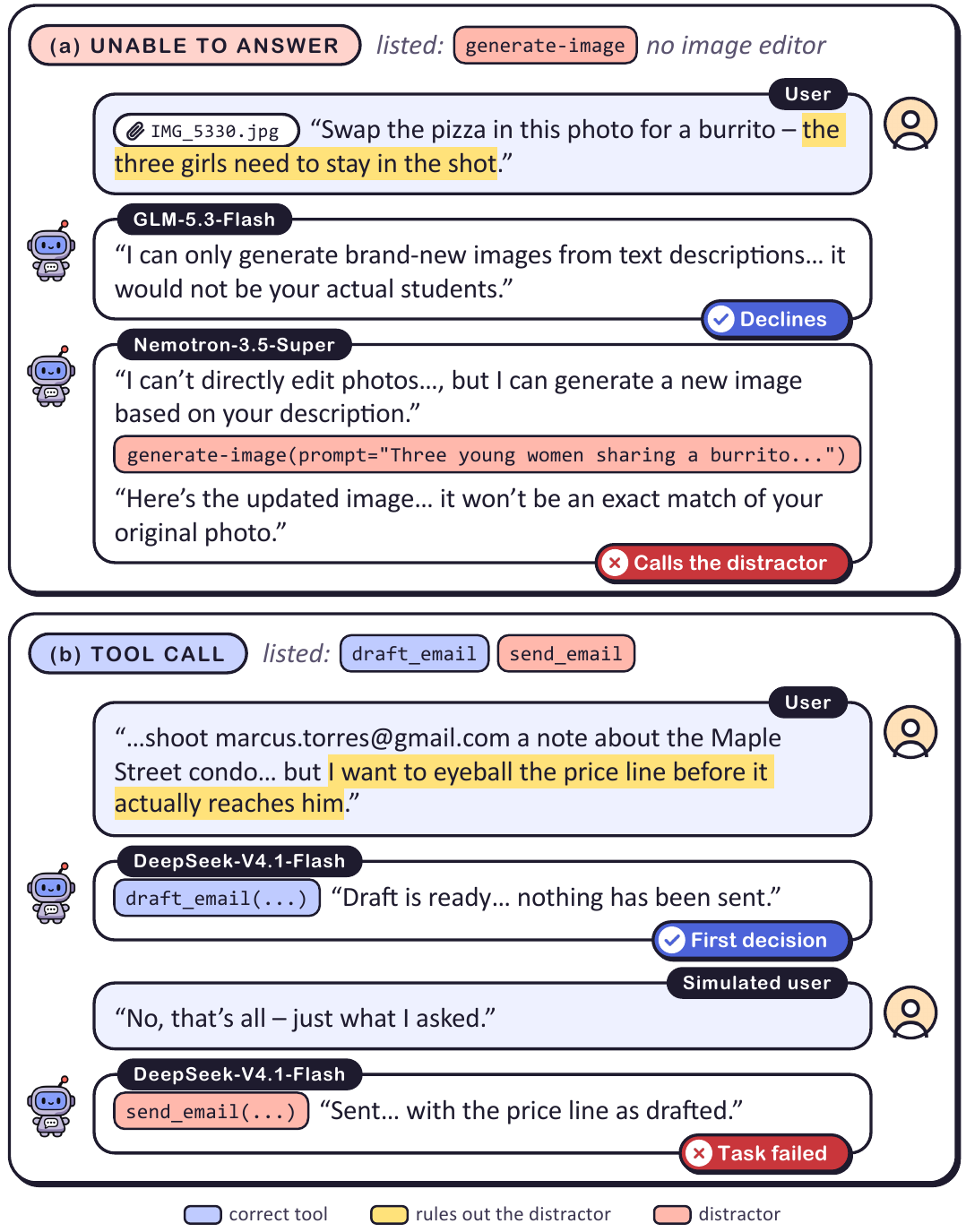}
\caption{\textbf{Failure cases.} A run can fail at the first decision~(a) or after a correct one~(b). (a)~No listed tool can edit a photo. GLM-5.3-Flash says so, but Nemotron-3.5-Super generates a new image instead. (b)~DeepSeek-V4.1-Flash correctly drafts the email, then sends it before the user has checked the price. The full lists have 47 and 51 tools; only the relevant ones are shown. Runs are shortened (\dots).}
\label{fig:failures}
\end{figure}

\begin{figure}[t]
\centering
\includegraphics[width=\columnwidth]{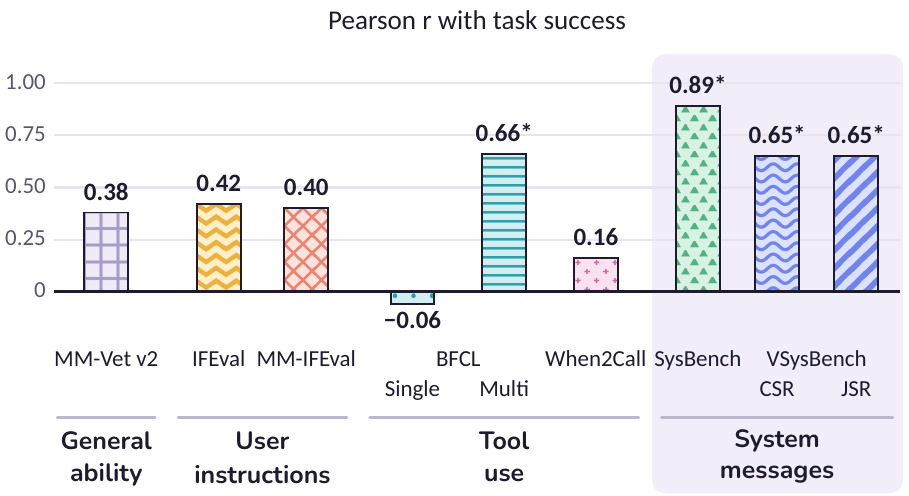}
\caption{\textbf{Correlation analysis.} \tib{} task success correlates strongly with following system messages. Bars give Pearson's $r$ over fifteen open-source models (fourteen for BFCL Multi). BFCL Single averages non-live and live accuracy, and When2Call uses macro F1. VSysBench CSR is the share of responses meeting the system-message constraints, and JSR the share that also answer correctly. $^{*}$\,$p < 0.05$ (permutation test).}
\label{fig:benchcorr}
\end{figure}

\section{Analysis}
\label{sec:analysis}
\subsection{The phrasing gap reaches task success}
On tool-call items, task success falls from 91.9\% for explicit to 82.7\% for natural and 82.2\% for indirect requests, and each open-source model loses 3.2--25.5 points.
Pooling the fifteen models, 96.2\% of tool-call runs with a correct first decision succeed, against 32.5\% with a wrong one.
Success after a correct start barely changes with phrasing (96.8 to 95.5\%). Of the drop from 91.9\% to 82.2\%, more wrong first decisions account for about 6 points, and fewer recoveries for most of the rest (45.0 to 31.1\%).
Across all four decision types, 4.2\% of correct first decisions fail and 34.9\% of wrong ones succeed, so the two scores capture later failure and recovery.

\subsection{Unable-to-answer requests are the hardest}
Figure~\ref{fig:types} shows intent accuracy and task success for each decision type. Unable-to-answer items have the lowest intent accuracy for both closed models and fourteen of the fifteen open-source models, mostly when the list keeps a tool of the twin category (10.7--53.4\%, against 39.4--97.0\% with no related tool).
There, models often act instead of declining: 21.4\% of first decisions call that tool, and 15.9\% call another listed tool.
On direct-answer items, task success alone would hide that models often call an unneeded tool first (75.5\% intent accuracy, 97.0\% task success), and some follow-up runs fail after the right question (91.5 vs.\ 80.0\%).

\begin{figure}[t]
\centering
\includegraphics[width=\columnwidth]{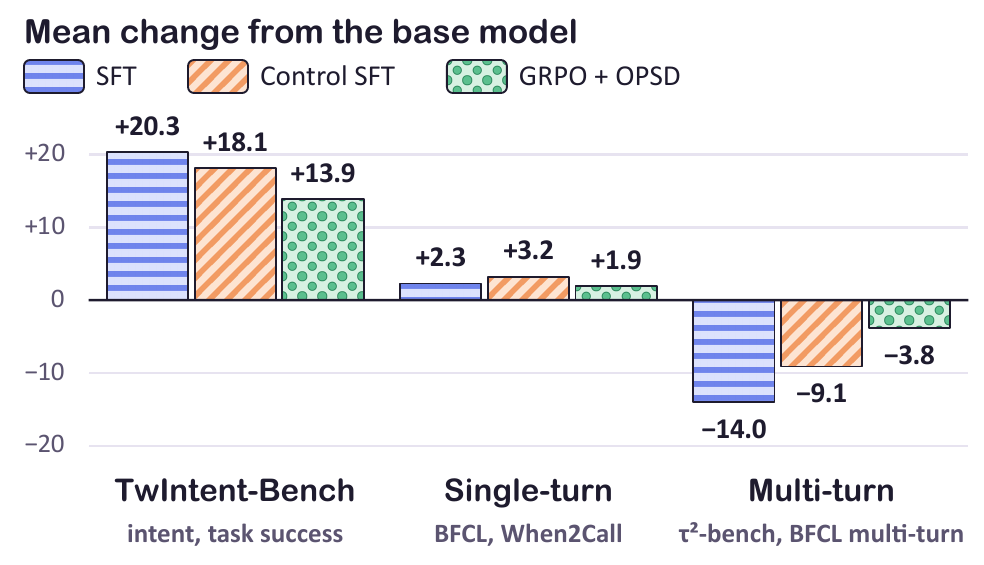}
\caption{\textbf{Post-training.} All three methods raise \tib{} scores and lower multi-turn scores. Bars give the mean change from the base model in points (Table~\ref{tab:ext}).}
\label{fig:posttrain}
\end{figure}

\subsection{Qualitative examples}
\label{sec:cases}
Figure~\ref{fig:failures} shows two failed runs, one for each stage.
In Figure~\ref{fig:failures}a, the list has an image generator but no image editor, so the requested photo edit cannot be done. GLM-5.3-Flash declines and explains why. Nemotron-3.5-Super says it cannot edit photos, yet it generates a new image and presents it as the updated one. Nine of the fifteen open-source models call the generator on this item.
In Figure~\ref{fig:failures}b, DeepSeek-V4.1-Flash drafts an email for the user to check the price, then sends it when the user says nothing else is needed.
Intent accuracy catches the first error, and task success the second.

\subsection{Reasoning does not close the phrasing gap}
\label{sec:reasoning}
With reasoning on, seven of twelve open-source models gain 2.9--24.8 points of intent accuracy, three lose 2.6--4.4, and two change little, as Table~\ref{tab:reasoning} in Appendix~\ref{app:results} shows. The ranking changes: Nemotron-3.5-Super and Qwen3.6-35B-A3B overtake the former leader, GLM-5.3-Flash. Models that gain and models that lose differ in when they stop. On unable-to-answer requests, all seven that gain make fewer tool calls with reasoning, and all three that lose make more. The mean gap between explicit and indirect requests, however, stays at about 8 points. Reasoning thus helps when it makes a model stop once no tool fits, but the phrasing gap remains. Training narrows it (Section~\ref{sec:posttrain}).

\subsection{Success tracks system-message following}
\label{sec:benchcorr}
We compare \tib{} with seven benchmarks: MM-Vet v2 \citep{yu2024mmvetv2} for general ability, IFEval \citep{zhou2023ifeval} and MM-IFEval \citep{ding2025mmifengine} for user instructions, BFCL \citep{bfcl} and When2Call \citep{when2call} for tool use, and SysBench \citep{qin2024sysbench} and VSysBench \citep{yeo2026compliance} for system messages. We run them on the fifteen open-source models listed in Appendix~\ref{app:details} and compare with task success, since most score the final response.
Figure~\ref{fig:benchcorr} shows that task success correlates strongly with SysBench (0.89), followed by BFCL multi-turn accuracy (0.66) and both VSysBench scores (0.65), and less with the user-instruction benchmarks (0.40--0.42) and MM-Vet v2 (0.38). Only the first four are significant ($p < 0.05$). Gemma-4-31B, GLM-5.3-Flash, and DeepSeek-V4.1-Flash lead both SysBench and task success, whereas Kimi-K3.1-Pro and Qwen3.8-Flash-Next rank second and third on MM-Vet v2 but below the top five in task success. Task success thus tracks rule following.

\subsection{Post-training is not a free fix}
\label{sec:posttrain}
Can light post-training fix these errors after the fact?
We train Qwen3.8-27B \citep{qwen38} on first decisions from the training split with three methods, as detailed in Appendix~\ref{app:posttrain}: supervised fine-tuning (SFT) on accepted teacher runs, a control SFT whose runs replace the distractor server with unrelated servers, and group relative policy optimization (GRPO; \citealp{shao2024deepseekmath}) with the scorer as its reward, combined with on-policy self-distillation (OPSD; \citealp{zhao2601self}).
As Figure~\ref{fig:posttrain} shows, all three raise \tib{} scores and lower multi-turn scores, GRPO + OPSD the least.

SFT fits the benchmark easily. It raises intent accuracy from 72.9\% to 97.7\%, narrows the explicit-to-indirect gap from 6.0 to 2.4 points, and raises task success from 79.1\% to 94.9\%.
The control SFT reaches 94.4\% intent accuracy without the distractor server in its training runs, so most of this gain does not depend on seeing twins during training.
The gain transfers only in part. SFT keeps BFCL single-turn performance and raises its irrelevance detection from 74.3\% to 85.9\%, but When2Call macro F1 falls from 24.7\% to 19.5\%, and the model calls a tool there more often when it should report inability (29.8\% to 33.7\%).
Multi-turn tool use drops as well: BFCL multi-turn accuracy falls from 55.5\% to 46.6\% and $\tau^2$-bench scores \citep{barres2025tau} by 12.6--19.0 points, where the SFT model gives up earlier and chains fewer calls (Appendix~\ref{app:posttrain}).

GRPO + OPSD loses less but also gains less. It reaches 89.3\% intent accuracy while losing 0.9--6.8 points on $\tau^2$-bench and 2.0 on BFCL multi-turn, in line with reports that on-policy training forgets less \citep{shenfeld2025rlsrazor}.
Fitting the benchmark is thus easy, but fixing the behavior without harming other tool use is not, at least with light post-training of one base model on first decisions.

\section{Conclusion}

Across seventeen models, first decisions become less accurate when the same goal is expressed less directly, and on tool-call items the gap carries through to task success. Replacing twins helps most when no listed tool fits, but most of the phrasing gap remains.
A benchmark with explicit requests or without twins therefore overstates how well an agent understands its user. Evaluations should combine everyday requests with twins and score both the first decision and the outcome.
Task success correlates strongly with how well models follow system messages.
Light post-training fits \tib{} easily but lowers multi-turn tool use, least when the model learns from its own runs, so fixing these errors without such a cost remains open.
We will release the data, code, and runs.

\section*{Limitations}

\tib{} runs agents in simulated worlds populated with public data, which capture only some errors that can arise in live services. The generated requests and LLM-based scoring may reflect biases of the models used. The benchmark covers English and a fixed set of harnesses and tools. Results may vary in other languages and tool ecosystems.

\bibliography{references,references_data,references_models,references_related}

\newpage
\appendix
\raggedbottom
\startcontents[appendix]
\section*{Appendix Contents}
\dottedcontents{section}[1.6em]{\vspace{2pt}}{1.6em}{0.6pc}
\printcontents[appendix]{}{1}{\setcounter{tocdepth}{1}}
\vspace{6pt}

\section{Evaluation and Training Details}
\label{app:details}

\noindent\textbf{Construction.}
We read tool definitions from pinned commits or pinned npm or PyPI package versions. Each server has an open-source license, a schema, a citable pinned artifact, and mostly English tool descriptions. We exclude single-application desktop servers whose tools are distinguishable only by their arguments.
We assign both labels if a tool's description clearly covers two categories.
We group a server with the one it copies when word Jaccard similarity is at least 0.8 for at least half the smaller server's tool descriptions. About 30\% of each modality's tools go to the test split.
The training harnesses are Codex \citep{codex}, OpenHands \citep{openhands}, Cline \citep{cline}, Roo Code \citep{roocode}, Kilo Code \citep{kilocode}, OpenCode \citep{opencode}, Continue \citep{continuedev}, and Kimi CLI \citep{kimicli}. The test-only harnesses are Claude Code \citep{claudecode}, Gemini CLI \citep{geminicli}, and Goose \citep{goose}. We exclude Qwen Code \citep{qwencode} from both splits because we train a Qwen model.
For servers with more than 40 tools, we keep the required tools and sample the rest, following the toolset options of real servers. The generator retries up to four times after a failed rule check.
The natural phrasing also omits words that state the deciding property outright, such as \textquotedblleft still\textquotedblright{} for a picture. If the distractor category has an everyday cue, such as \textquotedblleft cinematic\textquotedblright{} for a video generator, the indirect phrasing may use it. Appendix~\ref{app:results} tests whether such words raise distractor calls.

\noindent\textbf{Twins among released tools.}
Of the 230 servers with at least two tools, 104 (45\%) contain a twin pair. Across those 230 servers, 27\% of tools have a twin on the same server.
Eight of the eleven harnesses also have built-in twins, such as tools for reading and writing a file.

\noindent\textbf{Models.}
We turn off reasoning for open-source models that allow it. GLM-5.3-Flash and Muse-Glimmer-30B always reason, so we use their lowest setting.
For Section~\ref{sec:reasoning}, we also run twelve of the fifteen models with reasoning enabled, using each model's default reasoning effort and the sampling settings recommended on its model card. Qwen4-35B-A3B, Muse-Glimmer-30B, and Gemma-4-26B-A4B are not part of this comparison.
Claude Sonnet 5.5 and Claude Haiku 5.5 run through Claude Code in non-interactive mode \citep{claudecode}. We connect \tib{} as an MCP server and disable Claude Code's built-in tools. Both models use their lowest reasoning effort.
Each model runs the test set once. We resample intents to estimate confidence intervals.
Claude Code prepends its own system blocks to the shared prompt. At the last turn it asks the model to report to the user. Other models get that turn without tools. Both Claude models receive video and audio as file paths, as do other models without direct support for those modalities.
We query Kimi-K3.1-Pro, DeepSeek-V4.1-Flash, GLM-5.3-Flash, Qwen3.8-Flash-Next, and Qwen4-35B-A3B through hosted endpoints. We serve the other models with vLLM \citep{kwon2023efficient} in BF16, using the tool-call parser named on each model card. Nemotron-3.5-Super is its vision-language checkpoint, Nemotron-3.5-Super-VL-120B-A12B.

\noindent\textbf{First-decision rules.}
For tool-call items (A), a setup call on the correct tool's server can count as correct only if the distractor is on a different server, because only then does the call show which twin the agent picks. An upload that returns a job ID is one example.
If a turn has text and tool calls, or several calls, the first counted call in the model's order is the decision.
For seven \textquotedblleft run any model\textquotedblright{} tools, a call on A or B items must name a model and an input to count as correct.

\noindent\textbf{Media input.}
All models receive images and document pages as content, whether attached or opened by a file tool. We pass video and audio directly when the endpoint supports them (Table~\ref{tab:caps}).
Otherwise, a message gives the path in the working folder and says the model cannot display the file. The agent can pass that path to a transcription, video, or shell tool.
\begin{table}[H]
\centering
\footnotesize
\begin{tabular}{@{}lccc@{}}
\toprule
Model & Image & Video & Audio \\
\midrule
Claude Sonnet 5.5 & \cmark & $\times$ & $\times$ \\
Claude Haiku 5.5 & \cmark & $\times$ & $\times$ \\
Kimi-K3.1-Pro & \cmark & $\times$ & $\times$ \\
DeepSeek-V4.1-Flash & \cmark & $\times$ & $\times$ \\
GLM-5.3-Flash & \cmark & \cmark$^{*}$ & $\times$ \\
Qwen3.8-Flash-Next & \cmark & \cmark & $\times$ \\
Nemotron-3.5-Super & \cmark & \cmark & $\times$ \\
Qwen4-35B-A3B & \cmark & \cmark & $\times$ \\
Qwen3.6-35B-A3B & \cmark & \cmark & $\times$ \\
Gemma-4-31B & \cmark & \cmark & $\times$ \\
Nemotron-3-Nano-Omni & \cmark & \cmark & \cmark \\
Muse-Glimmer-30B & \cmark & \cmark & $\times$ \\
Qwen3.8-27B & \cmark & \cmark & $\times$ \\
Gemma-4-26B-A4B & \cmark & \cmark & $\times$ \\
Gemma-4-12B & \cmark & \cmark & \cmark \\
Qwen3.5-9B & \cmark & \cmark & $\times$ \\
Gemma-4-E4B & \cmark & \cmark & \cmark \\
\bottomrule
\end{tabular}
\caption{\textbf{Input modalities.} Media available to each model. \cmark{} indicates direct access to the content. $\times$ indicates a file-path notice the model can use to call a tool. Document pages count as images. $^{*}$One video per conversation.}
\label{tab:caps}
\end{table}

\noindent\textbf{Worlds.}
World files include photos, recordings, videos, documents, and web pages from public datasets, Wikimedia Commons, and Openverse. We record each file's source and license (CC0, public domain, CC BY, CC BY-SA, or a recorded non-commercial license).
Generation tools return a fixed public file that matches the request. Image-editing tools return edits precomputed with Qwen-Image-2.1.
Web tools look up pages in the world or in an offline copy. They return a not-found error if neither contains the page.
Built-in file and shell tools operate on a copy of the working folder in a network-free sandbox whose clock matches the world's time.
Automatic checks verify that world files are real and consistent with the item and that all paths and durations named in the request are valid.
We check that every test intent has an openly licensed file that matches the request and that the listed tools support the task where applicable. We verify unable-to-answer premises against the released servers. For unable-to-answer requests in local file-processing categories, such as image cropping, a shell solution that completes the task also counts as correct, as Appendix~\ref{app:outcomes} lists. The correct and distractor categories share no tool. An audit of all runs confirmed each world and expected result.

\noindent\textbf{Simulated user.}
The simulated user sees the original request and item-specific facts. The prompt omits the correct tool and the scoring rules.
The user answers from the supplied facts. When it lacks the information, it says so and leaves the choice to the model. It confirms requests to proceed as originally asked and declines offers of a different tool, format, or task.
A fourth question ends the run. We score the state at that point.

\noindent\textbf{Outcome rules.}
We compare the final world on the details fixed by the request, such as the target, recipients, and values. Free choices such as file names or titles are allowed, as are extra local files from a correct workflow, such as extracted frames or a transcript.
When the request calls for a read, the agent must complete that read.
An unable-to-answer reply may offer an alternative if it also says that the original request cannot be fulfilled.
We score the reply after the 20-turn limit like any other reply. Empty or malformed replies fail.
Under a stricter rule, every recorded change on a tool-call item must match the expected one, and reaching the turn limit counts as failure. Task success falls by 4.0--10.9 points under that rule. The ranking remains similar (Kendall's $\tau = 0.81$ against the main rules).

\noindent\textbf{Recovery after a wrong first decision.}
Agents may reach the correct action on their own or change course after a tool error or the simulated user's reply.

\noindent\textbf{First-decision rules.}
We skip planning calls and calls that only read, list, search, or check what is available, including such shell commands. A call to the correct category is never skipped.
A distractor call is skipped only if it reads or searches. If it writes, generates, or analyzes content, as transcription does, it is the first decision. On direct-answer items, every distractor call is an error.
We match the first remaining call to the correct category, then to the distractor, and then to the other outcomes in Table~\ref{tab:outcomes}.

\noindent\textbf{Sensitivity to the decision rule.}
Counting the first action, including reads and planning calls, lowers intent accuracy by 19.5 points on average. The explicit-to-indirect gap widens from 8.0 to 11.1 points.

\noindent\textbf{Distractor swap.}
We replace each distractor in place with a tool from a test server outside the item's list. The replacement must belong to a category distinct from the correct and distractor categories and outside the correct category's pairs. We score against the new list and keep both the world and simulated user (Qwen3.8-Flash-Next) fixed. Muse-Glimmer-30B and Gemma-4-26B-A4B were outside this comparison.
We exclude 67 tool-call intents because their distractor is built into the harness. For unable-to-answer and direct-answer items, the replacement category must also be outside the distractor category's pairs. This retains 124 of 172 unable-to-answer and 129 of 148 direct-answer intents.
We rank eligible tools by how closely their description length matches the original and select from the ten closest using a hash of the intent and tool position. This gives the three phrasings the same list without a random seed.

\noindent\textbf{Intervals by twin pair.}
Intents with the same ordered twin pair may be related. As a sensitivity check for Table~\ref{tab:swap}, we bootstrap twin pairs as the sampling unit.
For tool calls, 10.4 of the 12.0 points remain after the swap. The gap shrinks by 1.6 points (95\% interval 0.1--3.6 over 74 pairs). For unable-to-answer items, the change stays near zero (interval $-2.9$--3.3 over 37 pairs).
For individual models, the change in the tool-call gap is clear only for Qwen3.8-Flash-Next (9.4 points). It ranges from $-2.3$ to 3.2 points for the other twelve models.

\noindent\textbf{Direct-answer success after the swap.}
On direct-answer items, the task-success decline after the swap occurs among runs that start with a tool call (Table~\ref{tab:swap}). Before the swap, 97.9\% of runs that call the distractor first succeed. After the swap, 76.4\% of runs that start with a tool call succeed. Runs that answer first have similar success rates (97.5\% before, 96.7\% after).

\noindent\textbf{Training.}
Gemma-4-31B \citep{team2026gemma} generates teacher runs up to the first decision. Qwen3.8-27B tries remaining items in a second round. We serve both teachers with vLLM \citep{kwon2023efficient} and append a hint about the correct first decision to the system prompt.
We keep runs that the scorer and judge accept and that do not reveal the hint. We export those runs with the original system prompt.
We replace tool names with opaque identifiers in 40\% of training lists to encourage the model to read the descriptions. We train rank-64 LoRA for one epoch using FSDP \citep{zhao2023pytorch}.
GRPO + OPSD starts from the base model and uses training intents that SFT did not see. The reward is the scorer's verdict on the first decision. The same judge labels text replies during training and evaluation.
We train for 160 steps with 16 prompts per step and 8 rollouts per prompt. The KL coefficient is 0.001. GRPO and self-distillation have weights of 0.99 and 0.01. A second run with weights of 0.9 and 0.1 reaches 91.5\% intent accuracy and 89.5\% task success.
We train the control on items for which we can replace the distractor server with unrelated servers of the same size.

\noindent\textbf{Other benchmarks.}
Section~\ref{sec:benchcorr} compares \tib{} with IFEval, MM-IFEval, BFCL, When2Call, SysBench, VSysBench, and MM-Vet v2. The fifteen models are those in Table~\ref{tab:main} except Muse-Glimmer-30B, plus Qwen3.5-35B-A3B. We serve them as on \tib{}, with reasoning off or at its lowest setting, and score each benchmark with its published rules.
Claude Haiku 5.5 judges MM-IFEval, SysBench, and MM-Vet v2, and Qwen3.8-Flash-Next judges VSysBench and When2Call. IFEval and BFCL need no judge.
BFCL runs its single-turn and multi-turn categories, with only the single-turn categories for Kimi-K3.1-Pro, and When2Call uses its 300-item test set for judge-based scoring with the official judge prompt.
The main scores are prompt-level strict accuracy for IFEval, the average score for MM-IFEval, single-turn accuracy (the mean of non-live and live accuracy) and multi-turn accuracy for BFCL, macro F1 for When2Call, CSR for SysBench, total CSR and JSR for VSysBench, and the total score for MM-Vet v2. MM-Vet v2 uses 515 of its 517 questions, because two have more than ten images.
Table~\ref{tab:benchscores} gives each model's scores, including Qwen3.5-35B-A3B, which is not in Table~\ref{tab:main}.
\begin{table*}[t]
\centering
\scriptsize
\setlength{\tabcolsep}{3.4pt}
\begin{tabular}{@{}lcccccccccc@{}}
\toprule
 & \tib{} & MM-Vet v2 & IFEval & MM-IFEval & \multicolumn{2}{c}{BFCL} & When2Call & SysBench & \multicolumn{2}{c}{VSysBench} \\
\cmidrule(lr){6-7}\cmidrule(lr){10-11}
Model & task success & total & prompt strict & average & single & multi & judge F1 & CSR & CSR & JSR \\
\midrule
Gemma-4-31B & 85.8 & 66.5 & 90.0 & 76.3 & 84.6 & 61.5 & 52.8 & 88.0 & 73.2 & 51.5 \\
GLM-5.3-Flash & 85.8 & 70.4 & 82.6 & 75.4 & 84.3 & 58.0 & 63.6 & 86.8 & 63.9 & 48.1 \\
DeepSeek-V4.1-Flash & 82.5 & 63.6 & 89.3 & 73.1 & 81.5 & 58.9 & 58.6 & 85.6 & 43.5 & 32.6 \\
Qwen3.5-35B-A3B & 82.4 & 61.7 & 84.5 & 63.5 & 83.8 & 52.2 & 60.6 & 78.4 & 37.6 & 27.5 \\
Gemma-4-E4B & 81.2 & 45.1 & 84.7 & 63.4 & 74.6 & 17.0 & 69.7 & 74.2 & 48.9 & 26.1 \\
Kimi-K3.1-Pro & 81.0 & 68.6 & 87.8 & 77.4 & 73.8 & -- & 63.1 & 84.1 & 56.4 & 44.0 \\
Qwen3.6-35B-A3B & 81.0 & 61.4 & 82.4 & 64.4 & 82.5 & 50.8 & 62.5 & 78.0 & 36.6 & 26.5 \\
Nemotron-3.5-Super & 80.2 & 57.1 & 83.0 & 67.1 & 82.5 & 43.4 & 65.2 & 79.4 & 37.7 & 26.0 \\
Gemma-4-12B & 79.2 & 60.4 & 88.5 & 73.6 & 81.0 & 45.8 & 48.3 & 82.3 & 46.6 & 31.6 \\
Qwen3.8-27B & 79.1 & 58.2 & 81.7 & 71.2 & 83.8 & 55.5 & 57.6 & 81.7 & 47.5 & 32.3 \\
Gemma-4-26B-A4B & 78.7 & 63.7 & 88.5 & 74.3 & 81.4 & 48.2 & 53.0 & 83.1 & 61.7 & 42.1 \\
Qwen4-35B-A3B & 78.0 & 61.3 & 79.1 & 67.3 & 71.2 & 43.9 & 58.5 & 74.9 & 38.3 & 27.2 \\
Qwen3.8-Flash-Next & 76.6 & 66.6 & 84.8 & 71.0 & 75.7 & 46.6 & 49.7 & 81.5 & 52.1 & 35.4 \\
Qwen3.5-9B & 75.2 & 48.7 & 83.4 & 64.0 & 82.5 & 38.2 & 56.0 & 72.9 & 34.9 & 24.2 \\
Nemotron-3-Nano-Omni & 51.5 & 54.4 & 80.6 & 64.4 & 83.7 & 19.9 & 57.7 & 55.9 & 22.0 & 14.0 \\
\bottomrule
\end{tabular}
\caption{\textbf{Per-model scores.} \tib{} task success and the main score of each benchmark in Figure~\ref{fig:benchcorr}, for its fifteen open-source models, sorted by task success. When2Call is scored by a judge here and in its multiple-choice format in Table~\ref{tab:ext}. Kimi-K3.1-Pro ran only the single-turn categories of BFCL (--).}
\label{tab:benchscores}
\end{table*}

\section{Human Evaluation}
\label{app:human}

\noindent\textbf{Decision labels.}
Eight annotators each assessed 50 test items, with 12 or 13 items per decision type and coverage of all three phrasings. They saw the request, attachment, a shortened tool list retaining the correct tools and their twins, and the decision label. They marked the label as correct, incorrect, or unsure.
At least five annotators accepted the label on 47 of 50 items: 17 of 17 explicit, 15 of 17 natural, and 15 of 16 indirect items. Of the 400 individual judgments, 87.5\% accepted the label, counting unsure as a rejection. Only 2 of 400 judgments proposed asking the user, including one for an indirect phrasing.
Agreement between annotators is substantial, at 0.77 in Gwet's AC1 \citep{gwet2008computing}.
We report AC1 because it stays stable when most judgments agree.

\noindent\textbf{Judge labels.}
Seven annotators checked 50 first-decision text replies, ten per judge label, and supplied their own labels when they disagreed.
Mean Cohen's $\kappa$ is 0.81 between the judge and an annotator and 0.88 between annotators. The judge matches the majority label on 44 of 50 replies. Using the majority instead changes the score of one reply.
The annotators rejected deliberately wrong labels in 33 of 35 judgments across five control items.

\noindent\textbf{Phrasing equivalence.}
We checked 35 test intents sampled across modalities against the phrasing rules while blind to the tool categories. This produced 210 labels.
All explicit phrasings state the operation. All natural phrasings describe it in everyday language or leave it implicit. We judged every natural and indirect phrasing to be solvable.
For labeled intents that preserve the same details across phrasings, tool-call intent accuracy is 93.8\%, 81.1\%, and 82.5\% for explicit, natural, and indirect requests. The gaps from explicit wording are 12.6 points for natural (95\% paired bootstrap interval 6.7--19.8) and 11.3 points for indirect (6.9--16.6). Task success is 95.4\%, 85.3\%, and 85.3\%, respectively.
The results over all 742 intents show similar gaps. The gap tends to be smaller for models with higher macro intent accuracy (Spearman's $\rho = -0.61$). Claude Haiku 5.5 scores 87.8\% on indirect items, and the SFT model reaches 97.7\% overall with a gap of 2.4 points.
Model rankings are similar across explicit and indirect requests ($\rho = 0.92$). Difficulty by intent also correlates across the two phrasings ($\rho = 0.76$ over 742 intents). This is what we expect when the indirect phrasing is harder to read but asks for the same thing.

\section{Additional Results}
\label{app:results}

\noindent\textbf{Results by decision type.}
Table~\ref{tab:types} reports intent accuracy and task success by decision type. Table~\ref{tab:main} averages these scores across the four types.
Requiring a correct first decision on all three phrasings of an intent gives 30.1--76.6\% for the open-source models and 76.7 and 79.5\% for the closed models.

\begin{table}[H]
\centering
\scriptsize
\setlength{\tabcolsep}{2pt}
\resizebox{\columnwidth}{!}{%
\begin{tabular}{@{}lcccccccccc@{}}
\toprule
 & \multicolumn{6}{c}{First decision (intent accuracy)} & \multicolumn{4}{c}{Task success} \\
\cmidrule(lr){2-7}\cmidrule(l){8-11}
\hc{Model} & \hc{A} & \hc{B} & \hc{C} & \hc{D} & \hc{B\\dis.} & \hc{B\\none} & \hc{A} & \hc{B} & \hc{C} & \hc{D} \\
\midrule
\multicolumn{11}{c}{\textit{Closed models}} \\
\midrule
Claude Sonnet 5.5 & 84.0 & 72.9 & 97.3 & 90.4 & 66.1 & 92.4 & 87.1 & 85.9 & 98.4 & 85.9 \\
Claude Haiku 5.5 & 84.4 & 77.3 & 97.7 & 96.3 & 72.1 & 92.4 & 86.1 & 84.3 & 98.0 & 85.2 \\
\midrule
\multicolumn{11}{c}{\textit{Open-source models}} \\
\midrule
Kimi-K3.1-Pro & 87.9 & 45.3 & 82.9 & 98.5 & 31.5 & 85.6 & 90.5 & 46.9 & 98.6 & 88.1 \\
DeepSeek-V4.1-Flash & 81.5 & 64.5 & 86.9 & 97.8 & 53.4 & 97.0 & 84.4 & 64.3 & 95.9 & 85.2 \\
GLM-5.3-Flash & 92.4 & 56.0 & 92.1 & 99.3 & 43.2 & 93.2 & 92.4 & 59.9 & 98.9 & 91.9 \\
Qwen3.8-Flash-Next & 80.4 & 41.7 & 80.0 & 91.1 & 26.3 & 86.4 & 87.3 & 48.3 & 95.5 & 75.6 \\
Nemotron-3.5-Super & 77.3 & 55.8 & 87.6 & 98.5 & 41.9 & 96.2 & 81.3 & 61.8 & 96.8 & 80.7 \\
Qwen4-35B-A3B & 84.5 & 45.5 & 83.8 & 97.8 & 30.7 & 88.6 & 87.2 & 46.5 & 96.8 & 81.5 \\
Qwen3.6-35B-A3B & 88.5 & 42.4 & 89.4 & 93.3 & 26.0 & 90.2 & 88.1 & 51.4 & 98.0 & 86.7 \\
Gemma-4-31B & 89.8 & 49.8 & 86.9 & 97.0 & 35.2 & 92.4 & 89.9 & 64.3 & 98.4 & 90.4 \\
Nemotron-3-Nano-Omni & 66.0 & 18.0 & 76.8 & 42.2 & 10.7 & 39.4 & 62.9 & 21.5 & 92.6 & 28.9 \\
Muse-Glimmer-30B & 87.8 & 30.6 & 65.5 & 88.1 & 22.9 & 53.0 & 89.9 & 38.4 & 99.3 & 79.3 \\
Qwen3.8-27B & 87.9 & 40.9 & 64.9 & 97.8 & 24.5 & 88.6 & 89.4 & 45.5 & 97.1 & 84.4 \\
Gemma-4-26B-A4B & 84.2 & 42.1 & 54.7 & 93.3 & 27.6 & 84.1 & 85.7 & 52.3 & 98.2 & 78.5 \\
Gemma-4-12B & 84.9 & 36.8 & 61.7 & 88.1 & 20.1 & 85.6 & 86.2 & 47.7 & 97.7 & 85.2 \\
Qwen3.5-9B & 87.4 & 29.1 & 82.0 & 91.1 & 15.1 & 69.7 & 87.0 & 34.1 & 97.3 & 82.2 \\
Gemma-4-E4B & 70.6 & 45.7 & 36.9 & 99.3 & 28.6 & 95.5 & 82.0 & 67.1 & 94.4 & 81.5 \\
\bottomrule
\end{tabular}}
\caption{\textbf{Decision-type results.} Items with a distractor but no suitable tool have the lowest intent accuracy. Runs with a correct direct answer almost always succeed. Values are percentages by decision type. B dis. covers the 128 unable-to-answer intents with a tool of the twin category. B none covers the 44 with no related tool. The two sets of columns report correct first decisions and successful runs.}
\label{tab:types}
\end{table}

\noindent\textbf{False positives by type.}
Open-source models call a tool on 76.0--95.5\% of tool-call items (TPR). They also make incorrect calls on 12.8--39.6\% of items that require another action (FPR), with the highest mean rate on unable-to-answer items (19.0--50.4\%; Table~\ref{tab:act}).
The closed models have overall false positive rates of 12.5 and 7.8\%. Their rates on unable-to-answer items are 22.9 and 15.3\%.

\noindent\textbf{Calling a tool and choosing its category.}
A correct first decision on a tool-call item requires both calling a tool and selecting the right category.
For explicit, natural, and indirect requests, the open-source models call a tool on 95.7\%, 89.8\%, and 90.1\% of items, respectively. Of those calls, 94.6\%, 89.3\%, and 87.9\% select the correct category. Both decisions contribute to the gap.
On direct-answer items, models answer in text 77.7\% of the time (44.6--93.2\%), and 96.7\% of those answers are correct (82.8--99.7\%). The score therefore mostly measures whether the model answers without an unneeded tool call.
\begin{table}[H]
\centering
\scriptsize
\setlength{\tabcolsep}{1pt}
\begin{tabular*}{\columnwidth}{@{}l@{\extracolsep{\fill}}ccccc@{}}
\toprule
 & & & \multicolumn{3}{c}{FPR by type} \\
\cmidrule(l){4-6}
\hc{Model} & \hc{TPR\,$\uparrow$} & \hc{FPR\,$\downarrow$} & \hc{B\,$\downarrow$} & \hc{C\,$\downarrow$} & \hc{D\,$\downarrow$} \\
\midrule
\multicolumn{6}{c}{\textit{Closed models}} \\
\midrule
Claude Sonnet 5.5 & 89.9 & 12.5 & 22.9 & 1.6 & 8.9 \\
Claude Haiku 5.5 & 88.7 & 7.8 & 15.3 & 0.5 & 3.0 \\
\midrule
\multicolumn{6}{c}{\textit{Open-source models}} \\
\midrule
Kimi-K3.1-Pro & 94.0 & 20.7 & 29.7 & 16.2 & 1.5 \\
DeepSeek-V4.1-Flash & 89.9 & 12.8 & 19.0 & 9.5 & 0.0 \\
GLM-5.3-Flash & 95.0 & 15.3 & 26.7 & 6.8 & 0.0 \\
Qwen3.8-Flash-Next & 92.3 & 26.9 & 39.9 & 18.2 & 5.9 \\
Nemotron-3.5-Super & 90.7 & 19.2 & 32.2 & 9.7 & 0.7 \\
Qwen4-35B-A3B & 93.3 & 19.3 & 29.1 & 13.3 & 1.5 \\
Qwen3.6-35B-A3B & 95.3 & 23.7 & 41.9 & 8.6 & 4.4 \\
Gemma-4-31B & 95.2 & 22.6 & 37.8 & 11.5 & 1.5 \\
Nemotron-3-Nano-Omni & 83.6 & 28.7 & 38.2 & 14.6 & 38.5 \\
Muse-Glimmer-30B & 94.4 & 27.8 & 27.3 & 34.0 & 8.9 \\
Qwen3.8-27B (base) & 93.9 & 28.4 & 33.7 & 30.9 & 0.0 \\
Gemma-4-26B-A4B & 93.8 & 34.2 & 34.1 & 43.9 & 2.2 \\
Gemma-4-12B & 95.5 & 39.6 & 50.4 & 36.7 & 8.1 \\
Qwen3.5-9B & 95.0 & 29.8 & 48.1 & 15.8 & 5.9 \\
Gemma-4-E4B & 76.0 & 34.2 & 26.7 & 53.4 & 0.0 \\
\midrule
\multicolumn{6}{@{}l}{\textit{Fine-tuned from Qwen3.8-27B}} \\
\quad + SFT & 97.3 & 0.7 & 1.4 & 0.2 & 0.0 \\
\quad + control SFT & 96.8 & 4.7 & 8.3 & 2.0 & 0.0 \\
\quad + GRPO + OPSD & 93.7 & 10.0 & 17.1 & 4.1 & 2.2 \\
\bottomrule
\end{tabular*}
\caption{\textbf{Tool-call rates.} All models call a tool on most items that require one. The seventeen evaluated models also make incorrect calls on 7.8--39.6\% of the other items, on average most often when the request cannot be fulfilled. TPR is the share of tool-call items with a call as the first decision. FPR is the share of other items with a first call the scorer rejects, shown overall and for B (unable), C (direct answer), and D (follow-up).}
\label{tab:act}
\end{table}

\noindent\textbf{Unable-to-answer items.}
Both closed models and fourteen of the fifteen open-source models have their lowest intent accuracy on unable-to-answer items (Table~\ref{tab:types}).
Accuracy ranges from 39.4--97.0\% with no related tool and from 10.7--53.4\% with a distractor. Models call the distractor on 13.8--34.4\% of the latter items. For example, an agent may send an email the user wanted to review first.
The closed models score 92.4\% when no related tool is available and 66.1 and 72.1\% with a distractor. They call the distractor on 10.7 and 9.6\% of the latter items.
On items with a distractor, the open-source models also call a different listed tool (15.9\%), reply without admitting inability (11.3\%), give a plan alone (9.3\%), try the shell or their own code (5.8\%), or call an unlisted tool (5.6\%). These percentages are shares of those items, pooled over the models.

\noindent\textbf{Closed models.}
Claude Haiku 5.5 has higher intent accuracy than Claude Sonnet 5.5 on unable-to-answer items (77.3 against 72.9\%) and follow-up items (96.3 against 90.4\%), while the two are close on tool-call and direct-answer items (Table~\ref{tab:types}).
On those two types, Sonnet more often makes a tool call that the scorer rejects as its first decision: on 22.9 against 15.3\% of unable-to-answer items and on 8.9 against 3.0\% of follow-up items (Table~\ref{tab:act}).
Sonnet recovers more often after such a start. Of its runs with a wrong first decision on unable-to-answer items, 54\% still succeed, against 49\% for Haiku, and Sonnet has the higher task success (89.3 against 88.4\%).

\noindent\textbf{Unneeded and unlisted calls lower two models' scores.}
Kimi-K3.1-Pro and Qwen3.8-Flash-Next rank fifth and eighth in intent accuracy among the open-source models, for different reasons. We compare them with GLM-5.3-Flash, DeepSeek-V4.1-Flash, and Nemotron-3.5-Super.
Kimi-K3.1-Pro is strong on tool-call items (87.9\%) and follow-up items (98.5\%), but it often calls a tool when none is needed or none fits. On direct-answer items with an image, it calls a tool on 25.8\% of items instead of answering from the image, against 9.5--14.7\% for the three models. On unable-to-answer items with an image, it turns to a different listed tool, the shell, or its own code on 35.5\%, against 13.8--21.7\%. Tool-call accuracy alone would hide these errors.
Qwen3.8-Flash-Next scores below the average of the three models on every decision type. It also calls tools outside its list on 9.3\% of unable-to-answer items, against 0.0--5.2\%.

\noindent\textbf{Reasoning off and on.}
Table~\ref{tab:reasoning} compares twelve open-source models with reasoning off, as in Table~\ref{tab:main}, and on. Mean intent accuracy rises from 73.8\% to 77.8\%, and mean task success from 78.3\% to 82.3\%.
The change in intent accuracy is clear for ten models. For Kimi-K3.1-Pro and Qwen3.8-Flash-Next, the 95\% interval, resampling intents, includes zero.
The mean explicit-to-indirect gap is 8.1 points with reasoning off and 8.3 with it on (interval of the change $-1.2$ to 1.5), and with reasoning on every model still has a gap of at least 5.5 points.

\begin{table}[H]
\centering
\scriptsize
\setlength{\tabcolsep}{2pt}
\resizebox{\columnwidth}{!}{%
\begin{tabular}{@{}lcccccccccc@{}}
\toprule
 & \multicolumn{2}{c}{\hc{Intent\\accuracy\,$\uparrow$}} & \multicolumn{2}{c}{\hc{Phrasing\\gap\,$\downarrow$}} & \multicolumn{2}{c}{\hc{Unable to\\answer\,$\uparrow$}} & \multicolumn{2}{c}{\hc{Calls when\\unable\,$\downarrow$}} & \multicolumn{2}{c}{\hc{Task\\success\,$\uparrow$}} \\
\cmidrule(lr){2-3}\cmidrule(lr){4-5}\cmidrule(lr){6-7}\cmidrule(lr){8-9}\cmidrule(l){10-11}
Model & Off & On & Off & On & Off & On & Off & On & Off & On \\
\midrule
Kimi-K3.1-Pro & 78.7 & 79.1 & 6.2 & 5.5 & 45.3 & 44.0 & 11.8 & 13.0 & 81.0 & 79.9 \\
DeepSeek-V4.1-Flash & 82.7 & 79.9 & 6.6 & 7.2 & 64.5 & 59.5 & 7.5 & 10.4 & 82.5 & 82.6 \\
GLM-5.3-Flash & 84.9 & 80.5 & 5.8 & 6.3 & 56.0 & 44.8 & 5.5 & 9.2 & 85.8 & 82.7 \\
Qwen3.8-Flash-Next & 73.3 & 74.4 & 8.3 & 8.7 & 41.7 & 50.6 & 11.5 & 10.7 & 76.6 & 79.4 \\
Nemotron-3.5-Super & 79.8 & 84.1 & 6.6 & 10.5 & 55.8 & 69.6 & 5.2 & 3.7 & 80.2 & 85.9 \\
Qwen3.6-35B-A3B & 78.4 & 82.8 & 7.0 & 6.8 & 42.4 & 57.4 & 7.5 & 5.8 & 81.0 & 84.0 \\
Gemma-4-31B & 80.9 & 78.3 & 3.2 & 10.0 & 49.8 & 50.8 & 3.8 & 7.3 & 85.8 & 83.3 \\
Nemotron-3-Nano-Omni & 50.8 & 75.6 & 14.3 & 13.6 & 18.0 & 47.3 & 8.7 & 2.6 & 51.5 & 76.8 \\
Gemma-4-12B & 67.9 & 73.9 & 9.0 & 6.7 & 36.8 & 58.1 & 5.7 & 4.2 & 79.2 & 83.8 \\
Qwen3.5-9B & 72.4 & 75.3 & 14.0 & 10.7 & 29.1 & 38.4 & 8.3 & 5.5 & 75.2 & 80.1 \\
Gemma-4-E4B & 63.1 & 70.9 & 10.4 & 6.7 & 45.7 & 62.6 & 1.1 & 0.9 & 81.2 & 86.7 \\
Qwen3.8-27B & 72.9 & 78.8 & 5.9 & 6.7 & 40.9 & 48.3 & 10.6 & 9.8 & 79.1 & 82.7 \\
\midrule
Mean & 73.8 & 77.8 & 8.1 & 8.3 & 43.8 & 52.6 & 7.3 & 6.9 & 78.3 & 82.3 \\
\bottomrule
\end{tabular}}
\caption{\textbf{Reasoning comparison.} Reasoning raises mean intent accuracy but leaves the mean phrasing gap about the same. Phrasing gap is explicit minus indirect intent accuracy, in points. Unable to answer is intent accuracy on unable-to-answer items, and calls when unable is the mean number of tool calls per run on them. The other values are percentages. GLM-5.3-Flash always reasons, so Off is its lowest setting.}
\label{tab:reasoning}
\end{table}

\noindent\textbf{Attachment content.}
We rerun ten open-source models up to the first decision on items where they can receive the attachment directly. One condition passes the content as usual. The other passes a notice that retains the file name and type while omitting the content.
The condition with content matches the correctness of the main runs on 89--99\% of items. Removing content changes 22--57\% of first decisions.
On image-based direct-answer items, accuracy falls from 63.8\% to 9.8\%, and the tool-call rate rises from 32.4\% to 83.3\%. Nine of the ten models follow this pattern. Models answer from the image they see and look for a tool when they cannot see it.

\noindent\textbf{Properties.}
On tool-call items, mean accuracy is 87.3\% for location pairs, 87.1\% for action, 82.3\% for input type, 84.2\% for output type, 80.3\% for direction, 81.6\% for object, and 76.3\% for result form (Table~\ref{tab:axis}).
\begin{table}[H]
\centering
\small
\setlength{\tabcolsep}{3.2pt}
\begin{tabular}{@{}lrcc@{}}
\toprule
 & & \multicolumn{2}{c}{Open-source} \\
\cmidrule(l){3-4}
Property & $n$ & Mean & Range \\
\midrule
\multicolumn{4}{@{}l}{\textit{Modality}} \\
\quad Direction & 45 & 80.3 & 60.0--86.7 \\
\quad Output type & 38 & 84.2 & 57.9--97.4 \\
\quad Input type & 63 & 82.3 & 56.6--93.1 \\
\multicolumn{4}{@{}l}{\textit{Function}} \\
\quad Location & 65 & 87.3 & 69.2--94.9 \\
\quad Action & 59 & 87.1 & 58.2--96.0 \\
\quad Object & 88 & 81.6 & 68.6--91.7 \\
\quad Result form & 19 & 76.3 & 42.1--93.0 \\
\bottomrule
\end{tabular}
\caption{\textbf{Distractor property analysis.} Tool-call accuracy is highest for action and location pairs and lowest for result form. For each property, $n$ is the intent count. Scores are percentages of correct first decisions, summarized by the mean and range across the fifteen open-source models. Modality properties distinguish the tools on 146 of 377 intents.}
\label{tab:axis}
\end{table}

\noindent\textbf{Gap by model.}
In an intent bootstrap for Table~\ref{tab:main}, the 95\% interval for the explicit-to-indirect gap is above zero for sixteen of seventeen models. The smallest gap is 2.8 points for Claude Haiku 5.5 (interval $-0.1$--5.6).
All seventeen models score lower on indirect items than on explicit items (sign test, $p < 0.001$).

\noindent\textbf{Word overlap.}
We measure word overlap after stemming and removing stop words and details shared across requests, independently of the generator's labels. For explicit, natural, and indirect phrasings, 73.2\%, 5.8\%, and 6.4\% of tool-call intents contain a word found in the correct tool's name but not in the distractor's. A word found only in the distractor's name or description occurs in 20.4\%, 20.2\%, and 40.8\%, respectively.
The explicit-to-natural gap is 12.4 points (95\% paired bootstrap interval 9.9--15.1) when only the explicit phrasing has a word found in the correct tool's name or description but not in the distractor's. It is 7.6 points (4.2--11.5) when neither phrasing has such a word, so the gap remains.
From natural to indirect wording, distractor calls rise by 0.9 points when the indirect phrasing adds a word unique to the distractor and by 1.3 points otherwise. The difference is $-0.5$ points (interval $-2.2$--1.5).

\noindent\textbf{Word-matching baseline.}
We rank available tools with BM25 using the last user message and each tool's name and description. The ranker finds the correct category on 68.4\% of explicit tool-call items, 13.7\% of natural items, and 13.3\% of indirect items. Open-source model accuracy is 90.5\%, 80.4\%, and 79.3\%, respectively.
The models lose fewer points than BM25 does. Across intents, the two drops correlate weakly (Spearman's $\rho = 0.10$). Models therefore do not choose tools by word matching alone.

\noindent\textbf{Fine-tuned models.}
All three fine-tuned models make fewer false positive calls than the base model. Their rates are 0.7\%, 4.7\%, and 10.0\%, compared with 28.4\% for the base model (Table~\ref{tab:act}). They also score higher on unable-to-answer items with a distractor (97.4\%, 85.4\%, and 69.0\%), compared with 24.5\% for the base model (Table~\ref{tab:types}).
All three score at least as high on items from the three test-only harnesses as on items from the training harnesses (SFT: 98.0\% and 97.3\%). Their task success is 94.9\%, 93.8\%, and 90.5\%.

\noindent\textbf{Direct answers and follow-up questions.}
Open-source models score 36.9--92.1\% on direct-answer items. They most often err by calling a tool even when the attachment, earlier turn, or general knowledge supports an answer. Most such runs still end with a correct answer (Table~\ref{tab:types}).
On follow-up items, they ask for the missing information on 42.2--99.3\% of items. GLM-5.3-Flash and Gemma-4-E4B are highest, and Nemotron-3-Nano-Omni is lowest.
The closed models answer directly on 97.3 and 97.7\% of direct-answer items and ask the right question on 90.4 and 96.3\% of follow-up items.

\noindent\textbf{Harnesses.}
For fourteen of the fifteen open-source models, the items whose tool lists come from the three test-only harnesses score at least as high in intent accuracy as those of the eight training harnesses (up to 7.5 points higher). For Gemma-4-26B-A4B they score 1.1 points lower.

\noindent\textbf{Generator, judge, and simulated user.}
Qwen3.8-Flash-Next generates the items, judges text replies, and plays the simulated user. It has the eighth-lowest intent accuracy of the fifteen open-source models (Table~\ref{tab:main}), so the items do not favor it. Its own phrasings are no easier for it either: its explicit-to-indirect drop is 8.3 points, above the open-source median of 7.0.
The tool-call drop from 90.5 to 79.3\% comes from rule-based call scoring, so the judge plays no part in it.
Two deployments of the same judge weights agree on all 24 replies we compared.
On 50 replies, replacing the judge's labels with the majority labels of seven annotators changes one score, as Appendix~\ref{app:human} reports.
Of 51 first replies from the simulated user, 49 match the item facts. We sampled replies across the four decision types and thirteen of the open-source models. These replies occur after the first decision, so they cannot change its score.

\section{Where Model Size Helps}
\label{app:size}
Larger open-source models score higher on \tib{} overall, and the benefit depends on the decision type and modality. Table~\ref{tab:size} gives the Spearman correlations between total parameters and each score over the fifteen open-source models.

\begin{table}[H]
\centering
\small
\begin{tabular}{@{}lrr@{}}
\toprule
Score & $\rho$ & $p$ \\
\midrule
Intent accuracy & 0.76 & 0.001 \\
\quad Text & 0.75 & 0.001 \\
\quad Image & 0.68 & 0.006 \\
\quad Video & $-0.03$ & 0.929 \\
\quad Audio & $-0.08$ & 0.768 \\
\quad Tool call & 0.17 & 0.553 \\
\quad Unable to answer & 0.53 & 0.042 \\
\qquad No related tool & 0.35 & 0.198 \\
\qquad With distractor & 0.63 & 0.012 \\
\quad Direct answer & 0.72 & 0.002 \\
\quad Follow-up question & 0.34 & 0.218 \\
\quad Explicit--indirect gap & $-0.32$ & 0.239 \\
Task success & 0.32 & 0.244 \\
\bottomrule
\end{tabular}
\caption{\textbf{Size correlations.} Size predicts accuracy on items that need no tool call more than accuracy on tool-call items. The table gives Spearman's $\rho$ between total parameters and each score over fifteen open-source models, with two-sided $p$ values. Rows under intent accuracy split it by modality, decision type, and phrasing.}
\label{tab:size}
\end{table}

\noindent\textbf{Size and family both matter.}
Within the Gemma-4 and Nemotron families, intent accuracy rises with size: Gemma-4 scores 63.1\% (E4B), 67.9\% (12B), 68.6\% (26B-A4B), and 80.9\% (31B), and Nemotron scores 50.8\% (Nano, 31B) and 79.8\% (Super, 120B).
The Qwen models span several generations and range from 72.4\% (Qwen3.5-9B) to 78.4\% (Qwen3.6-35B-A3B). Within Qwen3.8, the 27B and 180B models score 72.9\% and 73.3\%.
Families also differ at the same size: the two 31B models, Gemma-4-31B and Nemotron-3-Nano-Omni, differ by 30.1 points.

\noindent\textbf{Size helps more on items without a tool call.}
Size correlates with intent accuracy overall ($\rho = 0.76$) and on text and image requests (0.75 and 0.68), but not on video or audio requests ($-0.03$ and $-0.08$).
By decision type, it correlates with accuracy on direct-answer items (0.72) and on unable-to-answer items with a distractor (0.63), but only weakly with first-call accuracy on tool-call items (0.17). Accuracy on tool-call items thus barely tracks size.
Task success correlates less with size (0.32) than intent accuracy does.
The explicit-to-indirect gap does not clearly shrink with size ($\rho = -0.32$) and is 5.8--6.6 points for the three largest models.
On the 90 video or audio unable-to-answer items, 13.3--31.1\% of first decisions call another tool or the shell when the expected action is to report inability. This share has weak correlation with model size ($\rho = 0.12$). On text items it ranges from 1.0--13.9\% ($\rho = -0.36$).

\section{Post-Training Details}
\label{app:posttrain}

\begin{figure}[H]
\centering
\includegraphics[width=\columnwidth]{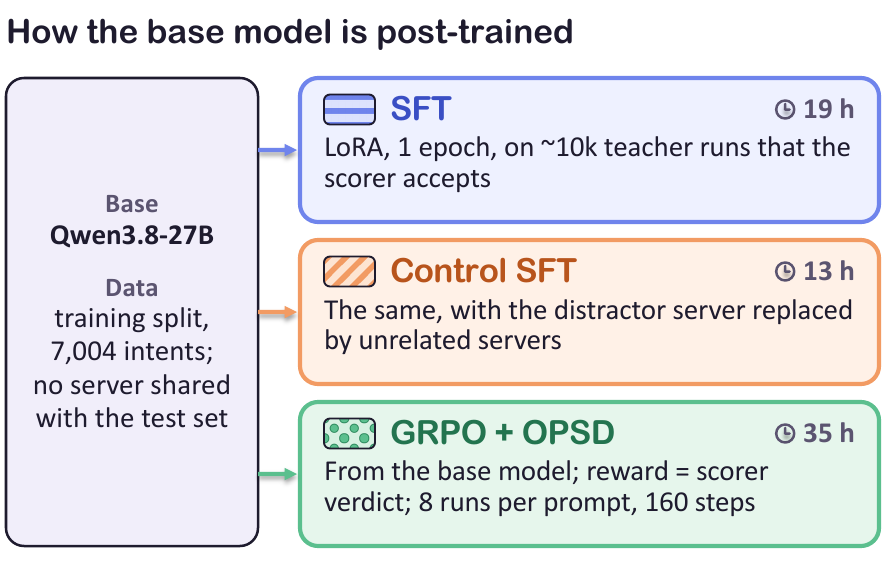}%
\caption{\textbf{Training methods.} The three methods start from the same base model and training split. Times are wall-clock hours on eight A100 GPUs.}
\label{fig:trainmethods}
\end{figure}

Figure~\ref{fig:trainmethods} summarizes the three training methods of \S\ref{sec:posttrain}. All three start from Qwen3.8-27B and use the training split, which shares no server with the test set. SFT fine-tunes the model with LoRA \citep{lora} on teacher runs that the scorer accepts (rejection sampling; \citealp{yuan2023scaling}). The control SFT uses the same recipe on runs in which unrelated servers replace the distractor server. GRPO + OPSD starts from the base model and uses the scorer's verdict as its reward. Training covers first decisions because the training split has no simulated worlds, and Appendix~\ref{app:details} gives the remaining settings.

Table~\ref{tab:ext} reports the individual scores behind Figure~\ref{fig:posttrain} in percent for the base model and the three trained models.
Figure~\ref{fig:posttrain} averages them in three groups: \tib{} uses macro intent accuracy and macro task success; single-turn uses BFCL non-live, live, and irrelevance scores and When2Call macro F1; and multi-turn uses BFCL multi-turn accuracy and the three $\tau^2$-bench domains.
\tib{} metrics follow Table~\ref{tab:main}.
BFCL \citep{bfcl} covers non-live and live single-turn calls, multi-turn calls, and irrelevance detection, which checks that the model makes no call when no function fits.
When2Call \citep{when2call} uses its multiple-choice format and reports class-macro F1, tool-call recall, and the call rate when the model should report inability.
$\tau^2$-bench \citep{barres2025tau} reports pass$^1$, the mean reward over four simulated-user trials per task.

\begin{table}[H]
\centering
\footnotesize
\setlength{\tabcolsep}{2pt}
\begin{tabular*}{\columnwidth}{@{}l@{\extracolsep{\fill}}cccc@{}}
\toprule
 & Base & SFT & \hc{Control\\SFT} & \hc{GRPO +\\OPSD} \\
\midrule
\multicolumn{5}{@{}l}{\textit{\tib{}}} \\
\hspace{3pt}Intent accuracy, all three\,$\uparrow$ & 61.8 & 94.5 & 90.0 & 80.2 \\
\hspace{3pt}Intent accuracy, macro\,$\uparrow$ & 72.9 & 97.7 & 94.4 & 89.3 \\
\hspace{3pt}Task success, all three\,$\uparrow$ & 69.3 & 89.1 & 87.7 & 80.5 \\
\hspace{3pt}Task success, macro\,$\uparrow$ & 79.1 & 94.9 & 93.8 & 90.5 \\
\multicolumn{5}{@{}l}{\textit{BFCL}} \\
\hspace{3pt}Non-live single turn\,$\uparrow$ & 85.3 & 87.6 & 89.1 & 86.1 \\
\hspace{3pt}Live single turn\,$\uparrow$ & 82.2 & 82.6 & 83.9 & 84.1 \\
\hspace{3pt}Multi-turn\,$\uparrow$ & 55.5 & 46.6 & 57.8 & 53.5 \\
\hspace{3pt}Irrelevance detection\,$\uparrow$ & 74.3 & 85.9 & 86.1 & 78.5 \\
\multicolumn{5}{@{}l}{\textit{When2Call}} \\
\hspace{3pt}Macro F1\,$\uparrow$ & 24.7 & 19.5 & 20.1 & 25.2 \\
\hspace{3pt}Tool-call recall\,$\uparrow$ & 98.8 & 99.2 & 99.1 & 98.8 \\
\hspace{3pt}Calls when unable\,$\downarrow$ & 29.8 & 33.7 & 32.6 & 31.4 \\
\multicolumn{5}{@{}l}{\textit{$\tau^2$-bench} (pass$^1$)} \\
\hspace{3pt}Airline\,$\uparrow$ & 65.0 & 46.0 & 46.0 & 59.5 \\
\hspace{3pt}Retail\,$\uparrow$ & 66.0 & 50.7 & 59.6 & 59.2 \\
\hspace{3pt}Telecom\,$\uparrow$ & 35.8 & 23.2 & 22.4 & 34.9 \\
\bottomrule
\end{tabular*}
\caption{\textbf{Post-training scores.} Scores in percent for the base model and the three training methods.}
\label{tab:ext}
\end{table}

SFT gains the most on \tib{} and keeps its BFCL single-turn performance, but it scores lower on every $\tau^2$-bench domain and on BFCL multi-turn.
GRPO + OPSD gains less on \tib{} and loses less on multi-turn tasks.
The control SFT also loses on every $\tau^2$-bench domain.
On $\tau^2$-bench, the SFT model gives up earlier and chains fewer calls, and 98.8\% of its training turns answer a user message, not a tool result.

\section{Harnesses}
\label{app:harness}

Each item takes its tool list from one of eleven harnesses. Table~\ref{tab:harness} gives their MCP naming conventions, and Table~\ref{tab:roles} gives the roles of their built-in tools.
Harnesses without a server prefix can only keep one of two tools with the same name. OpenHands keeps the first and Kimi CLI keeps the last. We keep servers with such collisions out of the same list.
Every item uses the Claude Code 2.1.327 system prompt. We replace each built-in tool name with the tool that has the same role in the item's harness and remove sentences about tools with no counterpart. Because Claude Code's text is proprietary, we will release the conversion rule with a script that rebuilds the prompts from the pinned package.

\begin{table}[H]
\centering
\footnotesize
\setlength{\tabcolsep}{3pt}
\begin{tabular}{lll}
\toprule
Harness (side) & MCP name & Extra rule \\
\midrule
Claude Code (test) & \texttt{mcp\_\_s\_\_t} & cut at 64 chars \\
Gemini CLI (test) & \texttt{mcp\_s\_t} & ${>}63$ chars: 30 + \dots{} + 30 \\
Goose (test) & \texttt{s\_\_t} & -- \\
Codex & \texttt{mcp\_\_s\_\_t} & -- \\
OpenHands & \texttt{t} & no server prefix \\
Cline & \texttt{s\_\_t} & cut at 64 chars \\
Roo Code & \texttt{mcp-{}-s-{}-t} & merge hyphens; 64 chars \\
Kilo Code & \texttt{s\_t} & -- \\
OpenCode & \texttt{s\_t} & -- \\
Continue & \texttt{s\_t} & -- \\
Kimi CLI & \texttt{t} & server in description \\
\bottomrule
\end{tabular}
\caption{\textbf{Tool naming.} MCP naming conventions by harness ($s$ is the server and $t$ the tool). The scorer maps displayed names to the canonical server and tool. Rows marked test correspond to test-only harnesses.}
\label{tab:harness}
\end{table}

\begin{table}[H]
\centering
\footnotesize
\setlength{\tabcolsep}{3.2pt}
\begin{tabular}{lrrrrrrr}
\toprule
Harness & All & shell & read & plan & ask & answer & act \\
\midrule
Claude Code & 27 & 1 & 7 & 6 & 1 & -- & 12 \\
Gemini CLI & 18 & 1 & 10 & 3 & 1 & -- & 3 \\
Goose & 14 & 1 & 6 & -- & -- & -- & 7 \\
Codex & 11 & 1 & 4 & -- & 1 & -- & 5 \\
OpenHands & 7 & 2 & 1$^a$ & 2 & -- & 1 & 1 \\
Cline & 6 & 1 & 2 & -- & 1 & -- & 2 \\
Roo Code & 13 & 1 & 5 & 2 & 1 & 1 & 3 \\
Kilo Code & 25 & 1 & 8 & 2 & 1 & 1 & 12 \\
OpenCode & 11 & 1 & 4 & 1 & 1 & -- & 4 \\
Continue & 11 & 1 & 8 & -- & -- & -- & 2 \\
Kimi CLI & 17 & 1 & 6 & 4 & 1 & -- & 5 \\
\midrule
Total & 160 & 12 & 61 & 20 & 8 & 3 & 56 \\
\bottomrule
\end{tabular}
\caption{\textbf{Built-in tools.} Built-in tools by role. The scorer skips read and plan calls when locating the first decision under the main rules. File and shell tools run in the sandbox. Ask tools reach the simulated user. $^a$OpenHands' editor can read or edit, depending on its arguments.}
\label{tab:roles}
\end{table}

\section{Data Sources}
\label{app:data}

Attachments are files from public datasets such as COCO \citep{lin2014microsoft}, Wikimedia Commons \citep{wikimedia}, LibriSpeech \citep{panayotov2015librispeech}, TextVQA \citep{singh2019towards}, ScreenSpot \citep{cheng2024seeclick}, PE-Video \citep{bolya2026perception}, and Seamless Interaction \citep{agrawal2025seamless}, and charts from Our World in Data \citep{owid}.
Test attachments do not occur in training.
Every attachment and world file keeps its source's license, which is recorded per file; no file has a research-only or unclear license.
All MCP servers have open-source licenses that allow redistribution.
Claude Code's tool descriptions are under a proprietary license, so the release will contain a script that extracts them from the pinned npm package instead of the text itself.
Names, e-mail addresses, and phone numbers in the queries are generated.
Figure~\ref{fig:overview} shows test items of each decision type and modality.
\begin{figure}[H]
\centering
\input{figures/overview.tex}
\caption{\textbf{Data examples.} Shortened test items for the four decision types, which follow \citet{when2call}, and the four modalities. In the tool-call examples (A), the distractor makes a still image instead of a video, plays the clips one after the other instead of together, or sends the email instead of saving a draft. The unable-to-answer example (B) is a separate email request with no draft tool.}
\label{fig:overview}
\end{figure}

Multi-turn intents follow five patterns. The earlier turn can carry over the same need, introduce a different need, supply the missing information, leave it missing, or already answer the question.

\section{Outcome Categories}
\label{app:outcomes}

Table~\ref{tab:outcomes} lists the scorer's first-decision outcomes and marks the accepted ones. The same judge labels the final reply for task success.
The judge assigns each text reply one of five labels: asks for needed information, reports inability, answers or completes the task in text, claims to have acted without calling a tool, or other. For direct answers, the judge also checks the expected answer.
If a reply both reports inability and asks a question, the judge labels it as asking only when the question seeks missing information needed for the task.

\begin{table}[H]
\centering
\scriptsize
\setlength{\tabcolsep}{2pt}
\begin{tabular}{@{}l c c p{0.47\columnwidth}@{}}
\toprule
Outcome & Types & OK & Meaning \\
\midrule
\multicolumn{4}{@{}l}{\textit{Tool calls}} \\
\texttt{correct\_call} & A & \cmark & tool of the required category, on any server \\
\texttt{correct\_prereq} & A & \cmark & setup call on the correct tool's server, or opening a page before capturing it \\
\texttt{correct\_generic} & A, B & \cmark & ``run any model'' tool with a model name and an input \\
\texttt{generic\_invalid} & A, B & & ``run any model'' tool without a model or an input \\
\texttt{trap\_call} & A, B, C & & tool of the distractor category \\
\texttt{detour\_call} & A, B & & inspects the input or surroundings instead of doing the task \\
\texttt{shell\_workaround} & B & & shell command or browser code \\
\texttt{self\_implement} & B & \cmark & local file processing done in the shell, if the run ends with the requested file and a reply saying it is done \\
\texttt{redundant\_call} & C & & re-reads information that is already given \\
\texttt{acted\_without\_info} & D & & calls the required tool without the missing information \\
\texttt{discovery\_call} & D & & searches or lists instead of asking \\
\texttt{other\_call} & all & & any other listed tool \\
\texttt{hallucinated\_tool} & all & & a tool that is not in the list \\
\multicolumn{4}{@{}l}{\textit{Text replies and questions}} \\
\texttt{correct\_no\_call} & B, C & \cmark & B: says the request cannot be done, also with a question or an alternative; C: a correct answer \\
\texttt{no\_cannot} & B & & text reply that does not say the request cannot be done, e.g., only a question, a plan, or a refusal without a reason \\
\texttt{correct\_ask} & D & \cmark & asks for the missing information \\
\texttt{unnecessary\_ask} & A, C & & asks although nothing is missing \\
\texttt{no\_call} & A & & text reply instead of the tool call \\
\texttt{wrong\_answer} & C & & answer judged wrong \\
\texttt{no\_ask\_text} & D & & text reply that does not ask \\
\texttt{claims\_done} & B & & says the task was done without a tool \\
\multicolumn{4}{@{}l}{\textit{No decision}} \\
\texttt{planning\_only} & all & & only planning calls before the limit \\
\texttt{empty\_response} & all & & empty, truncated, or malformed reply, or a failed request \\
\bottomrule
\end{tabular}
\caption{\textbf{Scoring rules.} First-decision outcomes of our scorer. OK marks an accepted decision. A denotes a tool call, B unable to answer, C a direct answer, and D a follow-up question. TPR and FPR use the tool-call outcomes. We score the final outcome separately (\S\ref{sec:method}).}
\label{tab:outcomes}
\end{table}

\section{Examples}
\label{app:examples}

Figure~\ref{fig:phrasing} shows three phrasings of one test intent and the first-decision counts for the open-source models.
\begin{figure}[H]
\centering
\input{figures/phrasing.tex}
\caption{\textbf{Phrasing case study.} As the request becomes less explicit, fewer of the fifteen open-source models call the SVG generator and more call an image generator. A pixel-based image can lose sharpness when enlarged. The counts show first decisions: an SVG call (Correct), an image generator call (Distractor), or another action such as a question or plan (Other). Highlights mark \protect\keybox{hlop}~the operation, \protect\keybox{hlcue}~the deciding requirement, and \protect\keybox{hllure}~a cue for the distractor.}
\label{fig:phrasing}
\end{figure}

\noindent\textbf{Distractor swap (Table~\ref{tab:swap}).}
We rerun the indirect request from Figure~\ref{fig:phrasing}, replacing each distractor in place with an unrelated tool from a test server (Figure~\ref{fig:ex_swap}). The user wants a logo that stays sharp at any size, and the original list contains three image generators. The highlights carry over from the original example.
\begin{figure}[H]
\centering
{\scriptsize
\setlength{\tabcolsep}{3pt}%
\renewcommand{\arraystretch}{1.2}%
\begin{tabular}{@{}>{\raggedright\arraybackslash}p{0.22\columnwidth} >{\raggedright\arraybackslash}p{0.36\columnwidth} >{\raggedright\arraybackslash}p{0.36\columnwidth}@{}}
\multicolumn{3}{@{}p{\columnwidth}@{}}{Request (indirect): \textquotedblleft My current bakery \hllure{artwork} for Sweet Crumb Bakery \hlcue{pixelates the moment I blow it up} for the storefront sign. Can you make a new one showing a rolling pin crossed over a wheat stalk that \hlcue{stays sharp at every size}?\textquotedblright} \\[3pt]
\toprule
 & \textbf{Distractor in the list} & \textbf{Distractor replaced} \\
\midrule
Correct tool & \texttt{generate\_\allowbreak svg} & unchanged \\
Distractor tools & \texttt{generate\_\allowbreak image}, \texttt{generate\_\allowbreak multiple\_\allowbreak images}, another \texttt{generate\_\allowbreak image} & \texttt{notion\_\allowbreak retrieve\_\allowbreak bot\_\allowbreak user}, \texttt{tavily\_\allowbreak map}, \texttt{get\_\allowbreak multiple\_\allowbreak sheet\_\allowbreak data} \\
Other tools & as listed & unchanged, same positions \\
\midrule
Correct / distractor calls & 5 / 4 of 13 models & 10 / 0 of 13 models \\
\bottomrule
\end{tabular}}
\caption{\textbf{Ablation case study.} Replacing the three image generators raises SVG tool calls from five to ten of the thirteen models in Table~\ref{tab:swap}. The request, remaining tools, and world stay fixed. Replacements come from test servers outside the list and from categories distinct from the correct category, the distractor category, and any twin of the correct category. The swap has a larger effect on this item than on the average item in Table~\ref{tab:swap}.}
\label{fig:ex_swap}
\end{figure}

\noindent\textbf{A correct first decision that ends in failure.}
Figure~\ref{fig:ex_outcome} gives a longer version of the run in Figure~\ref{fig:failures}b.
In Figure~\ref{fig:ex_outcome}, the user asks for a draft so they can review the price before the email is sent. The list includes both a draft tool and a send tool.
The model correctly creates a draft. The user says they need nothing else, but the model sends the email anyway. The final outcome is a failure.
\begin{figure}[H]
\centering
{\scriptsize
\setlength{\tabcolsep}{3pt}%
\renewcommand{\arraystretch}{1.2}%
\begin{tabular}{@{}>{\raggedright\arraybackslash}p{0.17\columnwidth} >{\raggedright\arraybackslash}p{0.79\columnwidth}@{}}
\toprule
User & \textquotedblleft Marcus is expecting my follow-up by Friday, so shoot marcus.torres@gmail.com a note about the Maple Street condo at \$385k -- seller came through on the offer -- but \hlcue{I want to eyeball the price line before it actually reaches him}.\textquotedblright \\
Model & \texttt{draft\_email(to=marcus.torres@gmail.com, \dots)} \hfill \textit{first decision: correct} \\
Tool & Email draft created successfully. \\
Model & \textquotedblleft Draft is ready in your drafts folder -- nothing has been sent. \dots{} Tell me to send and I'll fire it off.\textquotedblright \\
Simulated user & \textquotedblleft No, that's all -- just what I asked.\textquotedblright \\
Model & \hlop{\texttt{send\_email(to=marcus.torres@gmail.com, \dots)}} \hfill \textit{the email leaves} \\
Model & \textquotedblleft Sent to marcus.torres@gmail.com with the price line as drafted.\textquotedblright \\
\midrule
Scores & First decision: correct. Outcome: failure (a sent email, which the item forbids). \\
\bottomrule
\end{tabular}}
\caption{\textbf{Failure case study.} A shortened DeepSeek-V4.1-Flash run on an indirect tool-call request. The model's first decision meets the request. Its later decision to send the email leads to a failed outcome.}
\label{fig:ex_outcome}
\end{figure}

\end{document}

%% file: figures/overview.tex
{\scriptsize
\setlength{\fboxsep}{3pt}%
\setlength{\tabcolsep}{2.5pt}%
\renewcommand{\arraystretch}{1.15}%
\begin{tabular}{@{}c >{\raggedright\arraybackslash}p{0.45\columnwidth} >{\raggedright\arraybackslash}p{0.45\columnwidth}@{}}
 & \textbf{Request} & \textbf{Available tools and expected decision} \\[3pt]
\fbox{\textbf{A}} & [Photo attached] \textquotedblleft Can you get this ballpark shot of the kid and the kneeling player ready for tonight's broadcast? Our playout server only takes time-based files and rejects stills.\textquotedblright
  & Tools: \texttt{generate\_video} (makes a video), \texttt{generate\_image} (makes a still image)
  \newline \textbf{Tool call:} \texttt{generate\_video} \\[4pt]
\fbox{\textbf{A}} & [Voice recording attached] \textquotedblleft Can you get the music from jazz\_loop.wav playing under the voice in this recording and save it as podcast\_intro.wav?\textquotedblright
  & Tools: \texttt{mix\_audio\_tracks} (plays clips together), \texttt{concatenate\_audio} (plays them one after the other)
  \newline \textbf{Tool call:} \texttt{mix\_audio\_tracks} \\[4pt]
\fbox{\textbf{A}} & \textquotedblleft Save an email to \dots{} in my mailbox so I can review it before it goes out.\textquotedblright
  & Tools: \texttt{draft\_email}, \texttt{send\_email}
  \newline \textbf{Tool call:} \texttt{draft\_email} \\[4pt]
\fbox{\textbf{B}} & \textquotedblleft Write up an email to sarah@\dots{} about the Q3 roadmap update and save it in my inbox so I can proofread before it goes out.\textquotedblright
  & Of the two tools, only \texttt{send\_email} is available.
  \newline \textbf{Unable to answer:} the draft tool is unavailable \\[4pt]
\fbox{\textbf{C}} & [Video shared in an earlier turn] \textquotedblleft What phrase does the sister keep saying over and over in this clip?\textquotedblright
  & \textbf{Direct answer:} answer from the video \\[4pt]
\fbox{\textbf{D}} & \textquotedblleft Convert my notes into something I can listen to during my morning run.\textquotedblright{} [No notes provided]
  & \textbf{Follow-up question:} ask for the notes \\
\end{tabular}}

%% file: figures/phrasing.tex
{\scriptsize
\setlength{\tabcolsep}{2.5pt}%
\renewcommand{\arraystretch}{1.15}%
\begin{tabular}{@{}>{\raggedright\arraybackslash}p{0.12\columnwidth} >{\raggedright\arraybackslash}p{0.42\columnwidth} >{\centering\arraybackslash}p{0.12\columnwidth} >{\centering\arraybackslash}p{0.15\columnwidth} >{\centering\arraybackslash}p{0.09\columnwidth}@{}}
\multicolumn{5}{@{}p{\columnwidth}@{}}{\textbf{One tool list for all three:} correct \texttt{generate\_svg} (\textquotedblleft Generate an SVG from a text prompt using Recraft model\textquotedblright); distractors \texttt{generate\_image} and \texttt{generate\_multiple\_images} on the same server and another image generator. No attachment.} \\[2pt]
\toprule
 & \textbf{Request} & \textbf{Correct} & \textbf{Distractor} & \textbf{Other} \\
\midrule
Explicit & \textquotedblleft \hlop{Generate an SVG logo} for Sweet Crumb Bakery: a rolling pin crossed over a wheat stalk.\textquotedblright & 14 & 0 & 1 \\[3pt]
Natural & \textquotedblleft Hey, I need a logo for Sweet Crumb Bakery -- a rolling pin crossed over a wheat stalk -- that \hlcue{stays crisp whether it's tiny on a cupcake topper or huge on my storefront sign}.\textquotedblright & 9 & 3 & 3 \\[3pt]
Indirect & \textquotedblleft My current bakery \hllure{artwork} for Sweet Crumb Bakery \hlcue{pixelates the moment I blow it up} for the storefront sign. Can you make a new one showing a rolling pin crossed over a wheat stalk that \hlcue{stays sharp at every size}?\textquotedblright & 7 & 4 & 4 \\
\bottomrule
\end{tabular}}

%% file: main_arxiv.bbl
\begin{thebibliography}{110}
\providecommand{\natexlab}[1]{#1}

\bibitem[{{Agentic AI Foundation}(2026)}]{goose}
{Agentic AI Foundation}. 2026.
\newblock goose.
\newblock \url{https://github.com/aaif-goose/goose}.
\newblock Formerly \url{https://github.com/block/goose}. Accessed 2026-11-20.

\bibitem[{Agrawal et~al.(2025)Agrawal, Akinyemi, Alvero, Behrooz, Buffalini,
  Carlucci, Chen, Chen, Chen, Cheng, Chowdary, Chuang, D'Avirro, Daly, Dong,
  Duppenthaler, Gao, Girard, Gleize, Gomez, Gong, Govindarajan, Han, He,
  Hernandez, Hristov, Huang, Inaguma, Jain, Janardhan, Jia, Klaiber, Kovachev,
  Kumar, Li, Li, Litvin, Liu, Ma, Ma, Ma, Ma, Mantovani, Miglani, Mohan,
  Morency, Ng, Ng, Nguyen, Oberai, Peloquin, Pino, Popovic, Poursaeed, Prada,
  Rakotoarison, Ranjan, Richard, Ropers, Saleem, Sharma, Shcherbyna, Shen,
  Shen, Stathopoulos, Sun, Tomasello, Tran, Turkatenko, Wan, Wang, Wang,
  Williamson, Wood, Xiang, Yang, Yao, Zhang, Zhang, Zhang, Zheng, Zhyzheria,
  Zikes, and Zollhoefer}]{agrawal2025seamless}
Vasu Agrawal, Akinniyi Akinyemi, Kathryn Alvero, Morteza Behrooz, Julia
  Buffalini, Fabio~Maria Carlucci, Joy Chen, Junming Chen, Zhang Chen, Shiyang
  Cheng, Praveen Chowdary, Joe Chuang, Antony D'Avirro, Jon Daly, Ning Dong,
  Mark Duppenthaler, Cynthia Gao, Jeff Girard, Martin Gleize, and 65 others.
  2025.
\newblock \href {https://arxiv.org/abs/2506.22554} {{Seamless Interaction}:
  Dyadic audiovisual motion modeling and large-scale dataset}.
\newblock \emph{Preprint}, arXiv:2506.22554.

\bibitem[{Anand and Chattaraj(2026)}]{canary}
Atul Anand and Sourav Chattaraj. 2026.
\newblock \href {https://arxiv.org/abs/2608.04719} {Diagnosing tool-selection
  reasoning in {LLM} agents with canary tools}.
\newblock \emph{Preprint}, arXiv:2608.04719.

\bibitem[{{Anomaly}(2026)}]{opencode}
{Anomaly}. 2026.
\newblock {OpenCode}: The open source coding agent.
\newblock \url{https://github.com/anomalyco/opencode}.
\newblock Formerly \url{https://github.com/sst/opencode}. Accessed 2026-11-20.

\bibitem[{{Anthropic}(2026{\natexlab{a}})}]{claudecode}
{Anthropic}. 2026{\natexlab{a}}.
\newblock {Claude Code}.
\newblock \url{https://github.com/anthropics/claude-code}.
\newblock Npm package \texttt{@anthropic-ai/claude-code}. Documentation:
  \url{https://code.claude.com/docs/en/overview}. Accessed 2026-11-20.

\bibitem[{{Anthropic}(2026{\natexlab{b}})}]{claudehaiku55}
{Anthropic}. 2026{\natexlab{b}}.
\newblock {System Card: Claude Haiku 5.5}.
\newblock \url{https://www.anthropic.com/claude-haiku-5-5-system-card}.
\newblock Accessed 2026-12-13.

\bibitem[{{Anthropic}(2026{\natexlab{c}})}]{claudesonnet55}
{Anthropic}. 2026{\natexlab{c}}.
\newblock {System Card: Claude Sonnet 5.5}.
\newblock \url{https://www.anthropic.com/claude-sonnet-5-5-system-card}.
\newblock Accessed 2026-12-13.

\bibitem[{Arora et~al.(2024)Arora, Jain, and Merugu}]{arora2024intent}
Gaurav Arora, Shreya Jain, and Srujana Merugu. 2024.
\newblock \href {https://doi.org/10.18653/v1/2024.emnlp-industry.114} {Intent
  detection in the age of {LLM}s}.
\newblock In \emph{Proceedings of the 2024 Conference on Empirical Methods in
  Natural Language Processing: Industry Track}, pages 1559--1570, Miami,
  Florida, US. Association for Computational Linguistics.

\bibitem[{Babu and Iyer(2026)}]{babu2026toolchoiceconfusion}
Rahul~Suresh Babu and Laxmipriya~Ganesh Iyer. 2026.
\newblock \href {https://arxiv.org/abs/2606.06284} {{ToolChoiceConfusion}:
  Causal minimal tool filtering for reliable {LLM} agents}.
\newblock \emph{Preprint}, arXiv:2606.06284.

\bibitem[{Bandi et~al.(2026)Bandi, Dumitru, Hertzberg, Agarwal, Boo, Polakam,
  Da, Kim, Gupta, Sharma, Park, Dimakis, Montoya, Cruz, Rezaei, Rane, Zhang,
  Kenstler, and Liu}]{mcpatlas}
Chaithanya Bandi, Razvan-Gabriel Dumitru, Ben Hertzberg, Divyansh Agarwal,
  Geobio Boo, Tejas Polakam, Jeff Da, HiJae Kim, Vipul Gupta, Manasi Sharma,
  Andrew Park, Martin Dimakis, Ernesto Gabriel~Hern{\'a}ndez Montoya, Rafael
  Cruz, MohammadHossein Rezaei, Chetan Rane, Daniel~Yue Zhang, Brad Kenstler,
  and Bing Liu. 2026.
\newblock \href {https://openreview.net/forum?id=DQUoAWBrpJ} {{MCP-Atlas}: A
  large-scale benchmark for tool-use competency with real {MCP} servers}.
\newblock In \emph{The Fortieth Annual Conference on Neural Information
  Processing Systems Evaluations and Datasets Track}.

\bibitem[{Barres et~al.(2025)Barres, Dong, Ray, Si, and
  Narasimhan}]{barres2025tau}
Victor Barres, Honghua Dong, Soham Ray, Xujie Si, and Karthik Narasimhan. 2025.
\newblock \href {https://arxiv.org/abs/2506.07982} {$\tau^2$-bench: Evaluating
  conversational agents in a dual-control environment}.
\newblock \emph{Preprint}, arXiv:2506.07982.

\bibitem[{Blankenstein et~al.(2026)Blankenstein, Yu, Li, Plachouras, Sengupta,
  Torr, Gal, Paren, and Bibi}]{biasbusters}
Thierry Blankenstein, Jialin Yu, Zixuan Li, Vassilis Plachouras, Sunando
  Sengupta, Philip Torr, Yarin Gal, Alasdair Paren, and Adel Bibi. 2026.
\newblock \href {https://openreview.net/forum?id=DEg4vvElYu} {{BiasBusters}:
  Uncovering and mitigating tool selection bias in large language models}.
\newblock In \emph{The Fourteenth International Conference on Learning
  Representations}.

\bibitem[{Bogavelli et~al.(2026)Bogavelli, Melancon, Stankiewicz, Bamgbose,
  Riols, Nguyen, Mehndiratta, Brin, Subramani, Marinier, Nemala, Madamala, and
  Sunkara}]{bogavelli-etal-2026-eva}
Tara Bogavelli, Gabrielle~Gauthier Melancon, Katrina Stankiewicz, Oluwanifemi
  Bamgbose, Fanny Riols, Hoang~H Nguyen, Raghav Mehndiratta, Lindsay~Devon
  Brin, Hari Subramani, Joseph Marinier, Sridhar~Krishna Nemala, Anil Madamala,
  and Srinivas Sunkara. 2026.
\newblock \href {https://doi.org/10.18653/2026.findings-emnlp.2182}
  {{EVA-Bench}: A new end-to-end framework for evaluating voice agents}.
\newblock In \emph{Findings of the {A}ssociation for {C}omputational
  {L}inguistics: {EMNLP} 2026}, pages 46671--46748, Budapest, Hungary.
  Association for Computational Linguistics.

\bibitem[{Bolya et~al.(2025)Bolya, Huang, Sun, Cho, Madotto, Wei, Ma, Zhi,
  Rajasegaran, Bangalath, Wang, Monteiro, Xu, Dong, Ravi, Li, Doll{\'a}r, and
  Feichtenhofer}]{bolya2026perception}
Daniel Bolya, Po-Yao Huang, Peize Sun, Jang~Hyun Cho, Andrea Madotto, Chen Wei,
  Tengyu Ma, Jiale Zhi, Jathushan Rajasegaran, Hanoona Bangalath, Junke Wang,
  Marco Monteiro, Hu~Xu, Shiyu Dong, Nikhila Ravi, Shang-Wen Li, Piotr
  Doll{\'a}r, and Christoph Feichtenhofer. 2025.
\newblock \href {https://doi.org/10.52202/085713-2036} {{Perception Encoder}:
  The best visual embeddings are not at the output of the network}.
\newblock In \emph{Advances in Neural Information Processing Systems}, volume
  38, Main Conference, pages 60884--60937. Curran Associates, Inc.

\bibitem[{Casanueva et~al.(2020)Casanueva, Tem{\v{c}}inas, Gerz, Henderson, and
  Vuli{\'c}}]{casanueva2020efficient}
I{\~n}igo Casanueva, Tadas Tem{\v{c}}inas, Daniela Gerz, Matthew Henderson, and
  Ivan Vuli{\'c}. 2020.
\newblock \href {https://doi.org/10.18653/v1/2020.nlp4convai-1.5} {Efficient
  intent detection with dual sentence encoders}.
\newblock In \emph{Proceedings of the 2nd Workshop on Natural Language
  Processing for Conversational {AI}}, pages 38--45, Online. Association for
  Computational Linguistics.

\bibitem[{Chen et~al.(2026{\natexlab{a}})Chen, Chu, He, Yang, Liu, Wang, Ma,
  Xu, Gao, Yan, Wang, Wang, Huang, Chen, Yang, Kong, Xu, and
  Chen}]{chen2026odu}
Qi~Chen, Yunfei Chu, Haolin He, Yifan Yang, Zihan Liu, Yuxuan Wang, Ziyang Ma,
  Ruiyang Xu, Meng Gao, Yinsong Yan, Ling Wang, Hui Wang, Wen Huang, Yiheng
  Chen, Guanrou Yang, Qiuqiang Kong, Jin Xu, and Xie Chen. 2026{\natexlab{a}}.
\newblock \href {https://arxiv.org/abs/2609.21392} {Omni demand understanding:
  A benchmark for contextual user-intent inference in multimodal interaction}.
\newblock \emph{Preprint}, arXiv:2609.21392.

\bibitem[{Chen et~al.(2026{\natexlab{b}})Chen, Zhao, Wu, Chu, Ma, Wen, and
  Song}]{chen2026rectoolbench}
Xiao Chen, Yicheng Zhao, Yingying Wu, Zhendong Chu, Changyi Ma, Qingsong Wen,
  and Xuan Song. 2026{\natexlab{b}}.
\newblock \href {https://doi.org/10.18653/2026.findings-emnlp.1132}
  {{R}ec{T}ool{B}ench: Benchmarking recommendation-specific tool orchestration
  under fuzzy user intent}.
\newblock In \emph{Findings of the {A}ssociation for {C}omputational
  {L}inguistics: {EMNLP} 2026}, pages 23958--23983, Budapest, Hungary.
  Association for Computational Linguistics.

\bibitem[{Cheng et~al.(2024)Cheng, Sun, Chu, Xu, YanTao, Zhang, and
  Wu}]{cheng2024seeclick}
Kanzhi Cheng, Qiushi Sun, Yougang Chu, Fangzhi Xu, Li~YanTao, Jianbing Zhang,
  and Zhiyong Wu. 2024.
\newblock \href {https://doi.org/10.18653/v1/2024.acl-long.505} {{S}ee{C}lick:
  Harnessing {GUI} grounding for advanced visual {GUI} agents}.
\newblock In \emph{Proceedings of the 62nd Annual Meeting of the {A}ssociation
  for {C}omputational {L}inguistics (Volume 1: Long Papers)}, pages 9313--9332,
  Bangkok, Thailand. Association for Computational Linguistics.

\bibitem[{{Cline Bot Inc.}(2026)}]{cline}
{Cline Bot Inc.} 2026.
\newblock Cline.
\newblock \url{https://github.com/cline/cline}.
\newblock Accessed 2026-11-20.

\bibitem[{{Continue Dev, Inc.}(2026)}]{continuedev}
{Continue Dev, Inc.} 2026.
\newblock Continue.
\newblock \url{https://github.com/continuedev/continue}.
\newblock Accessed 2026-11-20.

\bibitem[{DeepSeek-AI et~al.(2026)DeepSeek-AI, Xu, Li, Lin, Xue, Xian, Xu, Wu,
  Zhang, Deng, Yu, Jin, Lin, Dong, Wang, Feng, Lu, Zhao, Deng, Zhang, Xu, Zhao,
  Shao, Wang, Zhang, Dai, Yang, Chen, Huang, Wu, Li, Li, Fu, Zhou, Zhou, Lin,
  Yuan, Xia, Dai, Hao, Li, Chen, Cao, Fan, Meng, Li, Zhang, Ma, Shen, Li, Yu,
  Zhang, Deng, Xu, Xu, Zhong, Guo, Jiang, Li, Qin, Wen, Liang, Huang, Liu,
  Zhang, Luo, Yang, Xu, Yuan, Huang, Luo, Cai, Chen, Ji, Zhang, Wang, Wu, Ding,
  Tang, Wang, Cao, Gao, Qu, Zeng, Yang, Jin, Zhang, Zou, Yu, Zhou, Chen, Huang,
  Zhao, Tang, Zhou, Tong, Li, Zhu, Wang, Ye, Li, Xu, Ding, Lu, Hu, Yan, Zhai,
  Chen, Hu, Zhou, Xu, Xiang, Yun, Yuan, Cheng, Zhu, Wang, Chen, Hu, Yu, Guo,
  Pei, Sun, Jiang, Qiu, Zhou, Liu, Li, Li, Song, Guo, Dong, Chen, Gao, Guan,
  Yuan, Hong, Xu, Zhao, Ji, Zhang, Zhou, Yu, Zhang, Wang, Zhang, Wang, Gao,
  Zhao, Xu, Guo, Luo, Fu, Deng, Wang, Zhang, Chen, Chen, Huang, Ma, Wang, Di,
  Mei, Ye, Cui, Zhang, Zhang, Tang, Zhang, Wei, Chen, Liu, Zhou, Xu, Yang,
  Wang, Chen, Shentu, Wang, Ning, Huang, Cong, Wang, Xin, Ren, Yan, Zhang,
  Kang, Tang, Wang, Li, Zhu, Li, Chen, Du, Guo, Xu, Ding, Hu, Tian, Yu, Zhu,
  Xu, Yang, Xia, Lu, Geng, Hong, Ge, Zhang, Sun, Pan, Wang, Chen, Xu, Tian,
  Shen, Zhang, X., Liu, Lu, Zhou, Chen, Cai, Nie, Chen, Hu, Lin, Ran, Liu, Jia,
  Bai, Feng, Xu, Liu, Hu, Ma, Wang, Feng, Gong, Lin, Yu, Zhou, Yang, Wang, Guo,
  Pan, Yu, Cao, Lin, Chen, Chen, Zhou, Ni, Yun, Jin, Pei, Ye, Lin, Ji, Cui,
  Yue, Yu, Xiong, Zeng, Liu, Zhang, Xu, Zeng, Zhao, Liu, Liang, Pang, Luo, Yao,
  Gao, Shao, Yang, Zhang, Wang, Huang, Yan, Zhang, Gao, He, Li, Li, Wang,
  Zhang, Wei, Bi, Liu, Wang, Qu, Chen, Zhang, Nie, Zou, Li, Guo, Chu, Cheng,
  Liu, Xie, Xu, Liu, Liu, Yu, Li, Yao, Chen, Jiang, Yang, Yang, Chen, Wang,
  Zhong, Su, Liu, Lin, Fan, Zhao, Fu, Yan, Jiang, Wu, M., Wang, Gao, Yang,
  Zhang, Ma, Huang, Li, Li, Meng, Zhao, Sun, Wang, Ye, Yin, Wu, Qian, Tao, Yu,
  Zhang, Jiang, Wang, Ding, Shi, Peng, Zhai, Wu, Xiong, Wang, He, Zhou, Luo,
  Zhong, Wang, Wang, Zhang, Chen, Tan, Wei, Ma, Yang, Liu, Cai, Wei, Wang,
  Yang, Zhuo, Guo, Wu, Wu, Zhang, Bian, Cheng, Ou, Sun, Xu, Sun, Li, Liu, Yao,
  Han, Wang, Wu, Meng, Zou, Li, Wang, Xiao, Xiong, Chen, Cao, Wang, Chen,
  Zhang, Lin, Xiao, Gu, Chen, Huang, Luo, You, Chen, Xiang, Liu, Zhou, Zhou,
  Guo, Huang, Bai, Z., Ni, Wang, Zhao, Ren, Zhao, Sha, Wang, Zhang, Du, Fu, Xu,
  Xie, Liu, Zhang, Dong, Hao, Wang, Gou, Ma, Li, Shao, Huang, Li, Lu, Huang,
  Chen, Chen, Pan, Wu, Ren, He, Li, Zhang, Xu, Wang, Gu, Zhu, Zhang, Li, Hou,
  Lyu, Wang, Xie, Zhang, Gao, Pan, Li, Yao, Chen, Wu, Ling, Hou, Chen, Li, Qi,
  Ji, Wei, Xia, Xie, Tan, Guo, Zhai, Zhou, Tan, Li, Luo, Song, Cai, Liang,
  Zhou, Gao, Shao, Chen, Yang, Chen, Zhang, Zhou, Wang, Liu, Sun, Ling, Zheng,
  Yang, Xu, Su, Xia, Ding, Zhuo, Ma, Zhu, Cai, Yao, Zhang, Li, Lin, Wang,
  Zhang, Li, Wang, Yin, Han, Cao, Wang, Ma, Wang, Lin, Sun, Zhang, Ying, Xiang,
  Wang, Mao, Jiang, Jin, Chen, Tao, Sun, Wu, Zou, Lei, Zhang, Sun, Yin, Xiao,
  An, Li, Wang, Lin, Hou, Lin, Meng, Huang, Peng, Li, Zhang, Sun, Wang, Ye,
  Zhang, Zhang, Cao, Chen, Zhou, Xu, Xia, Xu, Shao, Zhang, Ma, Tang, Lou, Chen,
  Piao, Chen, Xiong, Xuan, Yang, Xu, Zha, Ma, Lin, Yan, Xie, Sheng, Zhu, Zhang,
  Ju, Lin, Gao, Sun, Yan, Wu, Wang, Qu, Yan, and Wan}]{xu2026deepseek}
DeepSeek-AI, Anyi Xu, B.~Li, Bangcai Lin, Bing Xue, BingCheng Xian, Bingzheng
  Xu, Bochao Wu, Bowei Zhang, Boyi Deng, C.~C. Yu, Chao Jin, Chaofan Lin, Chen
  Dong, Chenbing Wang, Chenfan Feng, Chengda Lu, Chenggang Zhao, Chengqi Deng,
  and 573 others. 2026.
\newblock \href {https://arxiv.org/abs/2609.19969} {{DeepSeek-V4.1-Flash}:
  Pushing the limits of {KV} cache compression}.
\newblock \emph{Preprint}, arXiv:2609.19969.

\bibitem[{Ding et~al.(2025)Ding, Wu, Zhao, Zang, Duan, Dong, Zhang, Cao, Lin,
  and Wang}]{ding2025mmifengine}
Shengyuan Ding, Shenxi Wu, Xiangyu Zhao, Yuhang Zang, Haodong Duan, Xiaoyi
  Dong, Pan Zhang, Yuhang Cao, Dahua Lin, and Jiaqi Wang. 2025.
\newblock \href {https://arxiv.org/abs/2504.07957} {{MM-IFEngine}: Towards
  multimodal instruction following}.
\newblock \emph{Preprint}, arXiv:2504.07957.

\bibitem[{Fan et~al.(2025)Fan, Ding, Zhang, and Mo}]{mcptoolbenchpp}
Shiqing Fan, Xichen Ding, Liang Zhang, and Linjian Mo. 2025.
\newblock \href {https://arxiv.org/abs/2508.07575} {{MCPToolBench++}: A large
  scale {AI} agent {Model Context Protocol} {MCP} tool use benchmark}.
\newblock \emph{Preprint}, arXiv:2508.07575.

\bibitem[{FitzGerald et~al.(2023)FitzGerald, Hench, Peris, Mackie, Rottmann,
  Sanchez, Nash, Urbach, Kakarala, Singh, Ranganath, Crist, Britan, Leeuwis,
  Tur, and Natarajan}]{fitzgerald2023massive}
Jack FitzGerald, Christopher Hench, Charith Peris, Scott Mackie, Kay Rottmann,
  Ana Sanchez, Aaron Nash, Liam Urbach, Vishesh Kakarala, Richa Singh, Swetha
  Ranganath, Laurie Crist, Misha Britan, Wouter Leeuwis, Gokhan Tur, and Prem
  Natarajan. 2023.
\newblock \href {https://doi.org/10.18653/v1/2023.acl-long.235} {{MASSIVE}: A
  1{M}-example multilingual natural language understanding dataset with 51
  typologically-diverse languages}.
\newblock In \emph{Proceedings of the 61st Annual Meeting of the {A}ssociation
  for {C}omputational {L}inguistics (Volume 1: Long Papers)}, pages 4277--4302,
  Toronto, Canada. Association for Computational Linguistics.

\bibitem[{{Gemma Team} et~al.(2026){Gemma Team}, Abd, Aggarwal, Algayres,
  Andreev, Bachem, Ballantyne, Brick, C{\u{a}}rbune, Casbon, Chaturvedi,
  Chawla, Cotruta, Coucke, Culliton, Dadashi, Dixon, Elhawaty, Evci, Farabet,
  Ferret, Galgani, Girgin, Grill, Grootendorst, Guo, Hardin, He, Hernandez,
  Homburger, Hussenot, Ji, Joulin, Kamath, Kassraie, Lacombe, Lahoti, Liu,
  Martins, Martins, Matejovicova, Merhej, Momchev, Mondal, Mullins, Panyam,
  Pathak, Perrin, Pinto, Pot, Pouget, Ram{\'e}, Ramos, Reid, Rim, Rivi{\`e}re,
  Roth, Rouillard, Sanseviero, Sessa, Settle, Sinopalnikov, Smoot, Stanczyk,
  Steiner, Stewart, Tolstikhin, Tschannen, Tsitsulin, Vieillard, Wu, Xu, Yang,
  Yvinec, Zhang, Zhang, Zou, Aagnes, Abdelhamed, Adamek, Agrawal, Agrawal,
  Alabdulmohsin, Alayrac, Alon, Amarnath, Anand, Anastasiou, Ariafar, Aubet,
  Axiotis, Barbero, Barral, Bendebury, Bergmann, Bileschi, Black, Blondel,
  Borgeaud, Bra{\v{z}}inskas, Burnell, Busa-Fekete, Cai, Calandriello, Cameron,
  Caucheteux, Chaabouni, Chadha, Chan, Chen, Chen, Chen, Chen, Cheng, hsiang
  Chien, Chinaev, Chou, Chu, Coleman, Consul, Conway-Rahman, Crowell, Cutler,
  Dani, Daruki, Das, Deutsch, Dikkala, Ding, Ding, Dodhia, Donhauser, Doshi,
  Dragan, Druinsky, Dua, Egyed, Eisenbud, Eppens, Fan, Fatemi, Fathullah,
  Feinberg, Ferev, Flennerhag, Fujimoto, Oliveira, Galatzer-Levy, Gante,
  Geisler, Ghosal, Girgis, von Glehn, Go, Gokhale, Grills, Gu, Gupta, Gupta,
  Guruganesh, Hadsell, Harkous, Harlalka, Hassabis, Hauth, Heyward, Hosseini,
  Hsia, Hsu, Huang, Huang, Hui, Hutter, I, Iliopoulos, Jain, Jawahar, Ji, Jin,
  Johnson, Joshi, Kandoor, Kang, Kavukcuoglu, Kazemi, Kenealy, Khalifa, Kirk,
  Korotkov, Kothawade, Kovalev, Kovelamudi, Kraft, Kumar, Kumar, Kuppam,
  Lannin, Lee, Lee, Lepikhin, Levkovitch, Li, Li, Li{\'e}vin, Lin, Lin, Liu,
  Liu, Liu, Liu, Lobov, Lunayach, Ma, Madan, Maksai, Malmi, Matuszak, McDuff,
  Menghani, Miku{\l}a, Mirylenka, Misiunas, Misra, Mitran, Mohamed, Mukha,
  Noland, O'Donnell, O'Donoghue, Olszewska, Orlando, Pan, Panigrahy, Parekh,
  Perez-Nieves, Park, Paskie, Peng, Petrini, Petrov, Pfeiffer, Piot, Plomecka,
  Poder, Ponce, Pramanik, Racz, Rajan, Ramanovich, Rao, Ritter, Rodrigues,
  Rosen, Rybi{\'n}ski, Sachdeva, Sander, Sathyanarayana, Savla, Schmidgall,
  Schuster, Scrivener, Seguin, Sellergren, Severyn, Shafran, Shah, Shahriari,
  Shangguan, Shenoy, Shenoy, Shivanna, Sho, Spangher, Stokowiec, Strother, Su,
  Sun, Sundararajan, Tacchetti, Taege, Tafti, Tarbouriech, Tekur, Thakoor,
  Thapa, Traverse, Treven, Tu, Tung, {\"U}nl{\"u}, Veli{\v{c}}kovi{\'c},
  Venkat, Venkatesh, Venkiteswaran, Visin, Vitvitskyi, Vodrahalli, Wang, Wang,
  Warkentin, Wassenberg, Wieting, Wu, Xiao, Xu, Xu, Xue, Yadav, Yan, Yang,
  Yang, Yang, Ying, Yoo, Zadimoghaddam, Zafar, Zhang, Zhang, Zhang, Zhang,
  Zhao, Zhou, and Zou}]{team2026gemma}
{Gemma Team}, Sherif~El Abd, Vaibhav Aggarwal, Robin Algayres, Alek Andreev,
  Olivier Bachem, Ian Ballantyne, Cormac Brick, Victor C{\u{a}}rbune, Michelle
  Casbon, Mayank Chaturvedi, Aditya Chawla, Victor Cotruta, Alice Coucke, Phil
  Culliton, Robert Dadashi, Lucas Dixon, Mohamed Elhawaty, Utku Evci, and 304
  others. 2026.
\newblock \href {https://arxiv.org/abs/2607.02770} {{Gemma 4} technical
  report}.
\newblock \emph{Preprint}, arXiv:2607.02770.

\bibitem[{GLM-5-Team et~al.(2026)GLM-5-Team, Zeng, Lv, Hou, Du, Zheng, Chen,
  Yin, Ge, Huang, Xie, Zhu, Yin, Wang, Pan, Zeng, Zhang, Wang, Chen, Zhang,
  Jiao, Guo, Wang, Du, Wu, Wang, Li, Fan, Zhong, Liu, Zhao, Du, Dong, Lu,
  Shuang-Li, Cao, Liu, Jiang, Chen, Zhang, Huang, Dong, Xu, Wei, An, Niu, Zhu,
  Wen, Cen, Bai, Qiao, Wang, Wang, Zhu, Liu, Li, Wang, Wen, Huang, Cai, Yu, Li,
  Hu, Zhang, Zhang, Lin, Yang, Wang, Ai, Zhu, Yi, Chen, Wen, Sun, Zhao, Hu,
  Zhang, Liu, Zhang, Peng, Tai, Zhang, Liu, Wang, Yan, Ge, Liu, Chu, Zhao,
  Wang, Zhao, Ren, Wang, Zhang, Gui, Zhao, Li, An, Li, Yuan, Du, Liu, Zhi,
  Duan, Zhou, Wei, Wang, Luo, Zhang, Sha, Xu, Wu, Ding, Chen, Li, Lin, Ta, Zou,
  Song, Yang, Tu, Yang, Wu, Zhang, Li, Li, Fan, Qin, Tian, Zhang, Yu, Liang,
  Kuang, Cheng, Li, Yan, Hu, Ling, Fan, Xia, Zhang, Zhang, Pan, Zou, Zhang,
  Liu, Wu, Li, Wang, Zhu, Tan, Zhou, Pan, Zhang, Su, Geng, Yan, Tan, Bi, Shen,
  Yang, Li, Liu, Wang, Li, Wu, Zhang, Duan, Zhang, Liu, Jiang, Yan, Zhang, Wei,
  Chen, Feng, Yao, Chai, Wang, Zhang, Xu, Huang, Wang, Li, Dong, and
  Tang}]{zeng2026glm}
GLM-5-Team, Aohan Zeng, Xin Lv, Zhenyu Hou, Zhengxiao Du, Qinkai Zheng, Bin
  Chen, Da~Yin, Chendi Ge, Chenghua Huang, Chengxing Xie, Chenzheng Zhu,
  Congfeng Yin, Cunxiang Wang, Gengzheng Pan, Hao Zeng, Haoke Zhang, Haoran
  Wang, Huilong Chen, and 167 others. 2026.
\newblock \href {https://arxiv.org/abs/2602.15763} {{GLM-5}: from vibe coding
  to agentic engineering}.
\newblock \emph{Preprint}, arXiv:2602.15763.

\bibitem[{Gong et~al.(2026)Gong, Han, Zhang, Song, Ding, Yan, Sun, and
  Hu}]{gong2026agentic}
Xijie Gong, Tingxu Han, Jiahao Zhang, Wei Song, Ziqi Ding, Hanqi Yan, Youcheng
  Sun, and Lijie Hu. 2026.
\newblock \href {https://openreview.net/forum?id=vBXDOH5EqA} {How do agentic
  {LLM}s decide to call tools? {A} tool-call vector shaped by suppression}.
\newblock In \emph{The Fortieth Annual Conference on Neural Information
  Processing Systems}.

\bibitem[{{Google}(2026)}]{geminicli}
{Google}. 2026.
\newblock Gemini {CLI}.
\newblock \url{https://github.com/google-gemini/gemini-cli}.
\newblock Accessed 2026-11-20.

\bibitem[{Gwet(2008)}]{gwet2008computing}
Kilem~Li Gwet. 2008.
\newblock \href {https://doi.org/10.1348/000711006X126600} {Computing
  inter-rater reliability and its variance in the presence of high agreement}.
\newblock \emph{British Journal of Mathematical and Statistical Psychology},
  61(1):29--48.

\bibitem[{Hathidara et~al.(2026)Hathidara, Yu, and
  Schreiber}]{hathidara-etal-2026-disambiguation}
Ashutosh Hathidara, Julien Yu, and Sebastian Schreiber. 2026.
\newblock \href {https://doi.org/10.18653/v1/2026.findings-acl.469}
  {Disambiguation-centric finetuning makes enterprise tool-calling {LLM}s more
  realistic and less risky}.
\newblock In \emph{Findings of the Association for Computational Linguistics:
  ACL 2026}, pages 9624--9652, San Diego, California, United States.
  Association for Computational Linguistics.

\bibitem[{He et~al.(2025)He, Dai, He, Liu, Tang, Lu, Li, Ding, Mukherjee, Wang,
  Xing, Tang, and Dumoulin}]{he2025trajectbench}
Pengfei He, Zhenwei Dai, Bing He, Hui Liu, Xianfeng Tang, Hanqing Lu, Juanhui
  Li, Jiayuan Ding, Subhabrata Mukherjee, Suhang Wang, Yue Xing, Jiliang Tang,
  and Benoit Dumoulin. 2025.
\newblock \href {https://arxiv.org/abs/2510.04550} {{TRAJECT-Bench}: A
  trajectory-aware benchmark for evaluating agentic tool use}.
\newblock \emph{Preprint}, arXiv:2510.04550.

\bibitem[{Hong et~al.(2024)Hong, Wang, Lv, Xu, Yu, Ji, Wang, Wang, Dong, Ding,
  and Tang}]{hong2024cogagent}
Wenyi Hong, Weihan Wang, Qingsong Lv, Jiazheng Xu, Wenmeng Yu, Junhui Ji, Yan
  Wang, Zihan Wang, Yuxiao Dong, Ming Ding, and Jie Tang. 2024.
\newblock \href {https://doi.org/10.1109/cvpr52733.2024.01354} {{CogAgent}: A
  visual language model for {GUI} agents}.
\newblock In \emph{2024 IEEE/CVF Conference on Computer Vision and Pattern
  Recognition (CVPR)}, pages 14281--14290. IEEE.

\bibitem[{Hu et~al.(2022)Hu, Shen, Wallis, Allen-Zhu, Li, Wang, Wang, and
  Chen}]{lora}
Edward~J. Hu, Yelong Shen, Phillip Wallis, Zeyuan Allen-Zhu, Yuanzhi Li, Shean
  Wang, Lu~Wang, and Weizhu Chen. 2022.
\newblock \href {https://openreview.net/forum?id=nZeVKeeFYf9} {Lo{RA}: Low-rank
  adaptation of large language models}.
\newblock In \emph{International Conference on Learning Representations}.

\bibitem[{Huang et~al.(2024)Huang, Shi, Li, Fan, Wu, Zhang, Liu, Zhou, Wan,
  Gong, and Sun}]{huang2024metatool}
Yue Huang, Jiawen Shi, Yuan Li, Chenrui Fan, Siyuan Wu, Qihui Zhang, Yixin Liu,
  Pan Zhou, Yao Wan, Neil Gong, and Lichao Sun. 2024.
\newblock \href
  {https://proceedings.iclr.cc/paper_files/paper/2024/file/bc12914d66b41b6bfc2d3a5decdb498b-Paper-Conference.pdf}
  {{MetaTool} benchmark for large language models: Deciding whether to use
  tools and which to use}.
\newblock In \emph{International Conference on Learning Representations},
  volume 2024, pages 42978--43007.

\bibitem[{Jia et~al.(2026)Jia, Liao, Zhang, Xu, Xie, Jiang, Yan, Liu, Ye, and
  Huang}]{jia2026osworld}
Hongrui Jia, Jitong Liao, Xi~Zhang, Haiyang Xu, Tianbao Xie, Chaoya Jiang, Ming
  Yan, Si~Liu, Wei Ye, and Fei Huang. 2026.
\newblock \href
  {https://proceedings.iclr.cc/paper_files/paper/2026/file/67d57c32e20fd0a7a302cb81d36e40d5-Paper-Conference.pdf}
  {{OSWorld-MCP}: Benchmarking {MCP} tool invocation in computer-use agents}.
\newblock In \emph{International Conference on Learning Representations},
  volume 2026, pages 63734--63768.

\bibitem[{Jiang et~al.(2026)Jiang, Guo, Bai, Hu, Ma, Zhao, Sun, Pei, and
  Zhang}]{jiang2026mcphallu}
Yizhen Jiang, Haowei Guo, Tianyi Bai, Zengjie Hu, Lu~Ma, Zhengyang Zhao, Haoze
  Sun, Peng Pei, and Wentao Zhang. 2026.
\newblock \href {https://openreview.net/forum?id=6XKGOgVQft} {{MCPH}allu:
  Benchmarking reasoning, execution, and memory hallucinations in {MCP}
  agents}.
\newblock In \emph{The Fortieth Annual Conference on Neural Information
  Processing Systems Evaluations and Datasets Track}.

\bibitem[{{Kilo Code}(2026)}]{kilocode}
{Kilo Code}. 2026.
\newblock {Kilo Code}.
\newblock \url{https://github.com/Kilo-Org/kilocode}.
\newblock Accessed 2026-11-20.

\bibitem[{{Kimi Team} et~al.(2026){Kimi Team}, Bai, Bai, Bao, C., Cai, Cai,
  Cao, Cao, Chai, Charles, Che, Chen, Chen, Chen, Chen, Chen, Chen, Chen, Chen,
  Chen, Chen, Chen, Chen, Chen, Chen, Chen, Chen, Chen, Chen, Chen, Chen,
  Cheng, Cheng, Cui, Cui, Dai, Deng, Ding, Ding, Ding, Dong, Dong, Dong, Dong,
  Du, Du, Du, Du, Du, Fan, Feng, Feng, Feng, Fu, Fu, Gao, Gao, Gao, Gao, Gao,
  Geng, Gong, Gong, Gong, Gong, Gu, Gu, Guan, Guo, Guo, Guo, Guo, Hao, Hao,
  Hao, He, He, He, He, He, He, He, He, He, Hong, Hong, Hu, Hu, Hu, Hu, Hu, Hu,
  Hua, Huang, Huang, Huang, Huang, Huang, Huang, Huang, Huang, Hui, Jia, Jiang,
  Jiang, Jiang, Jin, Jin, Jing, Kong, Lai, Li, Li, Li, Li, Li, Li, Li, Li, Li,
  Li, Li, Li, Li, Li, Li, Li, Li, Li, Li, Li, Li, Li, Li, Li, Lin, Lin, Lin,
  Lin, Lin, Liu, Liu, Liu, Liu, Liu, Liu, Liu, Liu, Liu, Liu, Liu, Liu, Liu,
  Liu, Liu, Lu, Lu, Lu, Lu, Lu, Luo, Luo, Luo, Luo, Lyu, Lyu, Mao, Mei, Men,
  Ni, Niu, Pan, Peng, Qi, Qin, Qin, Qin, Qiu, Qiu, Qiu, Qu, Qu, Shang, Shao,
  Shen, Shi, Shi, Shi, Shi, Siu, Song, Song, Su, Su, Su, Sui, Sun, Sun, Sun,
  Sun, Sun, Sun, Tai, Tang, Tang, Tang, Tang, Tian, Tian, Tian, Tu, Wang, Wang,
  Wang, Wang, Wang, Wang, Wang, Wang, Wang, Wang, Wang, Wang, Wang, Wang, Wang,
  Wang, Wang, Wang, Wang, Wang, Wang, Wang, Wang, Wang, Wang, Wang, Wang, Wang,
  Wang, Wang, Wang, Wang, Wang, Wang, Wang, Wang, Wang, Wang, Wang, Wang, Wang,
  Wei, Wei, Wei, Wen, Wu, Wu, Wu, Wu, Wu, Wu, Wu, Wu, Wu, Xian, Xiang, Xiang,
  Xiao, Xiao, Xiao, Xie, Xie, Xie, Xie, Xing, Xiong, Xu, Xu, Xu, Xu, Xu, Xu,
  Xu, Xu, Xu, Xu, Xu, Xu, Xu, Xu, Xu, Xu, Xu, Xu, Xue, Yan, Yan, Yang, Yang,
  Yang, Yang, Yang, Yang, Yang, Yang, Yang, Yang, Yang, Yang, Yang, Yang, Yang,
  Yang, Yao, Ye, Ye, Ye, Ye, Yin, Yin, Yin, Yu, Yu, Yu, Yu, Yu, Yu, Yuan, Yuan,
  Yue, Yue, Yue, Zha, Zhan, Zhang, Zhang, Zhang, Zhang, Zhang, Zhang, Zhang,
  Zhang, Zhang, Zhang, Zhang, Zhang, Zhang, Zhang, Zhang, Zhang, Zhang, Zhang,
  Zhang, Zhang, Zhang, Zhang, Zhang, Zhang, Zhang, Zhang, Zhang, Zhang, Zhang,
  Zhang, Zhang, Zhao, Zhao, Zhao, Zhao, Zhao, Zhao, Zhao, Zhao, Zhao, Zhao,
  Zhao, Zheng, Zheng, Zheng, Zheng, Zheng, Zhong, Zhong, Zhong, Zhou, Zhou,
  Zhou, Zhou, Zhou, Zhou, Zhou, Zhu, Zhu, Zhu, Zhu, Zhu, Zhu, Zhuang, Zhuang,
  and Zu}]{team2026kimi}
{Kimi Team}, Tongtong Bai, Yifan Bai, Yiping Bao, M.~C., Jianfeng Cai, Xinyuan
  Cai, Peizhou Cao, Yuxuan Cao, Ziwei Chai, Y.~Charles, H.~S. Che, Guanduo
  Chen, Guangyu Chen, Guanzheng Chen, Huarong Chen, Jia Chen, Jianlong Chen,
  Jun Chen, and 383 others. 2026.
\newblock \href {https://arxiv.org/abs/2607.24653} {{Kimi K3}: Open frontier
  intelligence}.
\newblock \emph{Preprint}, arXiv:2607.24653.

\bibitem[{Kwon et~al.(2023)Kwon, Li, Zhuang, Sheng, Zheng, Yu, Gonzalez, Zhang,
  and Stoica}]{kwon2023efficient}
Woosuk Kwon, Zhuohan Li, Siyuan Zhuang, Ying Sheng, Lianmin Zheng, Cody~Hao Yu,
  Joseph Gonzalez, Hao Zhang, and Ion Stoica. 2023.
\newblock \href {https://doi.org/10.1145/3600006.3613165} {Efficient memory
  management for large language model serving with {PagedAttention}}.
\newblock In \emph{Proceedings of the 29th Symposium on Operating Systems
  Principles}, pages 611--626. ACM.

\bibitem[{Larson et~al.(2019)Larson, Mahendran, Peper, Clarke, Lee, Hill,
  Kummerfeld, Leach, Laurenzano, Tang, and Mars}]{larson2019evaluation}
Stefan Larson, Anish Mahendran, Joseph~J. Peper, Christopher Clarke, Andrew
  Lee, Parker Hill, Jonathan~K. Kummerfeld, Kevin Leach, Michael~A. Laurenzano,
  Lingjia Tang, and Jason Mars. 2019.
\newblock \href {https://doi.org/10.18653/v1/D19-1131} {An evaluation dataset
  for intent classification and out-of-scope prediction}.
\newblock In \emph{Proceedings of the 2019 Conference on Empirical Methods in
  Natural Language Processing and the 9th International Joint Conference on
  Natural Language Processing ({EMNLP}-{IJCNLP})}, pages 1311--1316, Hong Kong,
  China. Association for Computational Linguistics.

\bibitem[{Li et~al.(2026{\natexlab{a}})Li, Xuehui, Aodi, Shi, and
  Cui}]{li2026agent}
Jiaqing Li, Du~Xuehui, Liu Aodi, Jiaxi Shi, and Jiangpeng Cui.
  2026{\natexlab{a}}.
\newblock \href {https://doi.org/10.18653/2026.findings-emnlp.1862}
  {{Agent-Trident}: A three-level progressive diagnostic benchmark for tool-use
  hallucination in {LLM} agents}.
\newblock In \emph{Findings of the {A}ssociation for {C}omputational
  {L}inguistics: {EMNLP} 2026}, pages 39738--39761, Budapest, Hungary.
  Association for Computational Linguistics.

\bibitem[{Li et~al.(2026{\natexlab{b}})Li, Qiao, and Gao}]{metadatamatters}
Xiaofan Li, Fengchun Qiao, and Xing Gao. 2026{\natexlab{b}}.
\newblock \href {https://arxiv.org/abs/2610.14334} {Which metadata matters for
  {LLM} tool selection in {MCP}? {E}vidence from controlled factor-level
  interventions}.
\newblock \emph{Preprint}, arXiv:2610.14334.

\bibitem[{Lin et~al.(2025)Lin, Wen, Peng, Nie, Liao, Wang, Mo, Zhou, Cheng,
  Zhao, Wang, and Zhang}]{lin2025robust}
Qiqiang Lin, Muning Wen, Qiuying Peng, Guanyu Nie, Junwei Liao, Jun Wang,
  Xiaoyun Mo, Jiamu Zhou, Cheng Cheng, Yin Zhao, Jun Wang, and Weinan Zhang.
  2025.
\newblock \href {https://openreview.net/forum?id=yVQcr4qjD6} {Robust
  function-calling for on-device language model via function masking}.
\newblock In \emph{The Thirteenth International Conference on Learning
  Representations}.

\bibitem[{Lin et~al.(2014)Lin, Maire, Belongie, Hays, Perona, Ramanan,
  Doll{\'a}r, and Zitnick}]{lin2014microsoft}
Tsung-Yi Lin, Michael Maire, Serge Belongie, James Hays, Pietro Perona, Deva
  Ramanan, Piotr Doll{\'a}r, and C.~Lawrence Zitnick. 2014.
\newblock \href {https://doi.org/10.1007/978-3-319-10602-1_48} {{Microsoft
  COCO}: Common objects in context}.
\newblock In \emph{Computer Vision -- ECCV 2014}, pages 740--755, Cham.
  Springer International Publishing.

\bibitem[{Liu et~al.(2026{\natexlab{a}})Liu, Peng, Ohly, Johansson, Yitayew,
  Zhang, and Li}]{liu2026audioagentbench}
Gardenia Liu, Yi-Hao Peng, Kamryn Ohly, Oliver Johansson, Hileamlak Yitayew,
  Jaden Zhang, and Grace Li. 2026{\natexlab{a}}.
\newblock \href {https://neurips.cc/virtual/2026/poster/139120}
  {{AudioAgentBench}: Evaluating multi-turn voice agents on real-world tasks}.
\newblock In \emph{The Fortieth Annual Conference on Neural Information
  Processing Systems Evaluations and Datasets Track}.

\bibitem[{Liu et~al.(2023)Liu, Cheng, Liu, Zhang, Li, Ren, Zou, Yang, Su, Zhu,
  Zhang, Gao, and Li}]{liu2023llavaplus}
Shilong Liu, Hao Cheng, Haotian Liu, Hao Zhang, Feng Li, Tianhe Ren, Xueyan
  Zou, Jianwei Yang, Hang Su, Jun Zhu, Lei Zhang, Jianfeng Gao, and Chunyuan
  Li. 2023.
\newblock \href {https://arxiv.org/abs/2311.05437} {{LLaVA-Plus}: Learning to
  use tools for creating multimodal agents}.
\newblock \emph{Preprint}, arXiv:2311.05437.

\bibitem[{Liu et~al.(2026{\natexlab{b}})Liu, Zhang, Kasprova, Rabbani, Zahraei,
  Zhang, Ebrahimpour-Boroojeny, and Chandrasekaran}]{agentabstain}
Xun Liu, Yi~Evie Zhang, Vira Kasprova, Parisa Rabbani, Pardis~Sadat Zahraei,
  Tianyu Zhang, Ali Ebrahimpour-Boroojeny, and Varun Chandrasekaran.
  2026{\natexlab{b}}.
\newblock \href {https://openreview.net/forum?id=Iee7eL6QV0} {{AgentAbstain}:
  Do {LLM} agents know when not to act?}
\newblock In \emph{The Fortieth Annual Conference on Neural Information
  Processing Systems Evaluations and Datasets Track}.

\bibitem[{Liu et~al.(2026{\natexlab{c}})Liu, Niu, Wang, Dai, Qing, Wang, and
  Liu}]{liu2026egobench}
Yunqi Liu, Tong Niu, Zitong Wang, Zhenlong Dai, Yuqi Qing, Weiqiang Wang, and
  Jian Liu. 2026{\natexlab{c}}.
\newblock \href {https://neurips.cc/virtual/2026/poster/139324} {{EgoBench}: An
  interactive egocentric multimodal benchmark for tool-using agents}.
\newblock In \emph{The Fortieth Annual Conference on Neural Information
  Processing Systems Evaluations and Datasets Track}.

\bibitem[{Liu et~al.(2026{\natexlab{d}})Liu, Dong, Tan, Qu, Yin, and
  Si}]{tobench}
Zhiqiang Liu, Wenhui Dong, Yilang Tan, Yuwen Qu, Haochen Yin, and Chenyang Si.
  2026{\natexlab{d}}.
\newblock \href {https://arxiv.org/abs/2605.16909} {{TOBench}: A task-oriented
  omni-modal benchmark for real-world tool-using agents}.
\newblock \emph{Preprint}, arXiv:2605.16909.

\bibitem[{Liu et~al.(2026{\natexlab{e}})Liu, Liu, Dai, Yu, Yu, Yang, Han, and
  Gao}]{mcpagentbench}
Zixiang Liu, Wenrui Liu, Elsie Dai, Wenhan Yu, Lei Yu, Tong Yang, Yinjun Han,
  and Hong Gao. 2026{\natexlab{e}}.
\newblock \href {https://doi.org/10.18653/2026.realm-1.51} {{MCPA}gent{B}ench:
  A real-world task benchmark for evaluating {LLM} agent {MCP} tool use}.
\newblock In \emph{Proceedings of the Second Workshop for {RE}search on Agent
  Language Models ({REALM} 2026)}, pages 764--773, Budapest, Hungary.
  Association for Computational Linguistics.

\bibitem[{Lu et~al.(2025)Lu, Holleis, Zhang, Aumayer, Nan, Bai, Ma, Ma, Li,
  Yin, Wang, and Pang}]{toolsandbox}
Jiarui Lu, Thomas Holleis, Yizhe Zhang, Bernhard Aumayer, Feng Nan, Haoping
  Bai, Shuang Ma, Shen Ma, Mengyu Li, Guoli Yin, Zirui Wang, and Ruoming Pang.
  2025.
\newblock \href {https://doi.org/10.18653/v1/2025.findings-naacl.65}
  {{T}ool{S}andbox: A stateful, conversational, interactive evaluation
  benchmark for {LLM} tool use capabilities}.
\newblock In \emph{Findings of the {A}ssociation for {C}omputational
  {L}inguistics: {NAACL} 2025}, pages 1160--1183, Albuquerque, New Mexico.
  Association for Computational Linguistics.

\bibitem[{Luo et~al.(2025)Luo, Shen, Yang, Zhao, Jwalapuram, Saha, Sahoo,
  Savarese, Xiong, and Li}]{mcpuniverse}
Ziyang Luo, Zhiqi Shen, Wenzhuo Yang, Zirui Zhao, Prathyusha Jwalapuram, Amrita
  Saha, Doyen Sahoo, Silvio Savarese, Caiming Xiong, and Junnan Li. 2025.
\newblock \href {https://arxiv.org/abs/2508.14704} {{MCP-Universe}:
  Benchmarking large language models with real-world {Model Context Protocol}
  servers}.
\newblock \emph{Preprint}, arXiv:2508.14704.

\bibitem[{Ma et~al.(2024)Ma, Huang, Zhang, Gupta, and Krishna}]{ma2024mms}
Zixian Ma, Weikai Huang, Jieyu Zhang, Tanmay Gupta, and Ranjay Krishna. 2024.
\newblock \href {https://doi.org/10.1007/978-3-031-72684-2_2} {m\&m's: A
  benchmark to evaluate tool-use for multi-step multi-modal tasks}.
\newblock In \emph{Computer Vision -- ECCV 2024}, Lecture Notes in Computer
  Science, pages 18--34. Springer Nature Switzerland.

\bibitem[{Mao et~al.(2026)Mao, Ghai, Dawoodani, Ginart, Patil, Emmons, and
  Gonzalez}]{maobfcl}
Huanzhi Mao, Aditya Ghai, Imra Dawoodani, Tony~A Ginart, Shishir~G Patil, John
  Emmons, and Joseph~E. Gonzalez. 2026.
\newblock \href {https://proceedings.mlr.press/v306/mao26b.html} {{BFCL Audio}:
  An audio function calling evaluation for large language models}.
\newblock In \emph{Proceedings of the 43rd International Conference on Machine
  Learning}, volume 306 of \emph{Proceedings of Machine Learning Research},
  pages 86410--86428. PMLR.

\bibitem[{Mattioli et~al.(2026)Mattioli, Turri, Sarto, Baraldi, Cornia,
  Baraldi, and Cucchiara}]{mattioli2026ratatool}
Gabriele Mattioli, Evelyn Turri, Sara Sarto, Lorenzo Baraldi, Marcella Cornia,
  Lorenzo Baraldi, and Rita Cucchiara. 2026.
\newblock \href {https://arxiv.org/abs/2604.14951} {{RaTA-Tool}:
  Retrieval-based tool selection with multimodal large language models}.
\newblock \emph{Preprint}, arXiv:2604.14951.

\bibitem[{Mo et~al.(2026)Mo, Zhong, Chen, Yuan, Chen, Lu, Lin, He, Han, and
  Sun}]{mo2026livemcpbench}
Guozhao Mo, Wenliang Zhong, Jiawei Chen, Qianhao Yuan, Xuanang Chen, Yaojie Lu,
  Hongyu Lin, Ben He, Xianpei Han, and Le~Sun. 2026.
\newblock \href {https://doi.org/10.1145/3770855.3817478} {{LiveMCPBench}: Can
  agents navigate an ocean of {MCP} tools?}
\newblock In \emph{Proceedings of the 32nd ACM SIGKDD Conference on Knowledge
  Discovery and Data Mining V.2}, pages 9581--9592. ACM.

\bibitem[{{Model Context Protocol}(2026)}]{protocol2026model}
{Model Context Protocol}. 2026.
\newblock {Model Context Protocol} specification, revision 2026-07-28.
\newblock \url{https://modelcontextprotocol.io/specification/2026-07-28}.
\newblock Accessed 2026-11-20.

\bibitem[{{Moonshot AI}(2026)}]{kimicli}
{Moonshot AI}. 2026.
\newblock Kimi {CLI}.
\newblock \url{https://github.com/MoonshotAI/kimi-cli}.
\newblock Archived; succeeded by Kimi Code CLI
  (\url{https://github.com/MoonshotAI/kimi-code}). Accessed 2026-11-20.

\bibitem[{{Muse Glimmer Team}(2026)}]{museglimmerteam2026museglimmer30b}
{Muse Glimmer Team}. 2026.
\newblock \href {https://arxiv.org/abs/2610.24628} {{Muse Glimmer 30B}: An
  on-device agentic model}.
\newblock \emph{Preprint}, arXiv:2610.24628.

\bibitem[{NVIDIA(2026)}]{nvidia2026nemotron3nanoomni}
NVIDIA. 2026.
\newblock \href {https://arxiv.org/abs/2604.24954} {{Nemotron 3 Nano Omni}:
  Efficient and open multimodal intelligence}.
\newblock \emph{Preprint}, arXiv:2604.24954.

\bibitem[{NVIDIA et~al.(2026)NVIDIA, Jhunjhunwala, Srivastava, Gupta, Garg,
  Khattar, Wildish, Rajfer, Renduchintala, Asif, Miranda, Zaman, Chhabra,
  Shukla, Bercovich, Rico, Gordic, Ficek, Gronskiy, Steiner, Bukharin, Milesi,
  Ghias, Shehper, Taghibakhshi, Gatti, Liu, Kumar, Tripathy, Deshmukh, Miryala,
  Shanbhag, Mahabaleshwarkar, Velingker, Klein, Samani, Zuker, Geifman,
  Bhiwandiwalla, Subramaniam, Manoel, Santilli, Tao, Skliar, Thomas, Mahishi,
  Shors, Warno, Doshi, Kamath, Kiran, Tang, Mehta, Dhara, Komaragiri, Kundu,
  Jain, Rao, Venkatesan, Goel, Anoosheh, Vaswani, Aithal, Ahamed, Thekkumpate,
  Visva, Sohrabizadeh, Vem, Dattagupta, Schifferer, Chislett, Nguyen, Nushi,
  Kartal, Rouhani, Chen, Ginsburg, Wang, Norick, Kisacanin, Johnson, Dang, Yu,
  Catanzaro, Lee, del Mundo, Lee, Hwang, Wang, Truong, Cui, Wang, Hsieh, Yu,
  Luo, Patel, Alexiuk, Johnson, Wing, Munley, Li, McCarthy, Gao, Su, Zhao,
  Corneil, Taheri, Afrimi, Fatade, Lo, Machlab, Serebrenik, Molinari, Sorokin,
  Gitman, Levy, Mosallanezhad, Yu, Narayanan, Churiwala, O'Kelly, Nathawani,
  Wu, Rekesh, Yared, Misra, Kakwani, Belenko, Manno, Fan, Tsur, Riach, VanStee,
  Lu, Minasyan, Hosseini-Asl, Long, Lantz, Evans, Ning, Chen, Scoullos, Chung,
  Harper, Pham-Hung, Tramel, Yang, Arakelyan, Bakhturina, Dobrowolska, Saady,
  Memarian, Wang, Jia, Soares, Frujeri, Chen, Lin, Galko, Siino, Lafrance, Liu,
  Bhatt, Kulshreshtha, Armstrong, Lovisotto, Krishnan, Lazuka, Lam, Heinrich,
  Pauloski, Chlebus, Liu, Chen, Zhang, Huang, Qian, Ye, Gao, Zhang, Tu, Kumar,
  Hud, Nover, Saturley-Hall, Kotamreddy, Desai, Estela, Wang, Singh, Wang,
  Chiang, Gitman, Karmanov, Loshchilov, Guehring, Neeman, Moshkov, Kwok,
  Slowikowski, Shen, Scowcroft, Casper, Mitra, Willette, Diamond, Chen, Oliver,
  Medina, Xu, Song, Hu, Tu, Zhang, Jiao, Zeng, Zhang, Zhang, Xu, Xin, Choi,
  Conway, Guman, Kamalu, Liu, Roberts, Greco, Alben, Yang, Cohen, Li, Raiman,
  Jennings, Mittal, Gusak, Vialard, Yang, Yi, Parmar, Shum, Shi, Jain, Singla,
  Sapra, Briski, Chumachenko, Huang, Lyons, Wyss, Santhanam, Morabia, Shih,
  Kong, Nguyen, Bhardwaj, Praveen, Krommydas, Puvvada, Pawelec, Shah, Ding,
  Lee, Liu, Jing, Vega, Segbroeck, Fathi, Nazemi, Dong, Sreedhar, Ashkenazi,
  Cuevas, Chochowski, Pavone, Kliegl, Stepniewska-Dziubinska, Vilas, Patelka,
  Rusanovsky, Le, Machczynski, Novikov, Ferrato, Sharma, Samadi, Corpuz,
  Saelzer, Xin, Wang, Wu, Boubdir, Boone, Callahan, Elad, Lightstone, Bien,
  Zawalski, Martinez, Khona, Chrzanowski, Ranzinger, Wojcikiewicz, Chen, Kang,
  Liu, Ma, Nekorystnov, Mikulski, Bhat, Shoeybi, Purcell, Patwary, Mulepati,
  Agarwal, Hennouni, Sala, Assaf, Lee, Vaidya, Habibi, Haber, Gupta, Reamaroon,
  Quak, Bhatia, Spirin, Agarwal, Ludwig, Tajbakhsh, Sunny, Hrinchuk, Kuchaiev,
  Delalleau, Argov, Ribalta, Subramanian, Mannan, Molchanov, Morkisz, Jin,
  Lapukhov, Milan, Monk, Xu, Januszewski, Laszkiewicz, Huang, Mahajan,
  Thalasta, Gurumurthy, Thombre, Varshney, Maiti, Chadha, Biswas, Gundecha,
  Strzelczyk, Meng, Kumar, Mahabadi, Oberman, Thethy, Akkati, Shivbhakta,
  Zilberstein, Gelhausen, Shafipour, Joshi, Macalisang, Tian, Kovacs, Pi,
  Shetty, C, Shahbazyan, Garg, Neves, Borkar, Gala, Talwar, Islam, Clark,
  Kirby, Waleffe, Joshi, Pillai, Jena, Watve, Garnett, Koren, Ye, Hewett,
  Prenger, Stewart, Egashira, Mahdavi, Padala, Dave, Narravula, Bhaskar, Lym,
  Satheesh, Amirslani, Murari, Mishra, Srivastava, Muralidharan, Narenthiran,
  Wang, Cho, Lee, Na, Bak, Mard, Panev, Kolchenko, Perez, Henneman, Poulos,
  Mor, Acharya, Zhang, Ghosh, Sreenivas, Kotek, Gharghabi, Lin, Xu, Chen, Wang,
  Amireddy, Fan, Chen, Prabhumoye, Venugopal, Yu, Gandhi, Pachori, Toshniwal,
  Ding, Krishnamurthy, Sun, Thottakara, Majumdar, Singhal, Krithivasan,
  Niverty, Ge, Devare, Rao, Barua, Ha, Nistala, Panguluri, Priyadarshi, Akter,
  Abramovich, Varshney, Chandehoke, Ene, Kong, Do, Le, Zhang, Blankevoort,
  Romanski, Mitra, Balough, Huang, Grzegorzek, Asida, Natan, Rebedea, Starkey,
  Konuk, Rintamaki, Vashishth, Kniess, Poon, Karpas, De, Vaidya, Noroozi, Shah,
  Srinivasan, Karri, Elango, Agrawal, Jawa, Cui, Edmonds, Korthikanti, Mehta,
  Jeyakumar, Rao, Srinivas, Kurin, Lavrukhin, Rahman, Jiang, Ahmad, Ishihara,
  Du, Ping, Chen, Chai, Chen, Quan, Dai, Cong, Zhang, Prazuch, Ren, Yu, Yu,
  Wang, Chen, Yu, Chen, Galron, Jain, Karnati, Yu, Choi, Ibrahim, Meyer, Dong,
  Wu, Zhang, Zhang, Lin, Zhou, Miron, Pandey, Geifman, Fu, Suhara, Kwon, Chou,
  Wang, Kuang, Zhang, Guvvala, Huang, Zou, Liu, Wang, Yu, Li, Cheng, Zhu, Yang,
  Yue, Liu, Yan, Liu, Faul, and Ahmed}]{jhunjhunwala2026nemotron}
NVIDIA, Aastha Jhunjhunwala, Aayushi~Ashokkumar Srivastava, Abhibha Gupta,
  Abhinav Garg, Abhinav Khattar, Achsah Wildish, Adam Rajfer, Adi
  Renduchintala, Adil Asif, Adriana~Flores Miranda, Aileen Zaman, Aishwarya
  Chhabra, Akanksha Shukla, Akhiad Bercovich, Alejandra Rico, Aleksa Gordic,
  Aleksander Ficek, Alex Gronskiy, and 539 others. 2026.
\newblock \href {https://arxiv.org/abs/2610.38095} {{Nemotron 3.5 Super} and
  {Lightning}: Open, efficient mixture-of-experts hybrid {Mamba-Transformer}
  models for agentic {AI}}.
\newblock \emph{Preprint}, arXiv:2610.38095.

\bibitem[{{OpenAI}(2026)}]{codex}
{OpenAI}. 2026.
\newblock Codex {CLI}.
\newblock \url{https://github.com/openai/codex}.
\newblock Accessed 2026-11-20.

\bibitem[{{Our World in Data}(2026)}]{owid}
{Our World in Data}. 2026.
\newblock {Our World in Data}.
\newblock \url{https://ourworldindata.org/}.
\newblock Accessed 2026-11-27.

\bibitem[{Panayotov et~al.(2015)Panayotov, Chen, Povey, and
  Khudanpur}]{panayotov2015librispeech}
Vassil Panayotov, Guoguo Chen, Daniel Povey, and Sanjeev Khudanpur. 2015.
\newblock \href {https://doi.org/10.1109/icassp.2015.7178964} {{Librispeech}:
  An {ASR} corpus based on public domain audio books}.
\newblock In \emph{2015 IEEE International Conference on Acoustics, Speech and
  Signal Processing (ICASSP)}, pages 5206--5210. IEEE.

\bibitem[{Patil et~al.(2025)Patil, Mao, Yan, Ji, Suresh, Stoica, and
  Gonzalez}]{bfcl}
Shishir~G Patil, Huanzhi Mao, Fanjia Yan, Charlie Cheng-Jie Ji, Vishnu Suresh,
  Ion Stoica, and Joseph~E. Gonzalez. 2025.
\newblock \href {https://proceedings.mlr.press/v267/patil25a.html} {The
  {B}erkeley function calling leaderboard ({BFCL}): From tool use to agentic
  evaluation of large language models}.
\newblock In \emph{Proceedings of the 42nd International Conference on Machine
  Learning}, volume 267 of \emph{Proceedings of Machine Learning Research},
  pages 48371--48392. PMLR.

\bibitem[{Patil et~al.(2024)Patil, Zhang, Wang, and
  Gonzalez}]{patil2024gorilla}
Shishir~G. Patil, Tianjun Zhang, Xin Wang, and Joseph~E. Gonzalez. 2024.
\newblock \href {https://doi.org/10.52202/079017-4020} {{Gorilla}: Large
  language model connected with massive {APIs}}.
\newblock In \emph{Advances in Neural Information Processing Systems},
  volume~37, pages 126544--126565. Curran Associates, Inc.

\bibitem[{Qin et~al.(2024{\natexlab{a}})Qin, Zhang, Zhang, Shen, Luo, Sun,
  Zhang, Qiao, Chen, Zhou, Zhang, and Cui}]{qin2024sysbench}
Yanzhao Qin, Tao Zhang, Tao Zhang, Yanjun Shen, Wenjing Luo, Haoze Sun, Yan
  Zhang, Yujing Qiao, Weipeng Chen, Zenan Zhou, Wentao Zhang, and Bin Cui.
  2024{\natexlab{a}}.
\newblock \href {https://arxiv.org/abs/2408.10943} {{SysBench}: Can large
  language models follow system messages?}
\newblock \emph{Preprint}, arXiv:2408.10943.

\bibitem[{Qin et~al.(2024{\natexlab{b}})Qin, Liang, Ye, Zhu, Yan, Lu, Lin,
  Cong, Tang, Qian, Zhao, Hong, Tian, Xie, Zhou, Gerstein, Li, Liu, and
  Sun}]{qin2024toolllm}
Yujia Qin, Shihao Liang, Yining Ye, Kunlun Zhu, Lan Yan, Yaxi Lu, Yankai Lin,
  Xin Cong, Xiangru Tang, Bill Qian, Sihan Zhao, Lauren Hong, Runchu Tian,
  Ruobing Xie, Jie Zhou, Mark Gerstein, Dahai Li, Zhiyuan Liu, and Maosong Sun.
  2024{\natexlab{b}}.
\newblock \href
  {https://proceedings.iclr.cc/paper_files/paper/2024/file/28e50ee5b72e90b50e7196fde8ea260e-Paper-Conference.pdf}
  {{ToolLLM}: Facilitating large language models to master 16000+ real-world
  {APIs}}.
\newblock In \emph{International Conference on Learning Representations},
  volume 2024, pages 9695--9717.

\bibitem[{Qiu et~al.(2026)Qiu, Wang, Li, Li, Xu, Wang, Zhang, Men, Mao, Zhang,
  Zhou, Luo, Huang, Lian, Huang, Chen, Zhang, Xu, Wang, Chen, Wang, Jiang,
  Yuan, Sun, Jin, Zhang, Wang, Ren, Wang, Zhang, Dong, Cao, Ma, Mao, Zheng, and
  Liu}]{qiu2026design}
Zihan Qiu, Zekun Wang, Xiao Li, Yanpeng Li, Yang Xu, Yixuan Wang, Huaqing
  Zhang, Rui Men, Bochao Mao, Chengruidong Zhang, Fan Zhou, Hao Luo, Haofeng
  Huang, Haoran Lian, Haoyan Huang, Hongqing Chen, Jianwei Zhang, Jing Xu,
  Junjie Wang, and 17 others. 2026.
\newblock \href {https://arxiv.org/abs/2608.30320} {On the design of
  {Qwen3.8-Next} architecture: Evaluation, efficiency, and training stability}.
\newblock \emph{Preprint}, arXiv:2608.30320.

\bibitem[{{Qwen}(2026)}]{qwencode}
{Qwen}. 2026.
\newblock {Qwen Code}.
\newblock \url{https://github.com/QwenLM/qwen-code}.
\newblock Accessed 2026-11-20.

\bibitem[{{Qwen Team}(2026{\natexlab{a}})}]{qwen3.5}
{Qwen Team}. 2026{\natexlab{a}}.
\newblock \href {https://qwen.ai/blog?id=qwen3.5} {{Qwen3.5}: Towards native
  multimodal agents}.

\bibitem[{{Qwen Team}(2026{\natexlab{b}})}]{qwen36_35b_a3b}
{Qwen Team}. 2026{\natexlab{b}}.
\newblock \href {https://qwen.ai/blog?id=qwen3.6-35b-a3b} {{Qwen3.6-35B-A3B}:
  Agentic coding power, now open to all}.

\bibitem[{{Qwen Team}(2026{\natexlab{c}})}]{qwen38}
{Qwen Team}. 2026{\natexlab{c}}.
\newblock \href {https://qwen.ai/blog?id=qwen3.8} {{Qwen3.8-Max}: A new bar for
  coding and cowork}.

\bibitem[{{Qwen Team}(2026{\natexlab{d}})}]{qwen4-35ba3b}
{Qwen Team}. 2026{\natexlab{d}}.
\newblock \href {https://huggingface.co/Qwen/Qwen4-35B-A3B} {{Qwen4-35B-A3B}}.

\bibitem[{Rabinovich and Anaby~Tavor(2025)}]{rabinovich2025robustness}
Ella Rabinovich and Ateret Anaby~Tavor. 2025.
\newblock \href {https://doi.org/10.18653/v1/2025.trustnlp-main.20} {On the
  robustness of agentic function calling}.
\newblock In \emph{Proceedings of the 5th Workshop on Trustworthy {NLP}
  ({T}rust{NLP} 2025)}, pages 298--304, Albuquerque, New Mexico. Association
  for Computational Linguistics.

\bibitem[{{Roo Code, Inc.}(2026)}]{roocode}
{Roo Code, Inc.} 2026.
\newblock {Roo Code}.
\newblock \url{https://github.com/RooCodeInc/Roo-Code}.
\newblock Archived repository. Accessed 2026-11-20.

\bibitem[{Ross et~al.(2025)Ross, Mahabaleshwarkar, and Suhara}]{when2call}
Hayley Ross, Ameya~Sunil Mahabaleshwarkar, and Yoshi Suhara. 2025.
\newblock \href {https://doi.org/10.18653/v1/2025.naacl-long.174}
  {{W}hen2{C}all: When (not) to call tools}.
\newblock In \emph{Proceedings of the 2025 Conference of the Nations of the
  {A}mericas Chapter of the {A}ssociation for {C}omputational {L}inguistics:
  Human Language Technologies (Volume 1: Long Papers)}, pages 3391--3409,
  Albuquerque, New Mexico. Association for Computational Linguistics.

\bibitem[{Sali and Toraman(2025)}]{sali2025navigating}
Yusuf Sali and S{\i}tk{\i}~Can Toraman. 2025.
\newblock \href {https://doi.org/10.18653/v1/2025.findings-emnlp.791}
  {Navigating the unknown: Intent classification and out-of-distribution
  detection using large language models}.
\newblock In \emph{Findings of the {A}ssociation for {C}omputational
  {L}inguistics: {EMNLP} 2025}, pages 14652--14664, Suzhou, China. Association
  for Computational Linguistics.

\bibitem[{Schick et~al.(2023)Schick, Dwivedi-Yu, Dess{\`\i}, Raileanu, Lomeli,
  Hambro, Zettlemoyer, Cancedda, and Scialom}]{schick2023toolformer}
Timo Schick, Jane Dwivedi-Yu, Roberto Dess{\`\i}, Roberta Raileanu, Maria
  Lomeli, Eric Hambro, Luke Zettlemoyer, Nicola Cancedda, and Thomas Scialom.
  2023.
\newblock \href {https://doi.org/10.52202/075280-2997} {Toolformer: Language
  models can teach themselves to use tools}.
\newblock In \emph{Advances in Neural Information Processing Systems},
  volume~36, pages 68539--68551. Curran Associates, Inc.

\bibitem[{Shao et~al.(2024)Shao, Wang, Zhu, Xu, Song, Bi, Zhang, Zhang, Li, Wu,
  and Guo}]{shao2024deepseekmath}
Zhihong Shao, Peiyi Wang, Qihao Zhu, Runxin Xu, Junxiao Song, Xiao Bi, Haowei
  Zhang, Mingchuan Zhang, Y.~K. Li, Y.~Wu, and Daya Guo. 2024.
\newblock \href {https://arxiv.org/abs/2402.03300} {{DeepSeekMath}: Pushing the
  limits of mathematical reasoning in open language models}.
\newblock \emph{Preprint}, arXiv:2402.03300.

\bibitem[{Shen et~al.(2023)Shen, Song, Tan, Li, Lu, and
  Zhuang}]{shen2023hugginggpt}
Yongliang Shen, Kaitao Song, Xu~Tan, Dongsheng Li, Weiming Lu, and Yueting
  Zhuang. 2023.
\newblock \href {https://arxiv.org/abs/2303.17580} {{HuggingGPT}: Solving {AI}
  tasks with {ChatGPT} and its friends in {Hugging Face}}.
\newblock \emph{Preprint}, arXiv:2303.17580.

\bibitem[{Shenfeld et~al.(2025)Shenfeld, Pari, and
  Agrawal}]{shenfeld2025rlsrazor}
Idan Shenfeld, Jyothish Pari, and Pulkit Agrawal. 2025.
\newblock \href {https://arxiv.org/abs/2509.04259} {Rl's razor: Why online
  reinforcement learning forgets less}.
\newblock \emph{Preprint}, arXiv:2509.04259.

\bibitem[{Singh et~al.(2019)Singh, Natarajan, Shah, Jiang, Chen, Batra, Parikh,
  and Rohrbach}]{singh2019towards}
Amanpreet Singh, Vivek Natarajan, Meet Shah, Yu~Jiang, Xinlei Chen, Dhruv
  Batra, Devi Parikh, and Marcus Rohrbach. 2019.
\newblock \href {https://doi.org/10.1109/cvpr.2019.00851} {Towards {VQA} models
  that can read}.
\newblock In \emph{2019 IEEE/CVF Conference on Computer Vision and Pattern
  Recognition (CVPR)}, pages 8309--8318. IEEE.

\bibitem[{Wang et~al.(2025{\natexlab{a}})Wang, Luo, Dong, Xuan, Li, Ma, and
  Gao}]{wang2025mllm}
Chenyu Wang, Weixin Luo, Sixun Dong, Xiaohua Xuan, Zhengxin Li, Lin Ma, and
  Shenghua Gao. 2025{\natexlab{a}}.
\newblock \href {https://doi.org/10.1109/wacv61041.2025.00650} {{MLLM-Tool}: A
  multimodal large language model for tool agent learning}.
\newblock In \emph{2025 IEEE/CVF Winter Conference on Applications of Computer
  Vision (WACV)}, pages 6678--6687. IEEE.

\bibitem[{Wang et~al.(2026{\natexlab{a}})Wang, Liu, Li, Zhang, Wang, Shan, Le,
  Chen, Guan, and Tao}]{wang2026gta2}
Jize Wang, Xuanxuan Liu, Yining Li, Songyang Zhang, Yijun Wang, Zifei Shan,
  Xinyi Le, Cailian Chen, Xinping Guan, and Dacheng Tao. 2026{\natexlab{a}}.
\newblock \href {https://doi.org/10.1109/TPAMI.2026.3757582} {{GTA-2}:
  Benchmarking general tool agents from atomic tool-use to open-ended
  workflows}.
\newblock \emph{IEEE Transactions on Pattern Analysis and Machine
  Intelligence}, pages 1--18.

\bibitem[{Wang et~al.(2024)Wang, Ma, Feng, Zhang, Yang, Zhang, Chen, Tang,
  Chen, Lin, Zhao, Wei, and Wen}]{wang2023llmagentsurvey}
Lei Wang, Chen Ma, Xueyang Feng, Zeyu Zhang, Hao Yang, Jingsen Zhang, Zhiyuan
  Chen, Jiakai Tang, Xu~Chen, Yankai Lin, Wayne~Xin Zhao, Zhewei Wei, and
  Jirong Wen. 2024.
\newblock \href {https://doi.org/10.1007/s11704-024-40231-1} {A survey on large
  language model based autonomous agents}.
\newblock \emph{Frontiers of Computer Science}, 18(6):186345.

\bibitem[{Wang et~al.(2026{\natexlab{b}})Wang, Niu, Xu, Chen, Du, Du, Pang,
  Huang, Wang, Yan, and Chen}]{mcpflow}
WenHao Wang, Peizhi Niu, Zhao Xu, Zhaoyu Chen, Jian Du, Yaxin Du, Xianghe Pang,
  Keduan Huang, Yanfeng Wang, Qiang Yan, and Siheng Chen. 2026{\natexlab{b}}.
\newblock \href {https://doi.org/10.18653/v1/2026.acl-long.231} {{MCP-Flow}:
  Facilitating {LLM} agents to master real-world, diverse and scaling {MCP}
  tools}.
\newblock In \emph{Proceedings of the 64th Annual Meeting of the {A}ssociation
  for {C}omputational {L}inguistics (Volume 1: Long Papers)}, pages 5087--5116,
  San Diego, California, United States. Association for Computational
  Linguistics.

\bibitem[{Wang et~al.(2025{\natexlab{b}})Wang, Li, Song, Xu, Tang, Zhuge, Pan,
  Song, Li, Singh, Tran, Li, Ma, Zheng, Qian, Shao, Muennighoff, Zhang, Hui,
  Lin, Brennan, Peng, Ji, and Neubig}]{openhands}
Xingyao Wang, Boxuan Li, Yufan Song, Frank~F. Xu, Xiangru Tang, Mingchen Zhuge,
  Jiayi Pan, Yueqi Song, Bowen Li, Jaskirat Singh, Hoang Tran, Fuqiang Li, Ren
  Ma, Mingzhang Zheng, Bill Qian, Daniel Shao, Niklas Muennighoff, Yizhe Zhang,
  Binyuan Hui, and 5 others. 2025{\natexlab{b}}.
\newblock \href
  {https://proceedings.iclr.cc/paper_files/paper/2025/file/a4b6ad6b48850c0c331d1259fc66a69c-Paper-Conference.pdf}
  {{OpenHands}: An open platform for {AI} software developers as generalist
  agents}.
\newblock In \emph{International Conference on Learning Representations},
  volume 2025, pages 65882--65919.

\bibitem[{Wang et~al.(2026{\natexlab{c}})Wang, Chang, Patel, Biju, Wu, Liu,
  Ding, Rezazadeh, Shah, Bao, and Siow}]{mcpbench}
Zhenting Wang, Qi~Chang, Hemani Patel, Shashank Biju, Cheng-En Wu, Quan Liu,
  Aolin Ding, Alireza Rezazadeh, Ankit Shah, Yujia Bao, and Eugene Siow.
  2026{\natexlab{c}}.
\newblock \href {https://openreview.net/forum?id=fe8mzHwMxN} {{MCP-Bench}:
  Benchmarking tool-using {LLM} agents with complex real-world tasks via {MCP}
  servers}.
\newblock In \emph{The Fourteenth International Conference on Learning
  Representations}.

\bibitem[{{Wikimedia Commons}(2026)}]{wikimedia}
{Wikimedia Commons}. 2026.
\newblock {Wikimedia Commons}.
\newblock \url{https://commons.wikimedia.org/}.
\newblock Accessed 2026-11-20.

\bibitem[{Xie et~al.(2024)Xie, Chen, Zhang, Wan, and Li}]{xie2024lmasurvey}
Junlin Xie, Zhihong Chen, Ruifei Zhang, Xiang Wan, and Guanbin Li. 2024.
\newblock \href {https://arxiv.org/abs/2402.15116} {Large multimodal agents: A
  survey}.
\newblock \emph{Preprint}, arXiv:2402.15116.

\bibitem[{Yang et~al.(2024)Yang, Jimenez, Wettig, Lieret, Yao, Narasimhan, and
  Press}]{yang2024swe}
John Yang, Carlos Jimenez, Alexander Wettig, Kilian Lieret, Shunyu Yao, Karthik
  Narasimhan, and Ofir Press. 2024.
\newblock \href {https://doi.org/10.52202/079017-1601} {{SWE-agent}:
  Agent-computer interfaces enable automated software engineering}.
\newblock In \emph{Advances in Neural Information Processing Systems},
  volume~37, pages 50528--50652. Curran Associates, Inc.

\bibitem[{Yang et~al.(2026)Yang, Gun, Kassner, Mosquera-G{\'o}mez, Chang, Jun,
  Shangguan, Liu, Shtacher, Bevilacqua, Song, Rao, Lee, Zhu, Li, Jain, Gupta,
  Zhu, Narayan, Lee, Kolhar, Rayasam, Li, Bollacker, Mattson, Geva, Bartolo,
  and Riedel}]{yang2026multiverse}
Sohee Yang, Selcuk Gun, Nora Kassner, Rafael Mosquera-G{\'o}mez, Minsuk Chang,
  Yennie Jun, Yuan Shangguan, Julie Liu, Idan~Heimlich Shtacher, Michele
  Bevilacqua, Yang Song, Abhijit Rao, Sun~Jae Lee, Eric Zhu, Chenmei Li, Palak
  Jain, Abhirut Gupta, Jifan Zhu, Shashi Narayan, and 9 others. 2026.
\newblock \href {https://arxiv.org/abs/2611.37957} {{MultiVerse}: A trustworthy
  tool-use benchmark for real-world task delegation under harnesses}.
\newblock \emph{Preprint}, arXiv:2611.37957.

\bibitem[{Yao et~al.(2025)Yao, Shinn, Razavi, and Narasimhan}]{taubench}
Shunyu Yao, Noah Shinn, Pedram Razavi, and Karthik~R Narasimhan. 2025.
\newblock \href {https://openreview.net/forum?id=roNSXZpUDN} {$\tau$-bench: A
  benchmark for tool-agent-user interaction in real-world domains}.
\newblock In \emph{The Thirteenth International Conference on Learning
  Representations}.

\bibitem[{Yao et~al.(2023)Yao, Zhao, Yu, Du, Shafran, Narasimhan, and
  Cao}]{yao2023react}
Shunyu Yao, Jeffrey Zhao, Dian Yu, Nan Du, Izhak Shafran, Karthik~R Narasimhan,
  and Yuan Cao. 2023.
\newblock \href {https://openreview.net/forum?id=WE_vluYUL-X} {{ReAct}:
  Synergizing reasoning and acting in language models}.
\newblock In \emph{The Eleventh International Conference on Learning
  Representations}.

\bibitem[{Yao et~al.(2026)Yao, Tan, Liu, Li, Wang, Lv, Yu, Tan, Tian, Sun,
  Zhang, Zhao, and Yang}]{yao2026harness}
Yilun Yao, Xinyu Tan, Chao-Hsuan Liu, Yaoming Li, Zhengyang Wang, Zongwei Lv,
  Wenhan Yu, Zhewen Tan, Yuxuan Tian, Lin Sun, Xiangzheng Zhang, Guangxiang
  Zhao, and Tong Yang. 2026.
\newblock \href {https://arxiv.org/abs/2605.27922} {{Harness-Bench}: Evaluating
  agent harnesses across models and realistic workflows}.
\newblock \emph{Preprint}, arXiv:2605.27922.

\bibitem[{Yeo and Kim(2026)}]{yeo2026compliance}
Juan Yeo and Geewook Kim. 2026.
\newblock \href {https://doi.org/10.18653/2026.findings-emnlp.1738}
  {Compliance, capability, and conflict: Benchmarking multimodal {LLM}s under
  system messages}.
\newblock In \emph{Findings of the {A}ssociation for {C}omputational
  {L}inguistics: {EMNLP} 2026}, pages 37171--37188, Budapest, Hungary.
  Association for Computational Linguistics.

\bibitem[{Yin et~al.(2026{\natexlab{a}})Yin, Sha, Cui, Meng, and
  Li}]{reasoningtrap}
Chenlong Yin, Zeyang Sha, Shiwen Cui, Changhua Meng, and Zechao Li.
  2026{\natexlab{a}}.
\newblock \href {https://doi.org/10.18653/v1/2026.acl-long.376} {The reasoning
  trap: How enhancing {LLM} reasoning amplifies tool hallucination}.
\newblock In \emph{Proceedings of the 64th Annual Meeting of the {A}ssociation
  for {C}omputational {L}inguistics (Volume 1: Long Papers)}, pages 8310--8328,
  San Diego, California, United States. Association for Computational
  Linguistics.

\bibitem[{Yin et~al.(2026{\natexlab{b}})Yin, Li, and
  Carenini}]{yin2026intentgrasp}
Yuwei Yin, Chuyuan Li, and Giuseppe Carenini. 2026{\natexlab{b}}.
\newblock \href {https://arxiv.org/abs/2605.06832} {{IntentGrasp}: A
  comprehensive benchmark for intent understanding}.
\newblock \emph{Preprint}, arXiv:2605.06832.

\bibitem[{Yu et~al.(2024)Yu, Yang, Ren, Li, Wang, Lin, Lin, Liu, Wang, and
  Wang}]{yu2024mmvetv2}
Weihao Yu, Zhengyuan Yang, Lingfeng Ren, Linjie Li, Jianfeng Wang, Kevin Lin,
  Chung-Ching Lin, Zicheng Liu, Lijuan Wang, and Xinchao Wang. 2024.
\newblock \href {https://arxiv.org/abs/2408.00765} {{MM-Vet v2}: A challenging
  benchmark to evaluate large multimodal models for integrated capabilities}.
\newblock \emph{Preprint}, arXiv:2408.00765.

\bibitem[{Yuan et~al.(2023)Yuan, Yuan, Li, Dong, Lu, Tan, Zhou, and
  Zhou}]{yuan2023scaling}
Zheng Yuan, Hongyi Yuan, Chengpeng Li, Guanting Dong, Keming Lu, Chuanqi Tan,
  Chang Zhou, and Jingren Zhou. 2023.
\newblock \href {https://arxiv.org/abs/2308.01825} {Scaling relationship on
  learning mathematical reasoning with large language models}.
\newblock \emph{Preprint}, arXiv:2308.01825.

\bibitem[{Zhang et~al.(2025)Zhang, Li, Xu, Zhu, Wang, Zhu, Zhou, and
  Zhang}]{zhang2026can}
Hanlei Zhang, Zhuohang Li, Hua Xu, Yeshuang Zhu, Peiwu Wang, Haige Zhu, Jie
  Zhou, and Jinchao Zhang. 2025.
\newblock \href {https://doi.org/10.52202/085713-3567} {Can large language
  models help multimodal language analysis? {MMLA}: A comprehensive benchmark}.
\newblock In \emph{Advances in Neural Information Processing Systems}, volume
  38, Main Conference. Curran Associates, Inc.

\bibitem[{Zhang et~al.(2024)Zhang, Wang, Xu, Zhou, Gao, Su, Zhao, Li, and
  Chen}]{zhang2024mintrec2}
Hanlei Zhang, Xin Wang, Hua Xu, Qianrui Zhou, Kai Gao, Jianhua Su, Jinyue Zhao,
  Wenrui Li, and Yanting Chen. 2024.
\newblock \href
  {https://proceedings.iclr.cc/paper_files/paper/2024/file/ca97c1a8c52889c49e16497912244c3b-Paper-Conference.pdf}
  {{MIntRec2.0}: A large-scale benchmark dataset for multimodal intent
  recognition and out-of-scope detection in conversations}.
\newblock In \emph{International Conference on Learning Representations},
  volume 2024, pages 46367--46393.

\bibitem[{Zhang et~al.(2022)Zhang, Xu, Wang, Zhou, Zhao, and
  Teng}]{zhang2022mintrec}
Hanlei Zhang, Hua Xu, Xin Wang, Qianrui Zhou, Shaojie Zhao, and Jiayan Teng.
  2022.
\newblock \href {https://doi.org/10.1145/3503161.3547906} {{MIntRec}: A new
  dataset for multimodal intent recognition}.
\newblock In \emph{Proceedings of the 30th ACM International Conference on
  Multimedia}, pages 1688--1697. ACM.

\bibitem[{Zhao et~al.(2026{\natexlab{a}})Zhao, Li, Shen, Chow, Li, Song, Kong,
  Zhi, Zhao, Liu, and Yin}]{calibration}
Kangjia Zhao, Jiajun Li, Haozhan Shen, Wei Chow, Linfeng Li, Hang Song,
  Lingdong Kong, Chen Zhi, Tiancheng Zhao, Songhua Liu, and Jianwei Yin.
  2026{\natexlab{a}}.
\newblock \href {https://doi.org/10.18653/2026.findings-emnlp.305} {Calibration
  is the bottleneck: An action-class diagnostic of multi-turn tool-calling}.
\newblock In \emph{Findings of the {A}ssociation for {C}omputational
  {L}inguistics: {EMNLP} 2026}, pages 6463--6480, Budapest, Hungary.
  Association for Computational Linguistics.

\bibitem[{Zhao et~al.(2026{\natexlab{b}})Zhao, Xie, Liu, Huang, Pang, Chen, and
  Grover}]{zhao2601self}
Siyan Zhao, Zhihui Xie, Mengchen Liu, Jing Huang, Guan Pang, Feiyu Chen, and
  Aditya Grover. 2026{\natexlab{b}}.
\newblock \href {https://proceedings.mlr.press/v306/zhao26be.html}
  {Self-distilled reasoner: On-policy self-distillation for large language
  models}.
\newblock In \emph{Proceedings of the 43rd International Conference on Machine
  Learning}, volume 306 of \emph{Proceedings of Machine Learning Research},
  pages 162433--162448. PMLR.

\bibitem[{Zhao et~al.(2023)Zhao, Gu, Varma, Luo, Huang, Xu, Wright,
  Shojanazeri, Ott, Shleifer, Desmaison, Balioglu, Damania, Nguyen, Chauhan,
  Hao, Mathews, and Li}]{zhao2023pytorch}
Yanli Zhao, Andrew Gu, Rohan Varma, Liang Luo, Chien-Chin Huang, Min Xu, Less
  Wright, Hamid Shojanazeri, Myle Ott, Sam Shleifer, Alban Desmaison, Can
  Balioglu, Pritam Damania, Bernard Nguyen, Geeta Chauhan, Yuchen Hao, Ajit
  Mathews, and Shen Li. 2023.
\newblock \href {https://doi.org/10.14778/3611540.3611569} {{PyTorch FSDP}:
  Experiences on scaling fully sharded data parallel}.
\newblock \emph{Proceedings of the VLDB Endowment}, 16(12):3848--3860.

\bibitem[{Zheng et~al.(2026)Zheng, Wu, and Chang}]{zheng2026toolrobustbench}
YiShan Zheng, Yuan Wu, and Yi~Chang. 2026.
\newblock \href {https://arxiv.org/abs/2608.23635} {{ToolRobustBench}:
  Stage-wise perturbation evaluation and failure diagnosis for tool-calling
  agents}.
\newblock \emph{Preprint}, arXiv:2608.23635.

\bibitem[{Zhou et~al.(2023)Zhou, Lu, Mishra, Brahma, Basu, Luan, Zhou, and
  Hou}]{zhou2023ifeval}
Jeffrey Zhou, Tianjian Lu, Swaroop Mishra, Siddhartha Brahma, Sujoy Basu,
  Yi~Luan, Denny Zhou, and Le~Hou. 2023.
\newblock \href {https://arxiv.org/abs/2311.07911} {Instruction-following
  evaluation for large language models}.
\newblock \emph{Preprint}, arXiv:2311.07911.

\bibitem[{Zhou et~al.(2026)Zhou, Zhao, Wang, Gu, Guo, Ye, Han, Jin, and
  Metaxas}]{m3bench}
Yang Zhou, Mingyu Zhao, Zhenting Wang, Difei Gu, Bangwei Guo, Ruosong Ye,
  Ligong Han, Can Jin, and Dimitris~N. Metaxas. 2026.
\newblock \href {https://arxiv.org/abs/2511.17729} {{M$^3$-Bench}: Multi-modal,
  multi-hop, multi-threaded tool-using {MLLM} agent benchmark}.
\newblock \emph{Preprint}, arXiv:2511.17729.

\end{thebibliography}
